\documentclass{article} 
\usepackage[T1]{fontenc}
\let\ForenEvolveAddContentsLine\addcontentsline
\usepackage{iclr2027_conference,times}
\let\addcontentsline\ForenEvolveAddContentsLine

\usepackage{amsmath,amsfonts,bm}

\def\eqref#1{equation~\ref{#1}}

\def\1{\bm{1}}

\DeclareMathAlphabet{\mathsfit}{\encodingdefault}{\sfdefault}{m}{sl}
\SetMathAlphabet{\mathsfit}{bold}{\encodingdefault}{\sfdefault}{bx}{n}

\usepackage{hyperref}
\hypersetup{hidelinks}  
\usepackage{url}
\usepackage{graphicx}
\usepackage{wrapfig}
\usepackage{booktabs}
\usepackage{multirow}
\usepackage{amsmath}
\usepackage{amssymb}
\usepackage{xcolor}
\usepackage{colortbl}
\usepackage{longtable}
\usepackage{algorithm}
\usepackage{algpseudocode}
\usepackage{graphicx}
\usepackage{subcaption}
\graphicspath{{images/}}

\newcommand{\rev}[1]{#1}  
\newcommand{\blueedit}[1]{#1}

\title{ForenEvolve: Hypothesis-Driven Program Evolution for AI-Generated Image Detection}

\author{Yifei Li$^{1}$, Jihang Wu$^{1}$, Yanran Zhang$^{1}$, Yu Zheng$^{1,2}$, Lei Chen$^{1}$, Jie Zhou$^{1}$, Jiwen Lu$^{1}$\\[2pt]
$^{1}$Department of Automation, Tsinghua University\\
$^{2}$Beijing Tsinghua Institute for Frontier Interdisciplinary Innovation}

\iclrfinalcopy 

\begin{document}

\maketitle

\lhead{Preprint}

\begin{center}
\textbf{Project Page:}~\url{https://joeleelyf.github.io/ForenEvolve/}
\end{center}

\addtocontents{toc}{\protect\setcounter{tocdepth}{-1}}

\begin{abstract}
Developing an AI-generated image detector involves coupled choices: which forensic cues to extract, how to preserve them under image processing, and how to adapt pretrained features without overfitting to known generators.
Because these choices interact, a revision's value becomes clear only after testing across image sources and processing conditions, so automation requires feedback that shows where a revision helps or fails and a record that carries this evidence forward.
We introduce \textbf{ForenEvolve}, an agentic framework for hypothesis-driven evolution of detector programs.
Its search space spans three nested capability tiers: frozen forensic feature views and readouts, training-image transformations, and low-rank backbone adaptation with programmable losses.
Before each experiment, a language-model agent records a hypothesis and predicted outcome; the revision is then measured across image sources and processed copies of the same images, with controlled revisions compared against their parents.
Persistent experimental lineages link each outcome to its prediction, so later revisions build on accumulated evidence.
The discovered detector reaches 94.34\% mean balanced accuracy across 12 public benchmarks, exceeding the strongest published detector by 9.12 percentage points; it ranks first on nine, including all four excluded from search, where it reduces mean balanced error by 55\% relative to the best published result.
With the same backbone and training data, it exceeds standard adaptation by 4.14 points overall and outperforms three transplanted state-of-the-art recipes on every benchmark.
\end{abstract}

\section{Introduction}





AI-generated image (AIGI) detectors distinguish synthetic images
from real photographs and must generalize across generators and image-processing
conditions. They support content moderation and forensic analysis, where images
may come from unfamiliar generation models and undergo compression or resizing
before inspection.
Existing methods achieve strong benchmark performance using pretrained visual
features and low-level image statistics~\citep{univfd,npr,freqnet}, yet
evaluations on images collected in the wild reveal substantial generalization
gaps~\citep{aigibench,aide}. The development challenge is to identify and learn
forensic cues that remain informative as generation techniques and image
processing change.

Developing an AIGI detector requires several coupled forensic judgments.
Researchers choose between frequency statistics, neighboring-pixel
relationships, reconstruction residuals, and pretrained visual
features~\citep{freqnet,npr,dire,univfd}. They align real and synthetic training
images to reduce content and compression shortcuts~\citep{aligneddatasets,dda},
and constrain backbone adaptation to preserve transferable pretrained
representations~\citep{dgsnet}. The value of each choice depends on the
others: training transformations alter the traces available to the backbone,
while adaptation determines which information the readout can exploit.
Compression and resizing further change which of these traces remain useful
at evaluation. These interactions make the value of a revision difficult to
predict before it is tested across image sources and processing conditions.

\begin{figure}[t]
\centering
\includegraphics[width=\textwidth]{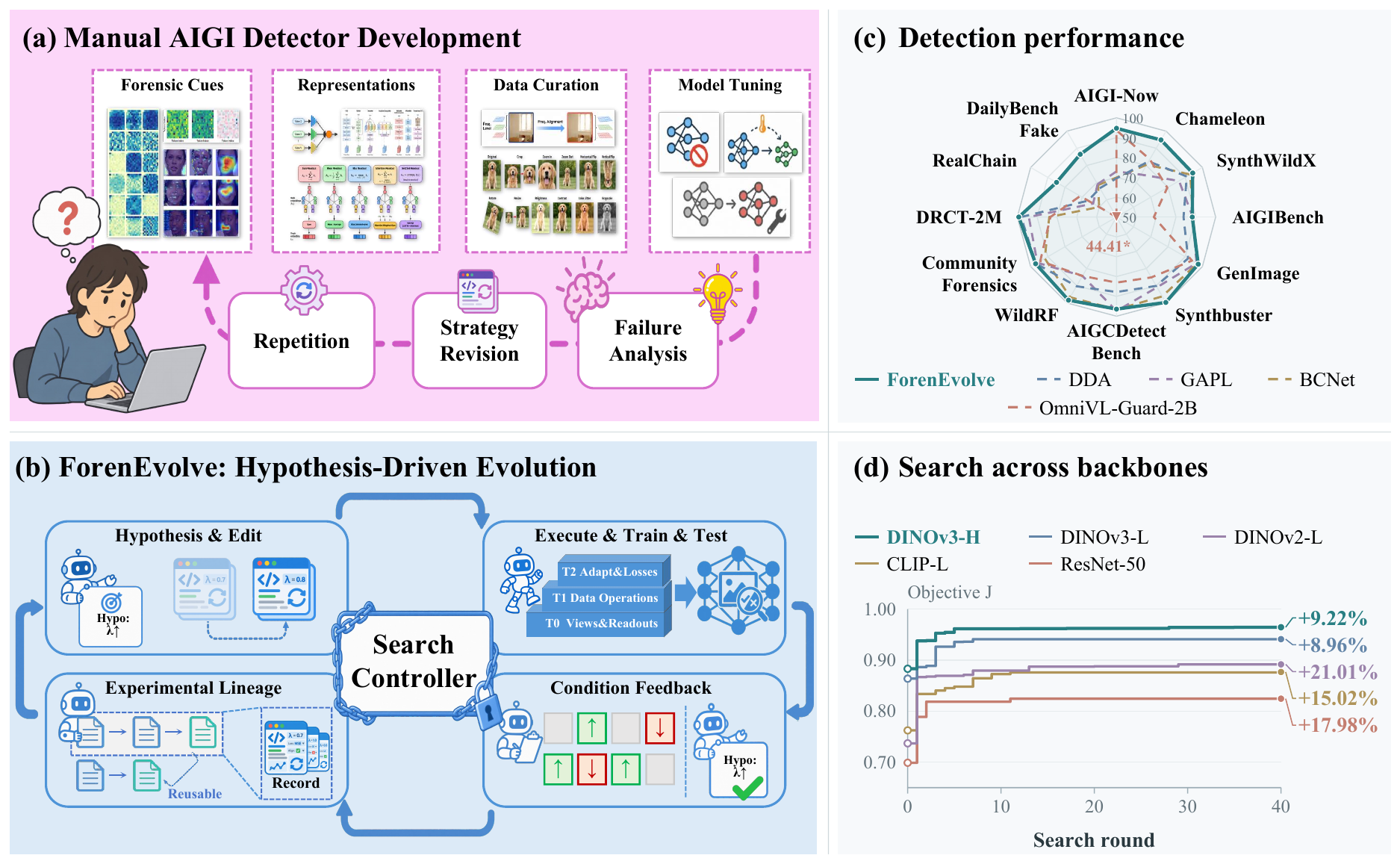}
\vspace{-12pt}
\caption{\textbf{ForenEvolve automates detector development.}
(a--b)~Manual versus evidence-guided development.
(c)~Pooled bACC on the 12 benchmarks of Table~\ref{tab:main-results}
(*: below the 50--100 range). (d)~Best-so-far objective for five
backbones; labels give relative gains over each initial objective.}
\vspace{-12pt}
\label{fig:teaser}
\end{figure}

Automating this cycle of revision and testing requires feedback that reveals
where a revision helps or fails. Program-search agents evolve code against
executable evaluators and select candidates by their
scores~\citep{alphaevolve,adas}. In detector development, an aggregate score
can hide opposing changes across image sources and processing conditions, and
a score recorded without a stated expectation does not indicate which
hypothesis the outcome supports. AIGI detection makes richer feedback
inexpensive: benchmark images have known provenance, and processing can be
applied to identical images. Holding the rest of the program fixed, an edit
can therefore be measured across image sources and across processed versions
of the same images.

We introduce ForenEvolve, an agentic framework for hypothesis-driven evolution
of AIGI detector programs (Figure~\ref{fig:teaser}).
The search spans three nested capability
tiers: combinations and readouts of frozen forensic features~(T0), training-image
transformations~(T1), and low-rank backbone adaptation with programmable
losses~(T2).
Before evaluation, a language-model agent records the hypothesis and predicted
outcome of its revision in a research card. Once measured, the outcome is
archived with the program and its prediction, and experimental lineages carry the
research question across revisions, allowing the agent to pursue a design
beyond a single trial. \rev{The central contribution is to change the unit of
program search} from a scored candidate to a stored test of a stated prediction,
with outcomes broken down by image source and processing condition.
The selected detector runs with fixed parameters and no language model at
inference.

The detector discovered at round 35 reaches 94.34\% mean balanced accuracy
across 12 public benchmarks, exceeding the strongest published detector by
9.12 percentage points and ranking first on nine. On the four benchmarks
excluded from search, it ranks first on each with a mean of 91.95\%, reducing
mean balanced error by 55\% relative to the best published result. With
the same DINOv3-H backbone and training data, it exceeds standard adaptation by
4.14 points overall and \blueedit{4.51} points on the excluded benchmarks, and it
outperforms \blueedit{the default configurations of} three state-of-the-art recipes transplanted onto this setting on
all 12 benchmarks. Search also improves the objective with five backbones,
three language-model proposers, and three training sets. Compared with \blueedit{seven} framework ablations and two public
program-evolution frameworks under the same \rev{240-proposal} budget,
the full system continues to improve after generic archive search plateaus,
and its largest advantages occur on the excluded benchmarks.
Under a fixed budget, the organization of experiments thus shapes how far
gains extend beyond the feedback used during search.

\section{Related Work}

\textbf{AI-generated image detection.}
Detector development has advanced along three design axes that ForenEvolve's
capability tiers expose. Forensic representations range from frozen CLIP features~\citep{univfd} to
neighboring-pixel relationships~\citep{npr}, diffusion \mbox{reconstruction}
errors~\citep{dire}, and discrete distribution discrepancies of
autoregressive-generated images~\citep{d3qe}. Training data
are augmented or transformed~\citep{cnndetection,safe} or aligned between real
and synthetic images
to remove content-, pixel-, and frequency-level
shortcuts~\citep{aligneddatasets,dda}. Adaptation and training objectives
include orthogonal-subspace adaptation~\citep{effort}, distillation with
gradient surgery~\citep{dgsnet}, generator-aware
prototypes~\citep{gapl}, and reduced semantic dependence~\citep{bcnet};
few-shot methods adapt to new generators from labeled
examples~\citep{fleet,fiser}. Multimodal detectors add artifact explanation,
forgery grounding, or joint generation--detection
training~\citep{fakevlm,omnivlguard,unigendet}. Each method commits to one
designed combination of these choices. ForenEvolve searches over them jointly,
revising reusable programs that specify how detectors are trained and applied;
ForenAgent instead generates tools to inspect individual
images~\citep{forenagent}.

\textbf{Program search with language models.}
Executable programs give language-model agents a search space with automatic
evaluation. AlphaEvolve and its open-source counterpart OpenEvolve evolve algorithm
implementations against executable evaluators~\citep{alphaevolve,openevolve}, ShinkaEvolve improves the sample efficiency of
such evolution~\citep{shinkaevolve}, and ADAS searches agent designs from an
expanding archive of programs and evaluations~\citep{adas}. The Darwin G\"odel
Machine applies archive-based search to its own coding-agent
implementation~\citep{dgm}, and the Huxley--G\"odel Machine guides this
expansion by the performance of a lineage's descendants~\citep{huxleygodel}.
ForenEvolve directs program search at detector pipelines, where each evaluation
trains a detector. With a few hundred affordable trials, each experiment must
yield evidence beyond its score; ForenEvolve therefore records a prediction for
every revision and reports its outcome by image source and processing
condition. Section~\ref{sec:experiment-ablations} compares ForenEvolve
with OpenEvolve and ShinkaEvolve in the same setting and with a generic
archive search control that removes this protocol.

\textbf{Domain-specific experimental agents.}
Experimental agents use task-specific feedback to guide successive designs.
PathWise retains derivation rationales, parent relationships, and performance
in an entailment graph, with critics guiding subsequent
proposals~\citep{pathwise}. R\&D-Agent integrates hypothesis formation,
experimental memory, code execution, and evaluation in an iterative ML
workflow~\citep{rdagent}. ML-Agent trains the proposing policy through
reinforcement learning from experimental interactions~\citep{mlagent}, and
AutoMS steers microstructure search with physics-simulation
feedback~\citep{automs}. ForenEvolve specializes this loop for AIGI detection.
Each revision is registered with a predicted outcome before measurement,
controlled revisions change one declared component of a measured parent, and
feedback reports performance across image sources and processing conditions.
Persistent experimental lineages connect these comparisons to a continuing
research question, so later proposals build on related outcomes.

\begingroup
\raggedbottom
\setlength{\floatsep}{8pt}
\setlength{\textfloatsep}{10pt}
\section{Method}
\label{sec:method}

Given training data, a pretrained backbone, and a development evaluation
protocol, ForenEvolve returns a detector program and an archive of experiments.
A language-model agent revises detector programs and registers each revision
as a test with a predicted outcome (Figure~\ref{fig:method}).
Section~\ref{sec:programs} defines the programs and their capability tiers,
Section~\ref{sec:revision} describes how revisions are proposed and controlled,
and Section~\ref{sec:feedback} defines the condition-level feedback and the
experimental lineages that carry it forward.

\begin{figure}[t]
\centering
\includegraphics[width=\linewidth]{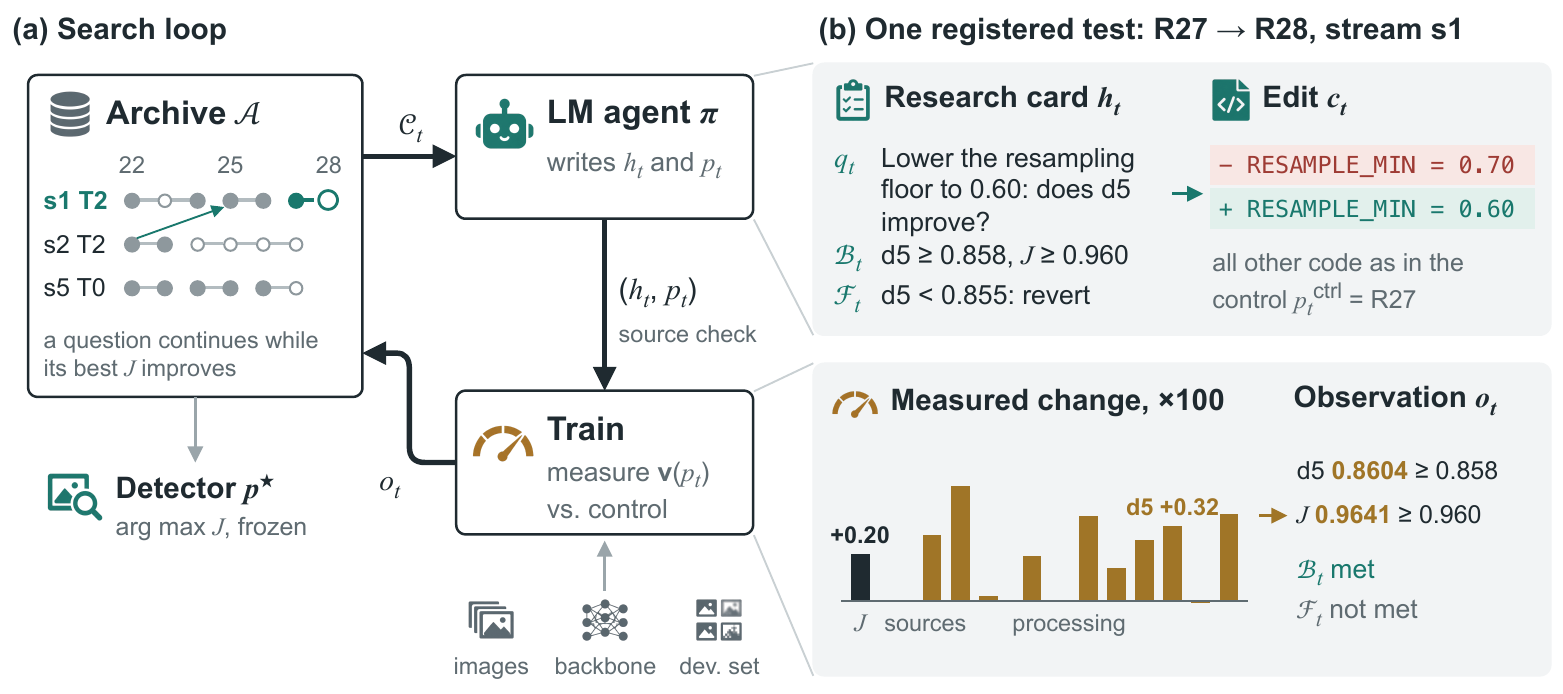}
\vspace{-10pt}
\caption{\textbf{Each experiment in ForenEvolve is a registered test.}
(a)~The search loop: the agent $\pi$ reads context $\mathcal C_t$ from the
archive $\mathcal A$ and writes a research card $h_t$ and a program $p_t$, whose
measured observation $o_t$ returns to $\mathcal A$. (b)~The registered test
R27$\rightarrow$R28: bounds recorded before training are checked against the
measured changes ($\times100$) of a one-attribute edit.}
\label{fig:method}
\end{figure}

\subsection{Programmable Forensic Design}
\label{sec:programs}

A detector program makes forensic design choices executable: feature views
determine which image statistics are available, training transformations alter
the traces presented to the backbone, and adaptation losses shape the learned
representation. The program also specifies training-example selection or
weighting and the final readout. We denote the candidate of experiment $t$ by
$p_t$; training it yields a scoring function $f_t:\mathcal X\to\mathbb R$,
whose larger values indicate generated content.

Three nested capability spaces,
$\mathcal P_0\subseteq\mathcal P_1\subseteq\mathcal P_2$, expose these choices,
and tier T$k$ searches $\mathcal P_k$. T0 edits frozen-feature views, their
combination, the readout and its training loss, and score transformations;
T1 adds training-image operations and synthesis plans; T2 adds backbone
adaptation (LoRA~\citep{lora} for Transformers) with a programmable loss, after
which features are re-extracted and the readout is refitted. Nesting orders
these choices by cost: a T0 revision refits a readout on frozen features, a T1
revision rebuilds training features, and a T2 revision retrains the backbone
before refitting. Each proposal stream $s$ searches a fixed tier
$\mathcal P_{k_s}$, so inexpensive experiments continue alongside costly ones,
and higher tiers can reuse components found by lower-tier streams
(Appendix~\ref{app:program-interfaces}).

\subsection{Hypothesis-Driven Program Revision}
\label{sec:revision}

Each revision is registered as a test before it is measured. The agent writes
a research card $h_t=(q_t,c_t,\mathcal B_t,\mathcal F_t)$ stating the question
and hypothesis $q_t$, the edited component $c_t$, the predicted outcome
$\mathcal B_t$, and a falsification criterion $\mathcal F_t$; both
$\mathcal B_t$ and $\mathcal F_t$ are bounds on the scores defined in
Section~\ref{sec:feedback} (example in Appendix~\ref{app:proposal-context}). Because the
card is prospective, a measured outcome can contradict it instead of being
explained after the fact.

Search runs concurrent proposal streams that share an archive $\mathcal A$ of
completed experiments. The controller sets the experiment mode
$m_t\in\{\mathrm{ctrl},\mathrm{open}\}$ and, for a continuing question, the
measured parent; the agent chooses the design to test within that mode:
\begin{equation}
(p_t,h_t)\sim\pi\bigl(\cdot\mid\mathcal C_t\bigr),
\qquad p_t\in\mathcal P_{k_s}.
\label{eq:proposal}
\end{equation}
Here $\pi$ is the language-model agent with fixed weights, and the context
$\mathcal C_t$ retrieved from $\mathcal A$ contains the stream's question and
preceding experiment, recent results, and the strongest observed programs
across streams and within the tier. The preceding experiment supplies a
prediction to revisit, while other programs supply components for new designs;
the agent can also inspect their code and consult literature or source
implementations before writing $h_t$.

A controlled revision ($m_t=\mathrm{ctrl}$) attributes a measured change to one
component. Its control $p_t^{\mathrm{ctrl}}$ is the measured parent in the same
tier, and the candidate differs only in $c_t$, one method such as
\texttt{train\_image\_op} or one class attribute:
\begin{equation}
p_t\ominus c_t=p_t^{\mathrm{ctrl}}\ominus c_t,
\qquad
p_t[c_t]\neq p_t^{\mathrm{ctrl}}[c_t],
\label{eq:controlled-edit}
\end{equation}
where $p\ominus c$ removes $c$ from the program's abstract syntax tree and
$p[c]$ is its implementation of $c$. A source check enforces
Equation~\ref{eq:controlled-edit} before execution, and the candidate is
evaluated on the same images and processing conditions as its control.
Because forensic design choices interact, this comparison measures the edit
within the parent's configuration: changing the resampling floor while keeping
the adaptation loss and readout fixed tests that transformation for this
detector. Open exploration ($m_t=\mathrm{open}$) changes several components
and composes components from measured programs; the highest-objective detector
combines components from two streams (Section~\ref{sec:experiment-traces}).
Measured exploratory programs can in turn serve as controls for later tests
(Appendix~\ref{app:continuation}).

\begin{algorithm}[t]
\caption{ForenEvolve. Streams run concurrently; experiments are indexed in
completion order.}
\label{alg:forenevolve}
\small
\begin{algorithmic}[1]
\Require initial program $p_0$, training data, pretrained backbone, agent $\pi$,
  budget of $T$ experiments
\State $\mathcal A\gets\{(p_0,\mathbf v(p_0),J(p_0))\}$
\For{$t=1,\dots,T$}
  \State $(s,m_t,p_t^{\mathrm{ctrl}})\gets\textsc{Controller}(\mathcal A)$;
    \quad $\mathcal C_t\gets\textsc{Retrieve}(\mathcal A,s)$
  \State $(p_t,h_t)\sim\pi(\cdot\mid\mathcal C_t)$ with $p_t\in\mathcal P_{k_s}$
    \Comment{Eq.~\ref{eq:proposal}}
  \State \algorithmicif\ $m_t=\mathrm{ctrl}$ \algorithmicthen\ check
    Eq.~\ref{eq:controlled-edit}
  \State Train $p_t$; measure $\mathbf v(p_t)$ and $J(p_t)$
    \Comment{Eqs.~\ref{eq:condition-profile}--\ref{eq:search-objective}}
  \State $o_t\gets(p_t^{\mathrm{ctrl}},c_t,\mathcal B_t,\mathcal F_t,
    \Delta J_t,\Delta\mathbf v_t)$ if $m_t=\mathrm{ctrl}$, else $\varnothing$
    \Comment{Eq.~\ref{eq:matched-feedback}}
  \State $\mathcal A\gets\mathcal A\cup\{(p_t,h_t,\mathbf v(p_t),J(p_t),o_t)\}$
    \Comment{diagnostics on failure}
\EndFor
\State \Return $p^\star=\arg\max_{p\in\mathcal A}J(p)$ and $\mathcal A$
\end{algorithmic}
\end{algorithm}

\subsection{Forensic Feedback and Experimental Lineages}
\label{sec:feedback}

Evaluation measures both performance across image sources and sensitivity to
image processing. We use $G$ development benchmarks for the former and $D$
processing conditions applied to a shared image pool for the latter;
condition $d=0$ is the unprocessed reference, and the others include
recompression, resizing, and their compositions. A trained program $p$
receives the condition vector
\begin{equation}
\mathbf v(p)=
\bigl(\mathbf v^{\mathrm{source}}(p),
      \mathbf v^{\mathrm{processing}}(p)\bigr)\in[0,1]^{G+D},
\label{eq:condition-profile}
\end{equation}
whose coordinates average AUROC and bACC over the eligible images of one
benchmark or processing condition, pooling generators within it. AUROC
measures ranking quality, and bACC measures the decision made at the threshold
selected on training scores; a deployed detector needs both. The search
objective is
\begin{equation}
J(p)=\frac{1}{G+1}\left[
  \sum_{g=1}^{G}v_g^{\mathrm{source}}(p)
  +\frac{1}{D}\sum_{d=0}^{D-1}v_d^{\mathrm{processing}}(p)
\right].
\label{eq:search-objective}
\end{equation}
Averaging the processing scores first keeps the shared pool's total weight
independent of the number of conditions.

The condition vector exposes changes that $J$ can hide. For a controlled
revision, we record
\begin{equation}
\Delta J_t = J(p_t)-J(p_t^{\mathrm{ctrl}}),
\qquad
\Delta\mathbf v_t = \mathbf v(p_t)-\mathbf v(p_t^{\mathrm{ctrl}}).
\label{eq:matched-feedback}
\end{equation}
$\Delta J_t$ summarizes the overall change; the source coordinates of
$\Delta\mathbf v_t$ show where performance rises or falls across benchmarks,
and the processing coordinates show how the same edit behaves under different
treatments of identical images. A small $\Delta J_t$ can therefore still reveal
a tradeoff between sources and processing conditions
(Section~\ref{sec:experiment-traces}). Feedback uses stable anonymous
identifiers: the agent sees condition-level changes and broad operation
categories, without benchmark identities or exact processing mappings, so each
revision is grounded in measured behavior on the development suite
(Section~\ref{sec:experimental-setup}).

Each completed experiment appends $(p_t,h_t,\mathbf v(p_t),J(p_t),o_t)$ to
$\mathcal A$, with failure diagnostics in place of scores when execution
fails. The observation $o_t$ of a controlled revision links the control,
declared edit, and prediction to $\Delta J_t$ and $\Delta\mathbf v_t$, so a
later proposal can retrieve what changed, what was predicted, and what was
measured.

Because design choices interact, a question often needs several revisions
before its value is clear: in Figure~\ref{fig:search-lineage}, successive edits
to the resampling floor precede the gain that the final detector retains.
An experimental lineage therefore keeps a question $q$ open while its best
objective $J_q^\star$ improves at a two-experiment checkpoint; otherwise, the
controller opens a new question from the accumulated archive. Within a
lineage, the agent compares $o_t$ with $\mathcal B_t$ to choose the next test:
a gain confined to unprocessed images, for example, motivates a follow-up on
processing sensitivity. An implementation failure leads to a repair attempt,
and open exploration draws on all of $\mathcal A$, so completed experiments
also inform questions outside their original lineage.
After search, $p^\star$ and its backbone state are frozen; the readout and
threshold are refitted on training data and fixed for final evaluation
(Appendix~\ref{app:checkpoint-selection}).

\par
\endgroup

\begin{table}[t]
\centering
\caption{\textbf{Main detection results by feedback level.}
Pooled bACC (\%, $\uparrow$). Means equally weight the four benchmarks in
each level or all 12 overall, and require all constituent scores.
\textbf{Bold} and \underline{underline} mark the best and second-best scores
among published detectors and ForenEvolve, including ties.}
\label{tab:main-results}
\begingroup
\definecolor{ResultLZero}{HTML}{53799C}
\definecolor{ResultLOne}{HTML}{528673}
\definecolor{ResultLTwo}{HTML}{B78746}
\setlength{\tabcolsep}{1.5pt}
\renewcommand{\arraystretch}{1.20}
\resizebox{\linewidth}{!}{%
\begin{tabular}{@{}l
*{4}{>{\columncolor{ResultLZero!5}}c}>{\columncolor{ResultLZero!12}}c
*{4}{>{\columncolor{ResultLOne!5}}c}>{\columncolor{ResultLOne!12}}c
*{4}{>{\columncolor{ResultLTwo!5}}c}>{\columncolor{ResultLTwo!12}}c
>{\columncolor{black!7}}c@{}}
\toprule
& \multicolumn{5}{>{\columncolor{ResultLZero!22}}c}{\shortstack{\rule{0pt}{12pt}\textbf{L0}\\Anonymous per-benchmark feedback\rule[-4pt]{0pt}{4pt}}}
& \multicolumn{5}{>{\columncolor{ResultLOne!22}}c}{\shortstack{\rule{0pt}{12pt}\textbf{L1}\\Aggregate-metric feedback\rule[-4pt]{0pt}{4pt}}}
& \multicolumn{5}{>{\columncolor{ResultLTwo!22}}c}{\shortstack{\rule{0pt}{12pt}\textbf{L2}\\Search-excluded\rule[-4pt]{0pt}{4pt}}}
& \cellcolor{black!14}\textbf{All} \\
\cmidrule(lr){2-6}\cmidrule(lr){7-11}\cmidrule(lr){12-16}\cmidrule(l){17-17}
\textbf{Method}
& \rotatebox{65}{AIGI-Now}
& \rotatebox{65}{Chameleon}
& \rotatebox{65}{SynthWildX}
& \rotatebox{65}{AIGIBench}
& \rotatebox{65}{\textbf{Mean L0}}
& \rotatebox{65}{GenImage}
& \rotatebox{65}{Synthbuster}
& \rotatebox{65}{\shortstack[l]{AIGCDetect\\Bench}}
& \rotatebox{65}{WildRF}
& \rotatebox{65}{\textbf{Mean L1}}
& \rotatebox{65}{\shortstack[l]{Community\\ Forensics}}
& \rotatebox{65}{DRCT-2M}
& \rotatebox{65}{RealChain}
& \rotatebox{65}{\shortstack[l]{DailyBench-\\Fake}}
& \rotatebox{65}{\textbf{Mean L2}}
& \rotatebox{65}{\textbf{Overall Mean}} \\
\midrule
\multicolumn{17}{>{\columncolor{black!5}}l}{\small\textbf{Dedicated image detectors}} \\
NPR~\citep{npr} & 55.50 & 59.90 & 49.80 & 65.70 & 57.73 & 51.50 & 50.00 & 53.10 & 63.50 & 54.53 & 89.92 & 37.30 & 46.70 & 61.50 & 58.86 & 57.04 \\
UnivFD~\citep{univfd} & 52.10 & 50.70 & 52.30 & 62.60 & 54.43 & 64.10 & 67.80 & 72.50 & 55.30 & 64.93 & 64.59 & 61.80 & 43.90 & 49.90 & 55.05 & 58.13 \\
FatFormer~\citep{fatformer} & 51.40 & 51.20 & 52.10 & 69.00 & 55.93 & 62.80 & 56.10 & 85.00 & 58.90 & 65.70 & 56.74 & 52.20 & 48.90 & 50.70 & 52.14 & 57.92 \\
AIDE~\citep{aide} & 66.56 & 63.10 & 48.80 & 73.61 & 63.02 & 61.20 & 53.90 & 63.60 & 58.40 & 59.28 & 83.13 & 64.60 & 56.00 & 55.60 & 64.83 & 62.38 \\
DRCT~\citep{chen2024drct} & 64.40 & 56.60 & 55.10 & 74.80 & 62.73 & 84.70 & 84.80 & 81.40 & 50.60 & 75.38 & 79.98 & 90.50 & 58.60 & 55.80 & 71.22 & 69.77 \\
DDA~\citep{dda} & 69.50 & 82.40 & 90.90 & 83.80 & 81.65 & 91.70 & 90.10 & 87.80 & 90.30 & 89.98 & \underline{96.91} & \underline{98.10} & 66.50 & 66.80 & \underline{82.08} & 84.57 \\
GAPL~\citep{gapl} & 73.00 & 74.70 & 86.40 & \underline{88.50} & 80.65 & 96.60 & 90.90 & \textbf{97.40} & 84.30 & 92.30 & 96.09 & 94.20 & 63.60 & \underline{69.10} & 80.75 & 84.57 \\
DGS-Net~\citep{dgsnet} & 62.50 & 52.70 & 50.00 & 82.30 & 61.88 & \underline{98.10} & 45.10 & \underline{96.60} & 60.60 & 75.10 & 89.03 & 19.50 & 50.00 & 56.90 & 53.86 & 63.61 \\
BCNet~\citep{bcnet} & 69.90 & 80.50 & \underline{92.90} & \textbf{88.60} & \underline{82.98} & 96.90 & 96.20 & \underline{96.60} & \underline{96.70} & \underline{96.60} & 91.77 & 83.90 & 60.10 & 68.60 & 76.09 & \underline{85.22} \\
\midrule
\multicolumn{17}{>{\columncolor{black!5}}l}{\small\textbf{Vision-language detectors}} \\
OmniVL-Guard-2B~\citep{omnivlguard} & 93.71 & \underline{83.60} & 79.58 & 68.84 & 81.43 & 93.96 & 85.14 & 83.05 & 84.29 & 86.61 & 94.37 & 83.33 & 71.15 & 44.41 & 73.32 & 80.45 \\
UniGenDet~\citep{unigendet} & \underline{94.18} & 60.63 & 66.54 & 64.20 & 71.39 & 96.57 & \underline{96.54} & 84.12 & 61.30 & 84.63 & 92.64 & 84.54 & 67.84 & 48.75 & 73.44 & 76.49 \\
FakeVLM~\citep{fakevlm} & 91.54 & 70.30 & 70.27 & 77.98 & 77.52 & \textbf{99.38} & 60.86 & 92.76 & 68.86 & 80.47 & 93.06 & 87.61 & \underline{71.90} & 58.94 & 77.88 & 78.62 \\
\midrule
\multicolumn{17}{>{\columncolor{black!5}}l}{\small\textbf{Same backbone and training data (DINOv3-H, OpenFake 20K)}} \\
Frozen-feature reference & 77.51 & 82.82 & 87.78 & 80.57 & 82.17 & 88.33 & 97.78 & 84.18 & 92.85 & 90.79 & 82.76 & 89.28 & 76.44 & 70.67 & 79.79 & 84.25 \\
Standard BCE adaptation & 87.28 & 84.74 & 90.19 & 86.43 & 87.16 & 95.92 & 98.82 & 94.16 & 95.05 & 95.99 & 95.21 & 98.78 & 78.83 & 76.95 & 87.44 & 90.20 \\
SAFE$^\dagger$~\citep{safe} & 89.61 & 84.97 & 87.74 & 85.37 & 86.92 & 94.84 & 98.48 & 92.58 & 94.09 & 95.00 & 91.58 & 97.77 & 84.19 & 78.79 & 88.08 & 90.00 \\
Effort$^\dagger$~\citep{effort} & 89.60 & 92.31 & 91.35 & 87.91 & 90.29 & 95.35 & 98.73 & 92.66 & 96.16 & 95.73 & 94.19 & 98.93 & 83.66 & 79.73 & 89.13 & 91.72 \\
DDA-style data$^\dagger$~\citep{dda} & 79.59 & 82.64 & 88.59 & 85.27 & 84.02 & 94.52 & 96.80 & 90.38 & 91.57 & 93.32 & 93.90 & 98.62 & 75.56 & 79.60 & 86.92 & 88.09 \\
\cellcolor{black!8}\textbf{ForenEvolve} & \cellcolor{ResultLZero!16}\textbf{94.73} & \cellcolor{ResultLZero!16}\textbf{94.87} & \cellcolor{ResultLZero!16}\textbf{94.37} & \cellcolor{ResultLZero!16}88.21 & \cellcolor{ResultLZero!26}\textbf{93.05} & \cellcolor{ResultLOne!16}97.57 & \cellcolor{ResultLOne!16}\textbf{99.72} & \cellcolor{ResultLOne!16}96.42 & \cellcolor{ResultLOne!16}\textbf{98.40} & \cellcolor{ResultLOne!26}\textbf{98.03} & \cellcolor{ResultLTwo!16}\textbf{97.09} & \cellcolor{ResultLTwo!16}\textbf{99.26} & \cellcolor{ResultLTwo!16}\textbf{84.91} & \cellcolor{ResultLTwo!16}\textbf{86.52} & \cellcolor{ResultLTwo!26}\textbf{91.95} & \cellcolor{black!14}\textbf{94.34} \\
\bottomrule
\end{tabular}}
\par\smallskip
\parbox{\linewidth}{\footnotesize The last group uses our runs on DINOv3-H
and the 20K OpenFake split, with a linear readout, a training-selected threshold,
and the same evaluation; \blueedit{default} adapted rows train for two epochs. $^\dagger$Core recipe
transplanted onto this setting (Appendix~\ref{app:same-backbone}). Only ForenEvolve
from this group enters the bold and underline ranking.}
\endgroup
\vspace{-15pt}
\end{table}

\section{Experiments}
\label{sec:experiments}

\subsection{Experimental Setup}
\label{sec:experimental-setup}

\paragraph{Search configuration.}
The main search uses DINOv3-H+/16~\citep{dinov3}, hereafter DINOv3-H, with
Qwen3.8-27B and 20,000 class-balanced OpenFake~\citep{openfake} training images. It starts from a
linear readout of frozen raw-image features.
Six proposal streams, one T0, two T1, and three T2,
run for 40 rounds, giving 240 proposal opportunities. Each candidate has a
3,600-second execution limit, and the main search charges 105 worker-hours and
6.6M output tokens (Appendix~\ref{app:proposer-resources}). Training data and
development subsets remain
fixed throughout search.

\paragraph{Evaluation protocol.}
The main comparison covers 12 benchmarks, grouped by their role in search
(Table~\ref{tab:main-results}). \textbf{L0} provides four individual scores
under anonymous identifiers; \textbf{L1} enters only aggregate feedback;
\textbf{L2} contributes neither feedback nor detector selection.
The agent also receives eight anonymous processing scores from differently
treated copies of one image pool. It receives scores only, never benchmark
images or features. Because the L0 and L1 search subsets are part of their
full-coverage evaluations, we treat L0 and L1 as feedback benchmarks and L2 as
the held-out test. The detector is selected by its development objective $J$
and evaluated with a fixed threshold chosen on training data.
Appendix~\ref{app:experimental-protocol} specifies the development subsets,
full-coverage evaluation, and additional collections in aggregate feedback.

\paragraph{Baselines and metrics.}
We compare dedicated image detectors and vision-language detectors. On DINOv3-H
and the same 20K OpenFake split, we also train a frozen-feature readout,
standard BCE adaptation, and three state-of-the-art recipes transplanted onto
this setting: Effort's orthogonal-subspace adaptation~\citep{effort}, SAFE's
training transformations~\citep{safe}, and DDA-style aligned training
data~\citep{dda} (Appendix~\ref{app:same-backbone}).
We report pooled balanced accuracy (bACC), the mean of real- and fake-image
accuracy within each benchmark, with equal benchmark weights in aggregate
results. The objective $J$ combines source and processing performance
(Equation~\ref{eq:search-objective}). Baseline evaluation protocols and
resource accounting appear in Appendix~\ref{app:experimental-protocol}.

\subsection{Main Results}
\label{sec:main-results}

\paragraph{Detection performance.}
The round-35 detector ranks first on nine of the 12 benchmarks, with an
overall mean of 94.34\% against 85.22\% for the strongest published detector,
BCNet (Table~\ref{tab:main-results}). On the other three, all feedback
benchmarks, it trails the best score by 0.39--1.81 points.
Its margin holds where search receives
no feedback: it ranks first on all four L2 benchmarks, with a mean of 91.95\%
against 82.08\% for DDA, a 9.87-point margin close to its 10.07-point margin
on L0, where per-benchmark feedback is available. Under the threshold-free
AUROC, its L2 mean is 96.91\% against 87.19\% for the best published detector,
so the held-out advantage holds for score ranking as well as for the
fixed-threshold decision.
Appendix~\ref{app:robustness} analyzes robustness to image processing: under
JPEG compression, resizing, and Gaussian blur stronger than the feedback
conditions, the detector keeps the highest mean bACC \rev{among the evaluated detectors} at
every tested setting.
Appendix~\ref{app:additional-results} reports AUROC;
Appendix~\ref{app:per-generator} gives generator and source-subset bACC.

\paragraph{Gains from search.}
\rev{The discovered program leads \blueedit{the default same-backbone baselines} on all 12 benchmarks in
both bACC and AUROC (Tables~\ref{tab:main-results}
and~\ref{tab:main-auroc}). These runs separate the contribution of search from
that of the backbone, which already rivals published detectors as a frozen
readout (84.25\%). The program} exceeds standard BCE adaptation by 4.14 points
overall and \blueedit{4.51} points on L2, and the strongest \blueedit{default} transplanted recipe, Effort,
by 2.62 points overall (95\% bootstrap CI 2.17--3.03) and 2.82 points on L2.
\blueedit{After 30 tuning trials per baseline and with the same three-view
readout, the program leads SAFE, the strongest baseline overall, by 1.18 points
overall and 1.11 on L2, and DDA-style, the strongest L2 baseline, by 0.98
on L2 (Table~\ref{tab:recipe-readout-tuning} in
Appendix~\ref{app:same-backbone}).}
During search, best observed $J$ rises from 0.8830
to 0.9644, with gains in both source and processing means;
Section~\ref{sec:experiment-traces} follows the experiments that produced the
final recipe.

\subsection{Ablation Studies}
\label{sec:experiment-ablations}

\begin{table}[t]
\centering\small
\caption{\textbf{Framework ablations and public frameworks.} All rows search the three capability tiers with the same 240-proposal budget; Full is the main run. $\Delta J=J-J_0$ with $J_0=0.8830$; parentheses give $100\Delta J/J_0$. $\Delta$ columns give the bACC (\%) decrease from Full in points. $\dagger$: removes research cards, single-component edits, and question continuation (Appendix~\ref{app:framework-ablations}).}
\label{tab:experiment-ablations}
\begingroup
\definecolor{StudyLZero}{HTML}{53799C}
\definecolor{StudyLOne}{HTML}{528673}
\definecolor{StudyLTwo}{HTML}{B78746}
\definecolor{StudyGain}{HTML}{766989}
\definecolor{StudyAccent}{HTML}{247E73}
\definecolor{StudyMuted}{HTML}{57616B}
\definecolor{StudyRule}{HTML}{C4CCD2}
\makeatletter
\let\StudySavedRuleColor\CT@arc@
\newcommand{\StudyRestoreRuleColor}{\global\let\CT@arc@\StudySavedRuleColor}
\makeatother
\arrayrulecolor{StudyRule}
\setlength{\arrayrulewidth}{0.35pt}
\setlength{\tabcolsep}{3pt}
\renewcommand{\arraystretch}{1.14}
\newcommand{\StudyKey}[1]{\cellcolor{StudyAccent!10}\textbf{#1}}
\newcommand{\StudyBand}[2]{\multicolumn{#1}{@{}>{\columncolor{black!5}[0pt][0pt]}l@{}}{\strut\textbf{#2}}}
\newcommand{\StudyLabel}[1]{\begin{tabular}[c]{@{}l@{}}#1\end{tabular}}

\resizebox{\linewidth}{!}{%
\begin{tabular}{@{}lr>{\columncolor{StudyGain!6}}r>{\columncolor{StudyLZero!6}}r>{\columncolor{StudyLZero!6}\color{StudyMuted}}r>{\columncolor{StudyLOne!6}}r>{\columncolor{StudyLOne!6}\color{StudyMuted}}r>{\columncolor{StudyLTwo!7}}r>{\columncolor{StudyLTwo!7}\color{StudyMuted}}r>{\columncolor{black!5}}r>{\columncolor{black!5}[\tabcolsep][0pt]\color{StudyMuted}}r@{}}
\toprule
\multirow{2}{*}{\textbf{Strategy}}
& \multicolumn{2}{>{\columncolor{StudyGain!12}}c}{\textbf{Search objective}}
& \multicolumn{2}{>{\columncolor{StudyLZero!18}}c}{\textbf{L0}}
& \multicolumn{2}{>{\columncolor{StudyLOne!18}}c}{\textbf{L1}}
& \multicolumn{2}{>{\columncolor{StudyLTwo!20}}c}{\textbf{L2}}
& \multicolumn{2}{>{\columncolor{black!12}[\tabcolsep][0pt]}c@{}}{\textbf{All}} \\
\cmidrule(lr){2-3}\cmidrule(lr){4-5}\cmidrule(lr){6-7}\cmidrule(lr){8-9}\cmidrule(l){10-11}
& Selected $J\uparrow$ & Gain $\Delta J\uparrow$ & bACC$\uparrow$ & $\Delta\downarrow$ & bACC$\uparrow$ & $\Delta\downarrow$ & bACC$\uparrow$ & $\Delta\downarrow$ & bACC$\uparrow$ & $\Delta\downarrow$ \\
\midrule
\StudyKey{Full (main)} & \textbf{0.9644} & \textbf{0.0814 (+9.22\%)} & \textbf{93.05} & -- & \textbf{98.03} & -- & \textbf{91.95} & -- & \textbf{94.34} & -- \\
\blueedit{Aggregate feedback} & \blueedit{0.9633} & \blueedit{0.0803 (+9.09\%)} & \blueedit{92.52} & \blueedit{0.53} & \blueedit{97.40} & \blueedit{0.63} & \blueedit{90.54} & \blueedit{1.41} & \blueedit{93.49} & \blueedit{0.85} \\
\blueedit{No research card} & \blueedit{0.9505} & \blueedit{0.0675 (+7.64\%)} & \blueedit{90.86} & \blueedit{2.19} & \blueedit{97.43} & \blueedit{0.60} & \blueedit{89.79} & \blueedit{2.16} & \blueedit{92.69} & \blueedit{1.65} \\
No hypothesis protocol$^{\dagger}$ & 0.9493 & 0.0663 (+7.51\%) & 90.30 & \blueedit{2.75} & 96.86 & 1.17 & 88.09 & 3.86 & 91.75 & 2.59 \\
\blueedit{Unconstrained revision} & \blueedit{0.9585} & \blueedit{0.0755 (+8.55\%)} & \blueedit{92.31} & \blueedit{0.74} & \blueedit{97.56} & \blueedit{0.47} & \blueedit{87.96} & \blueedit{3.99} & \blueedit{92.61} & \blueedit{1.73} \\
\blueedit{Archive restarts} & \blueedit{0.9542} & \blueedit{0.0712 (+8.06\%)} & \blueedit{91.35} & \blueedit{1.70} & \blueedit{97.37} & \blueedit{0.66} & \blueedit{87.77} & \blueedit{4.18} & \blueedit{92.16} & \blueedit{2.18} \\
Independent proposals & 0.9507 & 0.0677 (+7.67\%) & 90.84 & \blueedit{2.21} & 97.31 & \blueedit{0.72} & 87.95 & \blueedit{4.00} & 92.04 & 2.30 \\
\blueedit{Generic archive search} & \blueedit{0.9585} & \blueedit{0.0755 (+8.55\%)} & \blueedit{92.03} & \blueedit{1.02} & \blueedit{97.61} & \blueedit{0.42} & \blueedit{90.78} & \blueedit{1.17} & \blueedit{93.47} & \blueedit{0.87} \\
\midrule
OpenEvolve & 0.9511 & 0.0681 (+7.71\%) & 90.83 & \blueedit{2.22} & 96.99 & 1.04 & 87.99 & 3.96 & 91.94 & 2.40 \\
ShinkaEvolve & 0.9521 & 0.0691 (+7.83\%) & 91.09 & 1.96 & 97.18 & 0.85 & 88.58 & 3.37 & 92.28 & 2.06 \\
\bottomrule
\end{tabular}}
\vspace{-15pt}
\StudyRestoreRuleColor
\endgroup
\end{table}

\paragraph{Framework controls.}
\rev{Full exceeds every control and both public frameworks in $J$ and in mean bACC
at every feedback level (Table~\ref{tab:experiment-ablations}).}
All controls share the main run's backbone, proposer, training set,
three-tier space, objective, and evaluation protocol, with six streams and
40 rounds starting from the frozen-feature design. Aggregate feedback hides condition
scores; unconstrained revision allows multi-component edits; archive
restarts assign fresh questions without parents but retain history.
Independent proposals remove history, while generic archive search retains
code and scalar scores without the hypothesis protocol. The no-protocol arm
removes research cards, single-component edits, and question continuation
together. \blueedit{Removing only the research card lowers overall bACC by
1.65 points and L2 bACC by 2.16 points
(Table~\ref{tab:experiment-ablations}). The advantage over Generic persists
across three independent searches per arm
(Appendix~\ref{app:repeated-searches}).} Appendix~\ref{app:framework-ablations} specifies the protocols
and evaluated candidates. OpenEvolve~\citep{openevolve} and
ShinkaEvolve~\citep{shinkaevolve} run in the same setting with only the search
framework replaced.

\begin{wrapfigure}{r}{0.46\textwidth}
\vspace{-10pt}
\centering
\includegraphics[width=\linewidth]{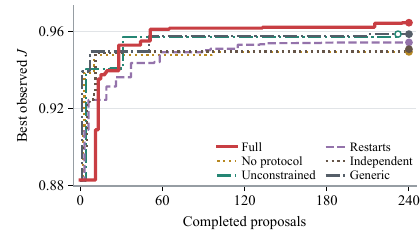}
\vspace{-25pt}
\caption{\textbf{Framework search progress.} Best $J$ by completed
proposals, including failures.}
\label{fig:search-progress}
\vspace{-16pt}
\end{wrapfigure}

\paragraph{Sustained improvement.}
Full keeps improving after generic archive search plateaus
(Figure~\ref{fig:search-progress}). \blueedit{Generic archive search leads Full}
after 50 completed proposals ($J_{50}=0.9574$ vs.\ 0.9549 for Full) but then
plateaus from completion 75 through 209; Full crosses $J=0.96$ after 51
completions and produces \blueedit{31 scored programs above this level}.
Its advantage thus comes from developing strong designs further once
they appear, the behavior that experimental lineages are built to support.
Appendix~\ref{app:framework-patterns} connects these trajectories
to the agents' program revisions\blueedit{; Appendix~\ref{app:framework-progress}
reports the detectors available at smaller proposal budgets}.

\paragraph{Gains beyond the feedback suite.}
\blueedit{For every control and public framework, Full's mean bACC advantage
is larger on L2 than on L1: the gaps are 1.17--4.18 points on L2, compared
with 0.42--1.17 on L1.} Together with the
search curves, this result links the organization of experiments to
improvements that extend beyond the feedback suite.

\begin{table}[t]
\centering
\small
\caption{\textbf{Search with different editable capabilities.}
Each configuration uses 30 proposal opportunities and the same frozen-feature
reference ($J=0.8830$). $\Delta J$ is the best observed gain;
L0, L1, L2, and All report mean bACC (\%). Bold scores mark column maxima.}
\label{tab:experiment-search-space}
\begingroup
\definecolor{StudyLZero}{HTML}{53799C}
\definecolor{StudyLOne}{HTML}{528673}
\definecolor{StudyLTwo}{HTML}{B78746}
\definecolor{StudyGain}{HTML}{766989}
\definecolor{StudyAccent}{HTML}{247E73}
\definecolor{StudyMuted}{HTML}{57616B}
\definecolor{StudyRule}{HTML}{C4CCD2}
\makeatletter
\let\StudySavedRuleColor\CT@arc@
\newcommand{\StudyRestoreRuleColor}{\global\let\CT@arc@\StudySavedRuleColor}
\makeatother
\arrayrulecolor{StudyRule}
\setlength{\arrayrulewidth}{0.35pt}
\setlength{\tabcolsep}{3pt}
\renewcommand{\arraystretch}{1.14}
\newcommand{\StudyKey}[1]{\cellcolor{StudyAccent!10}\textbf{#1}}
\newcommand{\StudyBand}[2]{\multicolumn{#1}{@{}>{\columncolor{black!5}[0pt][0pt]}l@{}}{\strut\textbf{#2}}}
\newcommand{\StudyLabel}[1]{\begin{tabular}[c]{@{}l@{}}#1\end{tabular}}

\fontsize{8.5}{10}\selectfont
\setlength{\tabcolsep}{2.8pt}
\renewcommand{\arraystretch}{1.0}
\begin{tabular*}{0.8\linewidth}{@{\extracolsep{\fill}}ll|r>{\columncolor{StudyGain!6}}r|
>{\columncolor{StudyLZero!6}}r|
>{\columncolor{StudyLOne!6}}r|
>{\columncolor{StudyLTwo!7}}r|
>{\columncolor{black!5}[\tabcolsep][0pt]}r@{}}
\toprule
\multirow{2}{*}{\textbf{Available edits}} & \multirow{2}{*}{\textbf{Streams}}
& \multicolumn{2}{>{\columncolor{StudyGain!12}}c|}{\textbf{Search objective}}
& \multicolumn{4}{>{\columncolor{black!5}[\tabcolsep][0pt]}c@{}}{\textbf{Mean bACC (\%)}} \\
\cmidrule(lr){3-4}\cmidrule(l){5-8}
& & Best $J\uparrow$ & $\Delta J\uparrow$
& \cellcolor{StudyLZero!18}\textbf{L0}$\uparrow$
& \cellcolor{StudyLOne!18}\textbf{L1}$\uparrow$
& \cellcolor{StudyLTwo!20}\textbf{L2}$\uparrow$
& \cellcolor{black!12}\textbf{All}$\uparrow$ \\
\midrule
Frozen views/readouts & T0, T0 & 0.9029 & 0.0199 & 86.34 & 92.75 & 82.60 & 87.23 \\
+ Training-image edits & T0, T1 & 0.9032 & 0.0202 & 85.49 & 92.40 & 82.10 & 86.66 \\
\StudyKey{+ Backbone adaptation} & T2, T2 & \textbf{0.9526} & \textbf{0.0696} & \textbf{91.24} & \textbf{96.86} & \textbf{88.97} & \textbf{92.36} \\
\bottomrule
\end{tabular*}
\StudyRestoreRuleColor
\endgroup
\vspace{-15pt}
\end{table}

\paragraph{Editable capabilities.}
Opening backbone adaptation yields the largest gain at 30 proposals
(Table~\ref{tab:experiment-search-space}). The three searches share the
frozen-feature reference and evaluation protocol. With frozen features,
training-image edits change only the examples used to fit the readout, and
they add little objective gain (0.0202 vs.\ 0.0199). Once the backbone can
adapt, the same edits shape what it learns: two T2 streams reach 3.4 times the
gain of the T0/T1 configuration and higher bACC at every feedback level, and
the final recipe's resampling is one such edit
(Section~\ref{sec:experiment-traces}).

\subsection{Search across Models and Training Sources}
\label{sec:experiment-generality}

\begin{table}[t]
\centering
\small
\caption{\textbf{Search across models and training sources.}
Gains use run-specific frozen-feature references for (a,c) and a shared
$J_0=0.8830$ for (b). $\Delta J=J_{\mathrm{best}}-J_0$, with
$100\Delta J/J_0$ in parentheses. bACC is in percent; shaded settings use
the main run. Best search outcomes and bACC within each block are bold.}
\label{tab:experiment-generality}
\vspace{-10pt}
\begingroup
\definecolor{StudyLZero}{HTML}{53799C}
\definecolor{StudyLOne}{HTML}{528673}
\definecolor{StudyLTwo}{HTML}{B78746}
\definecolor{StudyGain}{HTML}{766989}
\definecolor{StudyAccent}{HTML}{247E73}
\definecolor{StudyMuted}{HTML}{57616B}
\definecolor{StudyRule}{HTML}{C4CCD2}
\makeatletter
\let\StudySavedRuleColor\CT@arc@
\newcommand{\StudyRestoreRuleColor}{\global\let\CT@arc@\StudySavedRuleColor}
\makeatother
\arrayrulecolor{StudyRule}
\setlength{\arrayrulewidth}{0.35pt}
\setlength{\tabcolsep}{3pt}
\renewcommand{\arraystretch}{1.14}
\newcommand{\StudyKey}[1]{\cellcolor{StudyAccent!10}\textbf{#1}}
\newcommand{\StudyBand}[2]{\multicolumn{#1}{@{}>{\columncolor{black!5}[0pt][0pt]}l@{}}{\strut\textbf{#2}}}
\newcommand{\StudyLabel}[1]{\begin{tabular}[c]{@{}l@{}}#1\end{tabular}}

\fontsize{8.5}{10}\selectfont
\setlength{\tabcolsep}{2.8pt}
\renewcommand{\arraystretch}{1.0}
\begin{tabular*}{0.75\linewidth}{@{\extracolsep{\fill}}l|>{\color{StudyMuted}}rr>{\columncolor{StudyGain!6}}r|
>{\columncolor{StudyLZero!6}}r|
>{\columncolor{StudyLOne!6}}r|
>{\columncolor{StudyLTwo!7}}r|
>{\columncolor{black!5}[\tabcolsep][0pt]}r@{}}
\toprule
\multirow{2}{*}{\textbf{Setting}}
& \multicolumn{3}{>{\columncolor{StudyGain!12}}c|}{\textbf{Search objective}}
& \multicolumn{4}{>{\columncolor{black!5}[\tabcolsep][0pt]}c@{}}{\textbf{Mean bACC (\%)}} \\
\cmidrule(lr){2-4}\cmidrule(l){5-8}
& $J_0$ & $J_{\mathrm{best}}\uparrow$ & Gain $\Delta J\uparrow$
& \cellcolor{StudyLZero!18}\textbf{L0}$\uparrow$
& \cellcolor{StudyLOne!18}\textbf{L1}$\uparrow$
& \cellcolor{StudyLTwo!20}\textbf{L2}$\uparrow$
& \cellcolor{black!12}\textbf{All}$\uparrow$ \\
\midrule
\StudyBand{8}{(a) Visual backbone} \\
\StudyKey{DINOv3-H} & 0.8830 & \textbf{0.9644} & 0.0814 (9.22\%) & \textbf{93.05} & \textbf{98.03} & \textbf{91.95} & \textbf{94.34} \\
DINOv3-L & 0.8636 & 0.9410 & 0.0774 (8.96\%) & 89.87 & 94.48 & 86.49 & 90.28 \\
DINOv2-L & 0.7368 & 0.8916 & \textbf{0.1548 (21.01\%)} & 82.20 & 83.68 & 82.37 & 82.75 \\
CLIP-L & 0.7622 & 0.8767 & 0.1145 (15.02\%) & 82.57 & 83.73 & 77.04 & 81.11 \\
ResNet-50 & 0.6987 & 0.8243 & 0.1256 (17.98\%) & 76.02 & 72.95 & 71.68 & 73.55 \\
\midrule
\StudyBand{8}{(b) Language-model proposer} \\
\StudyKey{Qwen3.8-27B} & 0.8830 & \textbf{0.9644} & \textbf{0.0814 (9.22\%)} & \textbf{93.05} & \textbf{98.03} & 91.95 & \textbf{94.34} \\
DeepSeek-Flash & 0.8830 & 0.9581 & 0.0751 (8.51\%) & 92.02 & 97.61 & \textbf{92.03} & 93.89 \\
GPT-5.6-Terra & 0.8830 & 0.9548 & 0.0718 (8.13\%) & 91.47 & 97.53 & 89.51 & 92.84 \\
\midrule
\StudyBand{8}{(c) Training set (20K images)} \\
\StudyKey{OpenFake} & 0.8830 & \textbf{0.9644} & 0.0814 (9.22\%) & \textbf{93.05} & 98.03 & \textbf{91.95} & \textbf{94.34} \\
GenImage & 0.7933 & 0.8919 & 0.0986 (12.43\%) & 89.75 & \textbf{98.36} & 89.68 & 92.60 \\
Community Forensics & 0.7509 & 0.9026 & \textbf{0.1517 (20.20\%)} & 86.31 & 95.92 & 87.66 & 89.97 \\
\bottomrule
\end{tabular*}
\vspace{-15pt}
\StudyRestoreRuleColor
\endgroup
\end{table}

\paragraph{Visual backbones.}
Search raises $J$ for all five backbones
(Table~\ref{tab:experiment-generality}a) and their mean bACC at every feedback
level (Table~\ref{tab:backbone-benchmarks} in
Appendix~\ref{app:configuration-results}). Each uses 240 proposals from a
frozen-feature reference, with LoRA for Transformers and full fine-tuning
for ResNet-50~\citep{resnet}. DINOv2-L~\citep{dinov2} gains the most in $J$,
while DINOv3-H retains the strongest endpoint: search complements a strong
initial representation. Gains also extend to CLIP-L~\citep{clip} and
convolutional features. Appendix~\ref{app:model-trajectories} follows the
designs found for each backbone.
\blueedit{The fixed R35 recipe also improves bACC over standard BCE on all
three other Transformer backbones, both overall and on L2, without further
search (Appendix~\ref{app:recipe-reuse}).}

\paragraph{Language-model proposers.}
With DINOv3-H and OpenFake fixed, all three proposers improve $J$ by
0.072--0.081 from the shared reference, and DeepSeek-Flash exceeds
the main run on L2 (92.03\% vs.\ 91.95\%;
Table~\ref{tab:experiment-generality}b). Their recipes differ: DeepSeek
combines three views with rank-16 adaptation, while Terra uses two views and
rank eight, so the loop reaches strong detectors through different paths. Their trajectories and resource use are reported in
Appendices~\ref{app:proposer-traces} and~\ref{app:proposer-resources}.

\paragraph{Training sets.}
We use 20,000 class-balanced images from OpenFake, GenImage~\citep{genimage},
or Community Forensics~\citep{communityforensics}. Each search improves $J$ over its reference (Table~\ref{tab:experiment-generality}c). OpenFake
yields the strongest detector \rev{both overall and on L2}. Across Table~\ref{tab:experiment-generality},
settings that start below $J_0=0.80$ gain at least \rev{0.098} in $J$, while those
starting above 0.86 gain at most \rev{0.082}: search adds most where the initial representation or data leave the most room.

\subsection{Analysis of the Search Process}
\label{sec:experiment-traces}

\begin{figure}[t]
\centering
\includegraphics[width=\linewidth]{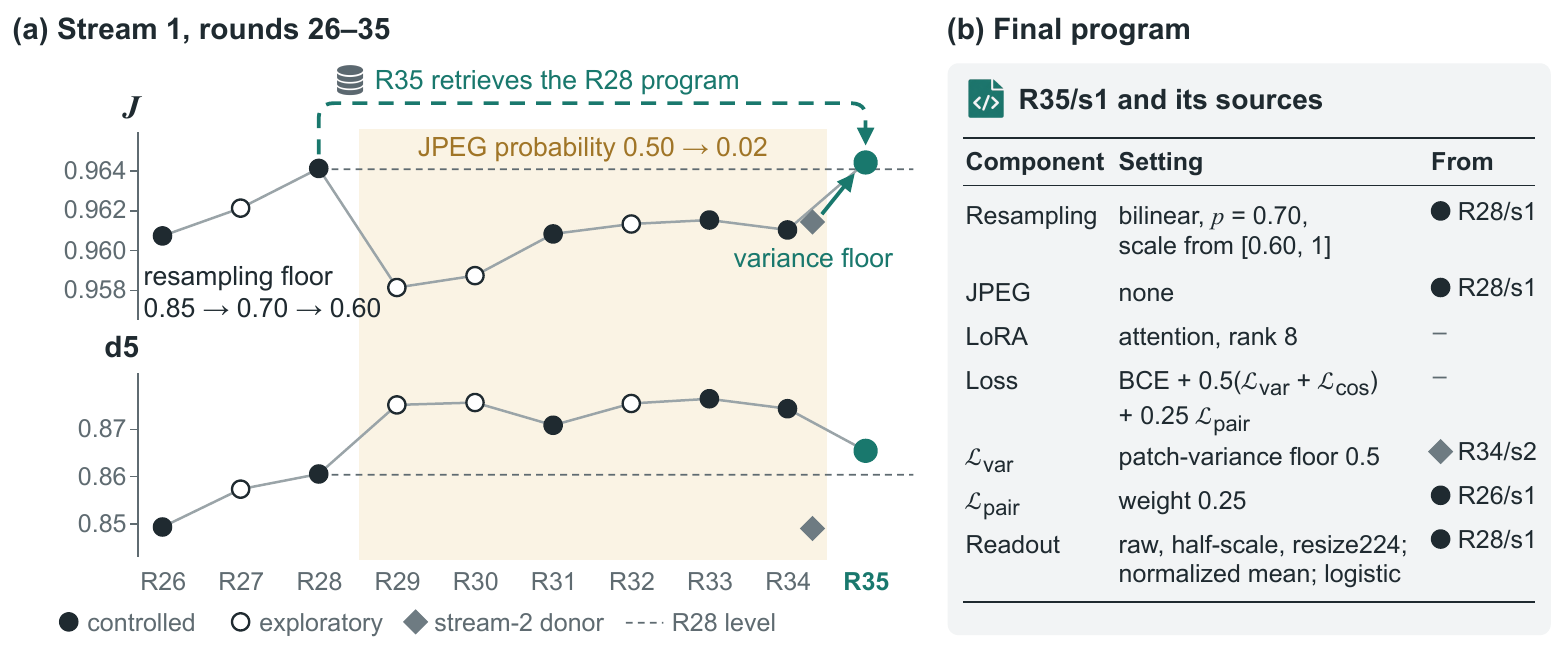}
\vspace{-10pt}
\caption{\textbf{Experimental evidence in program revision.}
(a)~$J$ and \texttt{d5} for stream~1 in rounds
26--35; filled markers are controlled revisions and hollow markers exploratory
ones. The JPEG trials (shaded) raise \texttt{d5} but lower $J$; at R35 the agent
retrieves the R28 program and adds the variance floor from R34/s2. (b)~The final
program and the experiments its components come from.}
\label{fig:search-lineage}
\vspace{-10pt}
\end{figure}

\paragraph{How experiments inform revisions.}
\blueedit{It is practical to conduct hypothesis-driven self-evolution for
AIGC detection: label-preserving transformations of the same images
measure processing sensitivity with identity and source fixed.
Figure~\ref{fig:search-lineage} traces how these measurements inform later
designs.} In a controlled
revision, lowering the resampling floor from 0.70 to 0.60 improves
both $J$ and the weakest processing score, \texttt{d5}. Later JPEG-augmentation
trials improve \blueedit{the joint \texttt{d5} score (mean AUROC and bACC)}
but reduce $J$. At round 35, the agent retrieves the no-JPEG program and a patch-variance-floor loss from another stream,
combining them into the highest-$J$ detector.
Appendix~\ref{app:trace-analysis} documents the retrieval events and code
changes; Appendix~\ref{app:discovered-recipe} specifies the final detector.

\paragraph{Tradeoffs hidden by $J$.}
Condition-level feedback exposes tradeoffs that the objective hides. In the
GenImage run, a patch-geometry revision raises $J$ by only 0.0018, while its
processing mean rises by 0.0116 and in-domain development AUROC falls by
0.0041. Its research card predicted a processing gain below 0.003, so the
record captures both the robustness--ranking tradeoff and an underestimated
processing benefit (Appendix~\ref{app:genimage-hypothesis}).
\blueedit{Removing condition-level feedback lowers L2 bACC by 1.41 points
(Table~\ref{tab:experiment-ablations}), supporting its use in detector
self-evolution. Detector findings appear in
Appendices~\ref{app:model-trajectories} and~\ref{app:recipe-reuse}.}

\section{Conclusion}
\label{sec:conclusion}

We introduced ForenEvolve, a framework for hypothesis-driven evolution of
AI-generated image detector programs. Each revision is registered as a test
with a predicted outcome, controlled comparisons across image sources and
processed copies of the same images show where it helps or fails, and
experimental lineages carry the resulting evidence into later revisions.
The discovered detector reaches 94.34\% mean balanced accuracy across
12 public benchmarks, ranks first on all four benchmarks excluded from
search, and outperforms standard adaptation (by 4.14 percentage points) and
\blueedit{the default configurations of} three transplanted state-of-the-art recipes on the same backbone and data.
With the number of experiments held fixed, their organization shapes how far detector gains extend beyond the feedback used
during search. Temporal holdouts from newly released generators and repeated
\blueedit{searches of the remaining controls} are natural next tests of this principle
(Appendix~\ref{app:limitations}).



\bibliographystyle{iclr2027_conference}
\begingroup
\raggedright
\bibliography{refs}
\endgroup

\appendix
\clearpage
\addtocontents{toc}{\protect\setcounter{tocdepth}{2}}
\begingroup
\renewcommand{\contentsname}{Appendix Contents}
\pdfbookmark[0]{Appendix Contents}{appendix-contents}
\tableofcontents
\endgroup
\clearpage

\section{Method and Agent Implementation}
\label{app:method}

This section specifies how the agent turns a forensic hypothesis into an
executable comparison and carries its outcome into subsequent revisions.

\subsection{Programmable Interfaces and Execution}
\label{app:program-interfaces}
\label{app:execution}

Every detector program declares its tier and feature views and implements
\texttt{fit(train)} and \texttt{score(data)}. Views expose raw-image,
multiscale, frequency, and residual representations; the readout determines
how their features contribute to an image's score.
Table~\ref{tab:program-capabilities} specifies the editable components and
training sequence for each tier. Candidate training changes within this
interface, while the evaluator retains the same images and processing
conditions for program comparisons.

\begin{table}[t]
\centering
\small
\caption{\textbf{Detector-program interfaces.} Higher tiers inherit the
editable components of lower tiers. All tiers return a fitted per-image
scoring function.}
\label{tab:program-capabilities}
\definecolor{AppLZero}{HTML}{53799C}
\definecolor{AppLOne}{HTML}{528673}
\definecolor{AppLTwo}{HTML}{B78746}
\definecolor{AppAccent}{HTML}{247E73}
\definecolor{AppMuted}{HTML}{57616B}
\definecolor{AppRule}{HTML}{C4CCD2}
\definecolor{AppHeader}{HTML}{E9EEF2}
\definecolor{AppStripe}{HTML}{F5F7F8}
\makeatletter
\let\AppSavedRuleColor\CT@arc@
\newcommand{\AppRestoreRuleColor}{\global\let\CT@arc@\AppSavedRuleColor}
\makeatother
\arrayrulecolor{AppRule}
\setlength{\arrayrulewidth}{0.35pt}
\setlength{\tabcolsep}{4pt}
\renewcommand{\arraystretch}{1.12}
\fontsize{9}{10.5}\selectfont
\newcommand{\AppKey}[1]{\cellcolor{AppAccent!12}\textbf{#1}}
\newcommand{\AppLabel}[1]{\shortstack[l]{#1}}
\newcommand{\AppBand}[2]{\multicolumn{#1}{@{}>{\columncolor{AppHeader}[0pt][0pt]}l@{}}{\strut\textbf{#2}}}

\begin{tabular}{@{}>{\raggedright\arraybackslash\bfseries}p{.07\linewidth}|>{\raggedright\arraybackslash}p{.46\linewidth}|>{\raggedright\arraybackslash}p{.42\linewidth}@{}}
\toprule
\rowcolor{AppHeader}
\textbf{Tier} & \textbf{Editable components} & \textbf{Training sequence} \\
\midrule
T0 & Views, feature combination, readout, readout-training loss, score transformation
   & Fit the readout on frozen features. \\
\rowcolor{AppStripe}
T1 & T0 plus training-image operations and a synthesis plan
   & Rebuild training features, then fit the readout. \\
T2 & T1 plus backbone adaptation configuration and a programmable adaptation loss
   & Adapt the backbone, re-extract features, then fit the readout. \\
\bottomrule
\end{tabular}
\AppRestoreRuleColor
\end{table}

Training-image operations act before cropping and feature encoding through
\texttt{train\_image\_op(image, rng)}. A synthesis plan specifies operations
and sample counts for additional training examples. For T2, the programmable
\texttt{adapt\_loss(batch, head)} receives pooled features, optional patch
features, images, labels, and group and pair identifiers, together with a
temporary linear head. Each candidate starts from the chosen backbone's
pretrained weights. Transformers optimize LoRA parameters and the temporary
head; ResNet-50 optimizes the full backbone and head. After adaptation, the
runner discards the temporary head, extracts features with the adapted
backbone, and fits the program's final readout. This separates the objective
used to learn forensic features from the rule used to combine them at
inference.

Prototype execution runs in a CPU sandbox with read-only access to program
sources, registered implementations, and the training and OpenFake
development feature caches. It has temporary scratch space but no network
or GPU access. The runner separately performs train-only preflight checks,
GPU adaptation, and scoring; benchmark images and features are supplied at
the scoring stage rather than exposed through the prototype tool.

Execution checks test score reproducibility and independence from evaluation
labels and batch composition. Refitting the readout twice on identical
training features must produce a maximum absolute score difference below
$10^{-9}$; permuting evaluation labels permits a shift of at most $10^{-9}$,
and changing batch composition permits at most $10^{-5}$.
Evaluation matches row identities across candidates and uses a
training-selected threshold fixed across benchmarks
(Appendix~\ref{app:checkpoint-selection}).

\subsection{Proposal Context and Research Cards}
\label{app:proposal-context}

The proposal context pairs prior designs with the measurements needed to
decide what to test next (Table~\ref{tab:proposal-context}). Local records
retain predictions and falsification criteria, while strong programs from
other streams provide components to inspect and reuse. The agent can open
their source and retrieve experimental observations or literature before
registering its next research card.

\begin{table}[t]
\centering
\small
\caption{\textbf{Context for a proposal.} Completed experiments supply
both design references and evidence for the next test.}
\label{tab:proposal-context}
\definecolor{AppLZero}{HTML}{53799C}
\definecolor{AppLOne}{HTML}{528673}
\definecolor{AppLTwo}{HTML}{B78746}
\definecolor{AppAccent}{HTML}{247E73}
\definecolor{AppMuted}{HTML}{57616B}
\definecolor{AppRule}{HTML}{C4CCD2}
\definecolor{AppHeader}{HTML}{E9EEF2}
\definecolor{AppStripe}{HTML}{F5F7F8}
\makeatletter
\let\AppSavedRuleColor\CT@arc@
\newcommand{\AppRestoreRuleColor}{\global\let\CT@arc@\AppSavedRuleColor}
\makeatother
\arrayrulecolor{AppRule}
\setlength{\arrayrulewidth}{0.35pt}
\setlength{\tabcolsep}{4pt}
\renewcommand{\arraystretch}{1.12}
\fontsize{9}{10.5}\selectfont
\newcommand{\AppKey}[1]{\cellcolor{AppAccent!12}\textbf{#1}}
\newcommand{\AppLabel}[1]{\shortstack[l]{#1}}
\newcommand{\AppBand}[2]{\multicolumn{#1}{@{}>{\columncolor{AppHeader}[0pt][0pt]}l@{}}{\strut\textbf{#2}}}

\begin{tabular}{@{}>{\raggedright\arraybackslash\bfseries}p{.17\linewidth}|>{\raggedright\arraybackslash}p{.45\linewidth}|>{\raggedright\arraybackslash}p{.33\linewidth}@{}}
\toprule
\rowcolor{AppHeader}
\textbf{Context} & \textbf{Information supplied} & \textbf{Use in the proposal} \\
\midrule
Assignment & Tier, experiment mode, current question, parent or control,
and execution allowance.
& Defines the revision to deliver. \\
\rowcolor{AppStripe}
Local history & Four most recent local experiments and the current
question's best measured program, with predictions and outcomes.
& Identifies the effect to test next. \\
Shared designs & Three highest-$J$ available programs, the best program
within each tier, and the promoted frontier.
& Supplies components and references for reuse. \\
\rowcolor{AppStripe}
Feedback & Anonymous source and processing scores, aggregate metrics,
diagnostics, matched differences, and execution outcomes.
& Locates gains, trade-offs, and implementation problems. \\
Retrievable records & Candidate source, experimental observations,
literature, and reference implementations.
& Connects an edit to its implementation and supporting evidence. \\
\bottomrule
\end{tabular}
\AppRestoreRuleColor
\end{table}

The main run starts from a frozen library of 830 literature and implementation
notes and nine verified code repositories registered at pinned revisions.
These resources describe published methods, training recipes, evaluation
protocols, \rev{and their reported results}. The mapping from anonymous
runtime scores to benchmark names is withheld from the agent. New search
observations enter a separate experimental archive, allowing retrieval to
combine prior technical knowledge with measurements from the current run.

A research card states the question, hypothesis, predicted outcome,
falsification criterion, proposed edit, and follow-up tests. It also names
the parent, executable control, and supporting sources.
Table~\ref{tab:research-card-example} condenses a recorded task and card from
round 28 of stream 1. The proposed resampling change targets the weak
processing score \texttt{d5}, with bounds on source ranking and overall
performance. Here processing spread is the maximum minus minimum score over
processed conditions; retention is their mean score divided by the
unprocessed reference. The card makes both the intended benefit and the
acceptable trade-offs explicit before measurement.

\begin{table}[t]
\centering
\small
\caption{\textbf{A prospective resampling test.} Task excerpt and
condensed research card for R28/s1, recorded before evaluation.
R27/s1 is the control.}
\label{tab:research-card-example}
\definecolor{AppLZero}{HTML}{53799C}
\definecolor{AppLOne}{HTML}{528673}
\definecolor{AppLTwo}{HTML}{B78746}
\definecolor{AppAccent}{HTML}{247E73}
\definecolor{AppMuted}{HTML}{57616B}
\definecolor{AppRule}{HTML}{C4CCD2}
\definecolor{AppHeader}{HTML}{E9EEF2}
\definecolor{AppStripe}{HTML}{F5F7F8}
\makeatletter
\let\AppSavedRuleColor\CT@arc@
\newcommand{\AppRestoreRuleColor}{\global\let\CT@arc@\AppSavedRuleColor}
\makeatother
\arrayrulecolor{AppRule}
\setlength{\arrayrulewidth}{0.35pt}
\setlength{\tabcolsep}{4pt}
\renewcommand{\arraystretch}{1.12}
\fontsize{9}{10.5}\selectfont
\newcommand{\AppKey}[1]{\cellcolor{AppAccent!12}\textbf{#1}}
\newcommand{\AppLabel}[1]{\shortstack[l]{#1}}
\newcommand{\AppBand}[2]{\multicolumn{#1}{@{}>{\columncolor{AppHeader}[0pt][0pt]}l@{}}{\strut\textbf{#2}}}

\begin{tabular}{@{}>{\raggedright\arraybackslash\bfseries}p{.19\linewidth}|>{\raggedright\arraybackslash}p{.77\linewidth}@{}}
\toprule
\rowcolor{AppHeader}
\textbf{Field} & \textbf{Recorded task or proposed test} \\
\midrule
Task excerpt & ``In controlled mode, read the entire required control
source and preserve everything except one named method or one class attribute'' \\
\rowcolor{AppStripe}
Question & Does lowering the training-resampling floor from 0.70 to 0.60
further improve \texttt{d5} while preserving source ranking? \\
Hypothesis & The preceding wider resampling band improved \texttt{d5}.
Stronger training rescaling should extend this gain and reduce processing
spread. \\
\rowcolor{AppStripe}
Edit & Change only \texttt{RESAMPLE\_MIN}; retain the kernel, operation
probability, adaptation loss, and readout. \\
Prediction & $\texttt{d5}\geq0.858$; processing spread $\leq0.104$;
mean development AUROC $\geq0.9925$; $J\geq0.960$;
processing retention $\geq0.965$. \\
\rowcolor{AppStripe}
Falsification and follow-up & If $\texttt{d5}<0.855$ and spread
$\geq0.105$, revert to the earlier floor and test JPEG.
If mean development AUROC $<0.990$ or $J<0.955$, narrow the resampling
range or reduce its application probability. \\
\bottomrule
\end{tabular}
\AppRestoreRuleColor
\end{table}

\subsection{Controlled Revisions and Experimental Continuation}
\label{app:continuation}

A controlled revision tests one component within an already measured
detector. Its control is the assigned parent in the same tier, with
available source and a completed evaluation. The declared target is
\texttt{fit}, \texttt{score}, \texttt{train\_image\_op},
\texttt{adapt\_loss}, or one class attribute. Before execution, the checker
normalizes class names and removes docstrings, then compares the two
abstract syntax trees with that target removed. The remaining structure
must match, and the target itself must differ. Open exploration permits
changes to several components; measured exploratory programs can become
controls for subsequent tests.

Concurrent streams share completed experiments, and each continuing stream
waits for its parent to finish. An unscored outcome triggers an implementation
repair. A scored exploratory parent can receive a controlled follow-up;
after a matched comparison, the agent receives the measured differences
and the card's proposed next tests. At the main run's two-experiment
checkpoint, a question continues while its best objective improves;
otherwise, the controller starts a new question using the accumulated
archive. Reproducing an earlier detector's per-image score vector prompts
a substantive revision.
Thus, the controller sets the experiment mode, while the agent chooses the
design to test within it.

For a matched pair, feedback links the declared edit to changes in $J$,
source scores, and processing scores. An observation writer makes this
comparison searchable alongside the earlier hypothesis and prediction.
The round-28 observation, for example, records a $0.0020$ increase in $J$
and a $0.0032$ increase in \texttt{d5} after lowering the resampling floor.
Later proposals can recover the tested change together with its conditional
effects; Appendix~\ref{app:trace-analysis} follows its use in the lineage
leading to the final detector.

\section{Experimental Protocol}
\label{app:experimental-protocol}

\subsection{Data and Feedback Visibility}
\label{app:data-visibility}

The main search uses 20,000 OpenFake training images, balanced between real
and generated classes, and a fixed in-domain development split of 2,773 real
and 1,913 generated images. The two splits have no shared image hashes.
Training data and in-domain development features support prototype execution;
benchmark evaluation remains under the runner's control.

Feedback levels describe how benchmark measurements enter the search.
L0 supplies four anonymous scores: \texttt{g1} is AIGI-Now, \texttt{g2}
AIGIBench, \texttt{g3} Chameleon, and \texttt{g4} SynthWildX.
L1, EvalGEN, and ForenSynths contribute only through aggregate feedback.
The broader development mean averages AUROC across these ten collections;
its joint-score companion uses those with at least 1,000 eligible images,
excluding ForenSynths. The processing pool contributes separately to $J$.
Runtime promotion requires an improvement in $J$, an in-domain joint score
within 0.01 of the incumbent, and a broader-development AUROC within 0.002
of the best previously promoted value. The four L2 benchmarks contribute
neither feedback nor detector selection.

Search subsets are sampled from the benchmark manifests, capped at 4,000
images per collection, and filtered for the declared multiscale views.
Their images are included in the corresponding full-coverage evaluations.
Search uses images with short sides of at least 448 pixels; final evaluation
upsamples smaller images to 448 and retains larger images at native size
before extracting the program's 224-pixel feature crops. AIGI-Now combines
its pixel-artifact and semantic subsets, and DailyBench-Fake denotes FakeBench.

The visibility split concerns search access; generator families and real-image
sources can recur across collections. For example, OpenFake training includes
FLUX and Stable Diffusion families. The available hash audit finds no exact
image overlap between the 51,636-image Community Forensics evaluation and
the 24,686-image OpenFake train/development pool, while both contain LAION
real images.

Processing feedback measures eight treatments of the same 1,640 images
(200 real and 1,440 fake images from eight generators).
Table~\ref{tab:feedback-processing} specifies their operations in order.
These conditions expose both individual degradations and combinations;
the separate six-benchmark robustness study varies degradation severity
across new evaluation supports (Appendix~\ref{app:robustness}).

\begin{table}[t]
\centering\small
\caption{\textbf{Processing conditions used in search feedback.}
Operations are applied left to right to the same image pool. Each resize factor
is relative to that operation's input; ``restore'' returns to its original dimensions.}
\label{tab:feedback-processing}
\definecolor{AppLZero}{HTML}{53799C}
\definecolor{AppLOne}{HTML}{528673}
\definecolor{AppLTwo}{HTML}{B78746}
\definecolor{AppAccent}{HTML}{247E73}
\definecolor{AppMuted}{HTML}{57616B}
\definecolor{AppRule}{HTML}{C4CCD2}
\definecolor{AppHeader}{HTML}{E9EEF2}
\definecolor{AppStripe}{HTML}{F5F7F8}
\makeatletter
\let\AppSavedRuleColor\CT@arc@
\newcommand{\AppRestoreRuleColor}{\global\let\CT@arc@\AppSavedRuleColor}
\makeatother
\arrayrulecolor{AppRule}
\setlength{\arrayrulewidth}{0.35pt}
\setlength{\tabcolsep}{4pt}
\renewcommand{\arraystretch}{1.12}
\fontsize{9}{10.5}\selectfont
\newcommand{\AppKey}[1]{\cellcolor{AppAccent!12}\textbf{#1}}
\newcommand{\AppLabel}[1]{\shortstack[l]{#1}}
\newcommand{\AppBand}[2]{\multicolumn{#1}{@{}>{\columncolor{AppHeader}[0pt][0pt]}l@{}}{\strut\textbf{#2}}}

\begin{tabular}{@{}>{\bfseries}l|>{\raggedright\arraybackslash}p{.86\linewidth}@{}}
\toprule
\rowcolor{AppHeader}
\textbf{ID} & \textbf{Treatment} \\
\midrule
\texttt{d0} & Reference RGB image \\
\rowcolor{AppStripe}
\texttt{d1} & JPEG quality 95 \\
\texttt{d2} & JPEG quality 75 \\
\rowcolor{AppStripe}
\texttt{d3} & Resize $0.70$ $\to$ restore $\to$ JPEG 95 \\
\texttt{d4} & Resize $0.85$ $\to$ JPEG 88 $\to$ WebP 92 \\
\rowcolor{AppStripe}
\texttt{d5} & Resize $0.70$ $\to$ JPEG 75 $\to$ resize $1.15$ $\to$ JPEG 85 \\
\texttt{d6} & Gaussian blur ($\sigma=0.6$) $\to$ Gaussian noise ($\sigma=2/255$) $\to$ JPEG 92 \\
\rowcolor{AppStripe}
\texttt{d7} & Center crop $0.90$ $\to$ restore $\to$ JPEG 90 \\
\bottomrule
\end{tabular}
\AppRestoreRuleColor
\end{table}

\subsection{Detector Selection and Evaluation}
\label{app:checkpoint-selection}

The main detector is \texttt{cand\_i3035\_s1\_0}, the round-35 program with
the highest valid development objective, $J=0.9644$. \blueedit{For Full, the
framework controls, and the public frameworks, final evaluation selects the
highest-$J$ valid program at the end of the run, with ties broken by candidate
name.} The runtime promotion checks above govern the frontier shown during
search. Full-coverage evaluation loads the selected program and its
archived adapter, re-extracts the original training features, and refits the
program's readout. Training-image operations apply only to the training
split. The adapter undergoes no further optimization.

The evaluation threshold maximizes training bACC over the unique score
quantiles at probabilities $0.01,0.02,\ldots,0.99$, as in search. The resulting
readout and threshold are then fixed across benchmarks.
Table~\ref{tab:evaluation-checkpoints} records the search and evaluation
thresholds for the discovered detector and its two same-backbone references.
The full-coverage readouts are training-side refits, with the archived
adaptation states retained where applicable.

\begin{table}[t]
\centering\small
\caption{\textbf{Search and full-coverage evaluation states.} All three
readouts are refitted on the original training split for full evaluation.
Thresholds are selected from training scores and fixed across benchmarks.}
\label{tab:evaluation-checkpoints}
\definecolor{AppLZero}{HTML}{53799C}
\definecolor{AppLOne}{HTML}{528673}
\definecolor{AppLTwo}{HTML}{B78746}
\definecolor{AppAccent}{HTML}{247E73}
\definecolor{AppMuted}{HTML}{57616B}
\definecolor{AppRule}{HTML}{C4CCD2}
\definecolor{AppHeader}{HTML}{E9EEF2}
\definecolor{AppStripe}{HTML}{F5F7F8}
\makeatletter
\let\AppSavedRuleColor\CT@arc@
\newcommand{\AppRestoreRuleColor}{\global\let\CT@arc@\AppSavedRuleColor}
\makeatother
\arrayrulecolor{AppRule}
\setlength{\arrayrulewidth}{0.35pt}
\setlength{\tabcolsep}{4pt}
\renewcommand{\arraystretch}{1.12}
\fontsize{9}{10.5}\selectfont
\newcommand{\AppKey}[1]{\cellcolor{AppAccent!12}\textbf{#1}}
\newcommand{\AppLabel}[1]{\shortstack[l]{#1}}
\newcommand{\AppBand}[2]{\multicolumn{#1}{@{}>{\columncolor{AppHeader}[0pt][0pt]}l@{}}{\strut\textbf{#2}}}

\begin{tabular}{@{}l|r|c|rr@{}}
\toprule
\rowcolor{AppHeader}
\textbf{Detector} & \textbf{Search $J$} & \textbf{Adaptation state} & \textbf{Search $\tau$} & \textbf{Full $\tau$} \\
\midrule
Frozen reference & 0.8830 & None & $-0.1429$ & $-0.1438722$ \\
Standard BCE & 0.9219 & Archived LoRA & $-0.5071$ & $-0.4856575$ \\
\AppKey{ForenEvolve (R35)} & 0.9644 & Archived LoRA & $-0.5957$ & $-0.6158207$ \\
\bottomrule
\end{tabular}
\AppRestoreRuleColor
\end{table}

Balanced accuracy pools images within each benchmark and gives equal weight
to its real and generated classes:
\begin{equation}
\operatorname{bACC}(E)
=\frac{\operatorname{TPR}_{E}(\tau)+\operatorname{TNR}_{E}(\tau)}{2}.
\end{equation}
AUROC uses the same pooled images. Each level mean equally weights its four
benchmarks, and the overall mean weights all twelve. Means require every
constituent score. Generator-level breakdowns describe variation within a
benchmark and are reported separately from these pooled metrics.
The reported L2 balanced-error reduction is
$1-(1-\overline{\operatorname{bACC}}_{\rm ours})/
(1-\overline{\operatorname{bACC}}_{\rm ref})$, using the strongest published
L2 mean as the reference; it rounds to 55\%.

\subsection{Baselines and Search Configurations}
\label{app:baseline-configurations}
\label{app:capability-controls}

The frozen-feature and standard BCE references isolate two stages of detector
development on the same DINOv3-H backbone and OpenFake training split
(Table~\ref{tab:reference-configurations}). The frozen reference declares
raw and half-scale views for common evaluation support; its linear readout
uses the L2-normalized raw-view features. The BCE reference retains this
readout and applies the default attention LoRA configuration: rank 8,
alpha 16, zero dropout, two epochs, learning rate $10^{-4}$, and batch size 32.
Both reference readouts use logistic regression with $C=1$ and up to 30
optimizer iterations. The BCE reference uses no program search. The
discovered program adds resampling,
a programmable adaptation loss, and three-view fusion; its full recipe
appears in Appendix~\ref{app:discovered-recipe}.

\begin{table}[t]
\centering\small
\caption{\textbf{Same-backbone reference configurations.} All use DINOv3-H
and the same 20K OpenFake training split. BCE and R35 share the LoRA
hyperparameters given in the text.}
\label{tab:reference-configurations}
\definecolor{AppLZero}{HTML}{53799C}
\definecolor{AppLOne}{HTML}{528673}
\definecolor{AppLTwo}{HTML}{B78746}
\definecolor{AppAccent}{HTML}{247E73}
\definecolor{AppMuted}{HTML}{57616B}
\definecolor{AppRule}{HTML}{C4CCD2}
\definecolor{AppHeader}{HTML}{E9EEF2}
\definecolor{AppStripe}{HTML}{F5F7F8}
\makeatletter
\let\AppSavedRuleColor\CT@arc@
\newcommand{\AppRestoreRuleColor}{\global\let\CT@arc@\AppSavedRuleColor}
\makeatother
\arrayrulecolor{AppRule}
\setlength{\arrayrulewidth}{0.35pt}
\setlength{\tabcolsep}{4pt}
\renewcommand{\arraystretch}{1.12}
\fontsize{9}{10.5}\selectfont
\newcommand{\AppKey}[1]{\cellcolor{AppAccent!12}\textbf{#1}}
\newcommand{\AppLabel}[1]{\shortstack[l]{#1}}
\newcommand{\AppBand}[2]{\multicolumn{#1}{@{}>{\columncolor{AppHeader}[0pt][0pt]}l@{}}{\strut\textbf{#2}}}

\begin{tabular}{@{}>{\raggedright\arraybackslash\bfseries}p{.20\linewidth}|>{\raggedright\arraybackslash}p{.22\linewidth}|>{\raggedright\arraybackslash}p{.22\linewidth}|>{\columncolor{AppAccent!6}\raggedright\arraybackslash}p{.28\linewidth}@{}}
\toprule
\rowcolor{AppHeader}
\textbf{Component} & \textbf{Frozen reference} & \textbf{Standard BCE} & \textbf{ForenEvolve (R35)} \\
\midrule
Declared views & Raw, half-scale & Raw, half-scale & Raw, half-scale, resize224 \\
Training transform & None & None & Downscale and restore \\
Backbone update & None & Attention LoRA & Attention LoRA \\
Adaptation loss & -- & BCE & BCE + patch regularizers \\
Readout input & Normalized raw & Normalized raw & Mean of normalized views, renormalized \\
Final readout & Linear & Linear & Linear \\
Program search & None & None & Three-tier search \\
\bottomrule
\end{tabular}
\AppRestoreRuleColor
\end{table}

External detector scores come from the comparison records summarized in
Table~\ref{tab:baseline-sources}. The dedicated-detector pooled score records
do not identify every checkpoint revision, preprocessing pipeline, or
threshold; these entries are compiled comparisons. The separately supplied
generator-level exports retain their own source and coverage information
(Appendix~\ref{app:per-generator}).

\begin{table}[t]
\centering\small
\caption{\textbf{Sources of external baseline comparisons.} Pooled main-table
scores and source-subset exports are retained as separate records.}
\label{tab:baseline-sources}
\definecolor{AppLZero}{HTML}{53799C}
\definecolor{AppLOne}{HTML}{528673}
\definecolor{AppLTwo}{HTML}{B78746}
\definecolor{AppAccent}{HTML}{247E73}
\definecolor{AppMuted}{HTML}{57616B}
\definecolor{AppRule}{HTML}{C4CCD2}
\definecolor{AppHeader}{HTML}{E9EEF2}
\definecolor{AppStripe}{HTML}{F5F7F8}
\makeatletter
\let\AppSavedRuleColor\CT@arc@
\newcommand{\AppRestoreRuleColor}{\global\let\CT@arc@\AppSavedRuleColor}
\makeatother
\arrayrulecolor{AppRule}
\setlength{\arrayrulewidth}{0.35pt}
\setlength{\tabcolsep}{4pt}
\renewcommand{\arraystretch}{1.12}
\fontsize{9}{10.5}\selectfont
\newcommand{\AppKey}[1]{\cellcolor{AppAccent!12}\textbf{#1}}
\newcommand{\AppLabel}[1]{\shortstack[l]{#1}}
\newcommand{\AppBand}[2]{\multicolumn{#1}{@{}>{\columncolor{AppHeader}[0pt][0pt]}l@{}}{\strut\textbf{#2}}}

\begin{tabular}{@{}>{\raggedright\arraybackslash\bfseries}p{.28\linewidth}|>{\raggedright\arraybackslash}p{.68\linewidth}@{}}
\toprule
\rowcolor{AppHeader}
\textbf{Methods} & \textbf{Available evaluation record} \\
\midrule
NPR, UnivFD, FatFormer, AIDE, DRCT, DDA, GAPL, DGS-Net, BCNet
& Compiled pooled bACC comparison scores. The supplied subset export
identifies AIDE-SD14 and DRCT-DRCT2M-UnivFD-SDv1; its pooled headers differ
from some main-table entries. \\
\addlinespace
\rowcolor{AppStripe}
FakeVLM, OmniVL-Guard-2B
& Supplied evaluation exports with pooled and subset scores, successful
sample counts, and excluded unusable predictions. The released OmniVL model
is \texttt{SJJ0854/OmniVL-Guard-2B}. \\
\addlinespace
UniGenDet
& Supplied evaluation and subset records using $P(\mathrm{fake})>0.5$,
with no failed predictions reported. Run-specific real pools are retained
in the generator-level tables. \\
\bottomrule
\end{tabular}
\AppRestoreRuleColor
\end{table}

Table~\ref{tab:search-configurations} specifies what changes in the capability,
backbone, proposer, and training-source studies. Each run starts from its
frozen-feature reference and maintains its own archive. Transformer backbones
use LoRA; ResNet-50 uses full fine-tuning. The capability study allocates
30 proposals to each of three two-stream configurations, while the full
backbone and training-source searches allocate 240 proposals.

\begin{table}[t]
\centering\small
\caption{\textbf{Search configurations.} Each comparison changes the listed
factor from DINOv3-H, Qwen3.8-27B, and OpenFake 20K. ``Main layout'' is one T0,
two T1, and three T2 streams over 40 rounds. Counts are proposal allowances.}
\label{tab:search-configurations}
\definecolor{AppLZero}{HTML}{53799C}
\definecolor{AppLOne}{HTML}{528673}
\definecolor{AppLTwo}{HTML}{B78746}
\definecolor{AppAccent}{HTML}{247E73}
\definecolor{AppMuted}{HTML}{57616B}
\definecolor{AppRule}{HTML}{C4CCD2}
\definecolor{AppHeader}{HTML}{E9EEF2}
\definecolor{AppStripe}{HTML}{F5F7F8}
\makeatletter
\let\AppSavedRuleColor\CT@arc@
\newcommand{\AppRestoreRuleColor}{\global\let\CT@arc@\AppSavedRuleColor}
\makeatother
\arrayrulecolor{AppRule}
\setlength{\arrayrulewidth}{0.35pt}
\setlength{\tabcolsep}{4pt}
\renewcommand{\arraystretch}{1.12}
\fontsize{9}{10.5}\selectfont
\newcommand{\AppKey}[1]{\cellcolor{AppAccent!12}\textbf{#1}}
\newcommand{\AppLabel}[1]{\shortstack[l]{#1}}
\newcommand{\AppBand}[2]{\multicolumn{#1}{@{}>{\columncolor{AppHeader}[0pt][0pt]}l@{}}{\strut\textbf{#2}}}

\begin{tabular}{@{}>{\raggedright\arraybackslash\bfseries}p{.17\linewidth}|>{\raggedright\arraybackslash}p{.39\linewidth}|>{\raggedright\arraybackslash}p{.22\linewidth}|r@{}}
\toprule
\rowcolor{AppHeader}
\textbf{Study} & \textbf{Variants} & \textbf{Streams} & \textbf{Proposals} \\
\midrule
Capability & T0 only; T0+T1; T2 only & T0/T0; T0/T1; T2/T2 & 30 each \\
\addlinespace
\rowcolor{AppStripe}
Backbone & DINOv3-H/16, DINOv3-L/16, DINOv2-L/14, CLIP-L/14, ResNet-50 & Main layout & 240 each \\
\addlinespace
Proposer & Qwen3.8-27B; DeepSeek-Flash; GPT-5.6-Terra & Main layout & Up to 240 \\
\addlinespace
\rowcolor{AppStripe}
Training source & OpenFake; GenImage; Community Forensics wide-dev & Main layout & 240 each \\
\bottomrule
\end{tabular}
\AppRestoreRuleColor
\end{table}

Each training-source run uses 20,000 class-balanced training images and
4,686 in-domain development images. The Community Forensics configuration
uses 302 training model groups and 32 disjoint fake-development groups.
GenImage training upsamples short sides below 448 pixels; Community Forensics
uses native images with short sides of at least 448 pixels. GenImage is
removed from aggregate feedback when used for training. The result tables
retain the main run's L0/L1/L2 column groups, so each alternative training
source is interpreted as a training-source evaluation in its own run.

\subsection{Search Budgets and Resource Use}
\label{app:proposer-resources}
\label{app:search-budget}

The main run and framework controls allocate 240 proposals across six streams,
with a 3,600-second candidate limit and a 450,000-second total execution
allowance. In Full, one T2 stream opens new questions and five streams
maintain lineages.
A proposal session allows up to 60,000 output tokens, giving a 14.4M-token
run allowance. New-question and continuing sessions allow 14 and 18 tool
turns and 2,400 and 3,000 seconds, respectively. Framework controls change
the experiment organization as specified in Appendix~\ref{app:framework-ablations}.
The DeepSeek and Terra proposer runs use a 216,000-second execution allowance.
The main proposer uses a 131,072-token context window. Its generation
phases use temperatures 0.3 (analysis), 0 (browsing), 0.3 (interpretation),
0.8 (synthesis), 0.6 (delivery rescue), and 0 (recovery), with respective
per-response output caps of 12,288, 1,024, 10,240, 16,384, 24,576, and 2,048
tokens within the session allowance.
Search execution uses A100 workers for the main run and eight/four H20 GPUs
for DeepSeek/Terra, whose configured API model identifiers are
\texttt{deepseek-flash} and \texttt{gpt-5.6-terra}.

Table~\ref{tab:proposer-resources} reports observed resource use.
Tokens are summed from per-response usage records, including recorded
responses in interrupted sessions; unused output allowances assigned to
failed API requests are excluded. Input counts include repeated context.
Execution time is the scheduler's charged duration for training, evaluation,
preflight, and failed attempts, including fallback charges when measured
durations are absent. It excludes proposer inference and is distinct from
GPU utilization time. Search cost is incurred when developing a detector;
subsequent inference uses the fixed program described in
Appendix~\ref{app:discovered-recipe}.

\begin{table}[t]
\centering\small
\caption{\textbf{Recorded search resource use.} Tokens are in millions.
Panel (a) reports formal proposer runs; panel (b) reports the framework
controls. Charged execution hours exclude proposer inference.}
\label{tab:proposer-resources}
\definecolor{AppLZero}{HTML}{53799C}
\definecolor{AppLOne}{HTML}{528673}
\definecolor{AppLTwo}{HTML}{B78746}
\definecolor{AppAccent}{HTML}{247E73}
\definecolor{AppMuted}{HTML}{57616B}
\definecolor{AppRule}{HTML}{C4CCD2}
\definecolor{AppHeader}{HTML}{E9EEF2}
\definecolor{AppStripe}{HTML}{F5F7F8}
\makeatletter
\let\AppSavedRuleColor\CT@arc@
\newcommand{\AppRestoreRuleColor}{\global\let\CT@arc@\AppSavedRuleColor}
\makeatother
\arrayrulecolor{AppRule}
\setlength{\arrayrulewidth}{0.35pt}
\setlength{\tabcolsep}{4pt}
\renewcommand{\arraystretch}{1.12}
\fontsize{9}{10.5}\selectfont
\newcommand{\AppKey}[1]{\cellcolor{AppAccent!12}\textbf{#1}}
\newcommand{\AppLabel}[1]{\shortstack[l]{#1}}
\newcommand{\AppBand}[2]{\multicolumn{#1}{@{}>{\columncolor{AppHeader}[0pt][0pt]}l@{}}{\strut\textbf{#2}}}

\begin{tabular}{@{}p{131pt}|>{\raggedleft\arraybackslash}p{48pt}|*{2}{>{\raggedleft\arraybackslash}p{48pt}}|>{\raggedleft\arraybackslash}p{48pt}@{}}
\toprule
\AppBand{5}{(a) Proposer runs} \\
\rowcolor{AppHeader}
\textbf{Proposer} & \textbf{Sessions} & \textbf{Input M} & \textbf{Output M} & \textbf{Charged h} \\
\midrule
\AppKey{Qwen3.8-27B} & 240 & 94.816 & 6.638 & 105.22 \\
DeepSeek-Flash & 188 & 56.815 & 5.630 & 59.33 \\
GPT-5.6-Terra & 210 & 24.750 & 0.698 & 59.09 \\
\bottomrule
\end{tabular}
\par\medskip
\begin{tabular}{@{}p{181pt}|>{\raggedleft\arraybackslash}p{50pt}|*{2}{>{\raggedleft\arraybackslash}p{50pt}}@{}}
\toprule
\AppBand{4}{(b) Framework controls} \\
\rowcolor{AppHeader}
\textbf{Control} & \textbf{Sessions} & \textbf{Input M} & \textbf{Output M} \\
\midrule
No hypothesis protocol & 240 & 68.385 & 3.040 \\
Unconstrained revision & 235 & 69.811 & 3.804 \\
Archive restarts & 240 & 86.972 & 4.762 \\
Independent proposals & 240 & 43.535 & 3.097 \\
Generic archive search & 240 & 58.049 & 2.350 \\
\bottomrule
\end{tabular}
\par\smallskip
\begin{minipage}{\linewidth}\footnotesize
Full is the Qwen run in panel (a). DeepSeek's separate recovery attempts add
0.450M input and 0.052M output tokens (57.265M/5.682M including recovery);
its charged execution ledger includes recovery work. Main execution charges
include the initial reference. Unconstrained revision has 235 recorded
agent sessions and 232 scored-or-failed outcomes in the available snapshots.
\end{minipage}
\AppRestoreRuleColor
\end{table}

\blueedit{Table~\ref{tab:token-budget-cutoffs} compares Full with Generic at
the same input or output token budget. We sum per-response usage within each
proposal session, including interrupted sessions, and accumulate these
session costs in candidate-completion order. At each budget we retain the
last completed proposal whose cumulative usage does not exceed Generic's
unrounded total (2,349,825 output or 58,049,406 input tokens), then evaluate
the highest-$J$ valid program available. This accounting orders completed
proposals rather than imposing a wall-clock stop on asynchronous inference.
Full remains above Generic's final $J=0.9585$ under either budget.
It first exceeds that value at completion 51 ($J=0.9610$), using 50\% of
Generic's output tokens and 24\% of its input tokens.}

\begin{table}[h]
\centering\small
\caption{\blueedit{\textbf{Full at Generic's token budgets.} Each row uses the last completed proposal within the indicated budget. Tokens are in millions; bACC is in percent.}}
\label{tab:token-budget-cutoffs}
\setlength{\tabcolsep}{5pt}
\begin{tabular}{@{}lcccccc@{}}
\toprule
Budget & Completed & Program & Best $J$ & All & L2 & Generic final $J$ \\
\midrule
Output: 2.350M & 96 & R35/s0 & 0.9616 & 94.07 & 92.31 & 0.9585 \\
Input: 58.049M & 158 & R17/s2 & 0.9620 & 94.22 & 91.43 & 0.9585 \\
\bottomrule
\end{tabular}
\end{table}

Search curves order proposals by the time their scores or failures enter
the archive. Initialization is plotted at zero; every completed proposal
advances the count, and failures leave the best valid $J$ unchanged.
A valid-scored proposal has an available $J$, while an agent session can
finish before scoring completes. Local round indices identify positions
within individual asynchronous streams. Framework curves use completion
order; the configuration curves retain local indices
(Appendix~\ref{app:configuration-curves}).

\section{Framework Ablations}
\label{app:framework-study}

\subsection{Intervention Protocols and Evaluated Detectors}
\label{app:framework-ablations}

The framework study changes how the agent organizes experiments within the
same three-tier search space. \blueedit{Full and all seven controls} use DINOv3-H,
Qwen3.8-27B, OpenFake 20K, seed 0, and separate archives initialized from
the frozen-feature reference. Each run allocates 240 proposals across six
streams (one T0, two T1, and three T2); execution and token budgets are
specified in Appendix~\ref{app:search-budget}.
Table~\ref{tab:framework-controls} summarizes the information and constraints
available to each proposer. Generic archive search is the code-and-score
archive control implemented within this framework.

\begin{table}[t]
\centering\small
\caption{\textbf{Executed framework interventions.} All arms retain the
same evaluator, technical checks, initial reference, and static resources.
Single-target edits apply to controlled follow-ups; open exploration can
change several components.}
\label{tab:framework-controls}
\definecolor{AppLZero}{HTML}{53799C}
\definecolor{AppLOne}{HTML}{528673}
\definecolor{AppLTwo}{HTML}{B78746}
\definecolor{AppAccent}{HTML}{247E73}
\definecolor{AppMuted}{HTML}{57616B}
\definecolor{AppRule}{HTML}{C4CCD2}
\definecolor{AppHeader}{HTML}{E9EEF2}
\definecolor{AppStripe}{HTML}{F5F7F8}
\makeatletter
\let\AppSavedRuleColor\CT@arc@
\newcommand{\AppRestoreRuleColor}{\global\let\CT@arc@\AppSavedRuleColor}
\makeatother
\arrayrulecolor{AppRule}
\setlength{\arrayrulewidth}{0.35pt}
\setlength{\tabcolsep}{4pt}
\renewcommand{\arraystretch}{1.12}
\fontsize{9}{10.5}\selectfont
\newcommand{\AppKey}[1]{\cellcolor{AppAccent!12}\textbf{#1}}
\newcommand{\AppLabel}[1]{\shortstack[l]{#1}}
\newcommand{\AppBand}[2]{\multicolumn{#1}{@{}>{\columncolor{AppHeader}[0pt][0pt]}l@{}}{\strut\textbf{#2}}}

\fontsize{8}{9.5}\selectfont
\setlength{\tabcolsep}{2pt}
\begin{tabular}{@{}>{\raggedright\arraybackslash}p{.22\linewidth}>{\raggedright\arraybackslash}p{.135\linewidth}>{\raggedright\arraybackslash}p{.115\linewidth}>{\raggedright\arraybackslash}p{.14\linewidth}>{\raggedright\arraybackslash}p{.165\linewidth}>{\raggedright\arraybackslash}p{.125\linewidth}@{}}
\toprule
\rowcolor{AppHeader}
\textbf{Arm} & \textbf{Score feedback} & \textbf{Research card} & \textbf{Follow-up edits} & \textbf{Question continuation} & \textbf{Prior programs} \\
\midrule
\AppKey{Full} & Conditions & Required & Single target & Assigned & Available \\
\rowcolor{AppStripe}
Aggregate feedback & Aggregate & Required & Single target & Assigned & Available \\
\blueedit{No research card} & \blueedit{Conditions} & \blueedit{Removed} & \blueedit{Single target} & \blueedit{Assigned} & \blueedit{Available} \\
No hypothesis protocol & Conditions & Removed & Free & Not required & Available \\
\rowcolor{AppStripe}
Unconstrained revision & Conditions & Required & Free & Assigned & Available \\
Archive restarts & Conditions & Required & Voluntary controls & New question & Available \\
\rowcolor{AppStripe}
Independent proposals & Initial only & Required & Independent & New question & Unavailable \\
Generic archive search & Aggregate & Removed & Free & New question & Available \\
\bottomrule
\end{tabular}
\AppRestoreRuleColor
\end{table}

The executed no-protocol prompts remove research cards and also permit
multi-component edits without sustained-question requirements, while the
scheduler still supplies parent assignments. This arm tests that combined
protocol change.

\blueedit{The No research card arm isolates the card's contribution. It removes
the question, hypothesis, predicted outcome, and falsification criterion,
together with the prediction-versus-outcome lines in observations. It retains
condition-level feedback, single-target controlled edits, and question
continuation, with the same budget, seed, and evaluation protocol as Full.}

\blueedit{Aggregate feedback preserves the experiment protocol but removes
condition scores from prompts and retrievable records.}

\paragraph{Candidate identity and evaluation.}
\blueedit{All arms follow the detector selection and evaluation protocol in
Appendix~\ref{app:checkpoint-selection}.
Table~\ref{tab:framework-run-results} lists the evaluated candidates and
completed proposal counts for
Tables~\ref{tab:experiment-ablations} and~\ref{tab:framework-benchmarks}.}

\paragraph{Public frameworks.}
OpenEvolve~\citep{openevolve} and ShinkaEvolve~\citep{shinkaevolve} replace
ForenEvolve's search loop while keeping the backbone, proposer, training data,
three-tier program interface, evaluator, objective, and 240-proposal budget.
\blueedit{Both frameworks are evaluated on the twelve benchmarks under the same protocol}
(Tables~\ref{tab:framework-run-results} and~\ref{tab:framework-benchmarks}).

\begin{table}[t]
\centering\small
\caption{\textbf{Evaluated programs and search endpoints.} Candidate identifiers omit the common \texttt{cand\_} prefix. \blueedit{Completed proposals include scores and failures.}}
\label{tab:framework-run-results}
\definecolor{AppLZero}{HTML}{53799C}
\definecolor{AppLOne}{HTML}{528673}
\definecolor{AppLTwo}{HTML}{B78746}
\definecolor{AppAccent}{HTML}{247E73}
\definecolor{AppMuted}{HTML}{57616B}
\definecolor{AppRule}{HTML}{C4CCD2}
\definecolor{AppHeader}{HTML}{E9EEF2}
\definecolor{AppStripe}{HTML}{F5F7F8}
\makeatletter
\let\AppSavedRuleColor\CT@arc@
\newcommand{\AppRestoreRuleColor}{\global\let\CT@arc@\AppSavedRuleColor}
\makeatother
\arrayrulecolor{AppRule}
\setlength{\arrayrulewidth}{0.35pt}
\setlength{\tabcolsep}{4pt}
\renewcommand{\arraystretch}{1.12}
\fontsize{9}{10.5}\selectfont
\newcommand{\AppKey}[1]{\cellcolor{AppAccent!12}\textbf{#1}}
\newcommand{\AppLabel}[1]{\shortstack[l]{#1}}
\newcommand{\AppBand}[2]{\multicolumn{#1}{@{}>{\columncolor{AppHeader}[0pt][0pt]}l@{}}{\strut\textbf{#2}}}

\fontsize{8}{9.5}\selectfont
\setlength{\tabcolsep}{7pt}
\begin{tabular}{@{}>{\raggedright\arraybackslash}p{131pt}lrr@{}}
\toprule
\rowcolor{AppHeader}
\textbf{Strategy} & \textbf{\blueedit{Final candidate}} & \textbf{$J$} & \textbf{\blueedit{Completed proposals}} \\
\midrule
\AppKey{Full (main)} & i3035\_s1\_0 & 0.9644 & 240 \\
\blueedit{Aggregate feedback} & \blueedit{i3040\_s1\_0} & \blueedit{0.9633} & \blueedit{240} \\
\blueedit{No research card} & \blueedit{i3024\_s2\_0} & \blueedit{0.9505} & \blueedit{240} \\
No hypothesis protocol & i3012\_s1\_0 & 0.9493 & 240 \\
\blueedit{Unconstrained revision} & \blueedit{i3036\_s2\_0} & \blueedit{0.9585} & \blueedit{238} \\
\blueedit{Archive restarts} & \blueedit{i3039\_s0\_0} & \blueedit{0.9542} & \blueedit{240} \\
Independent proposals & i3040\_s0\_0 & 0.9507 & 240 \\
\blueedit{Generic archive search} & \blueedit{i3035\_s0\_0} & \blueedit{0.9585} & \blueedit{240} \\
\midrule
OpenEvolve & oe\_0010\_35b9b3aa & 0.9511 & 240 \\
ShinkaEvolve & sk\_0010\_5fd65eb9 & 0.9521 & 240 \\
\bottomrule
\end{tabular}
\AppRestoreRuleColor
\end{table}

\subsection{Search Progress and Benchmark Results}
\label{app:framework-progress}

\begin{figure}[t]
\centering
\includegraphics[width=\linewidth]{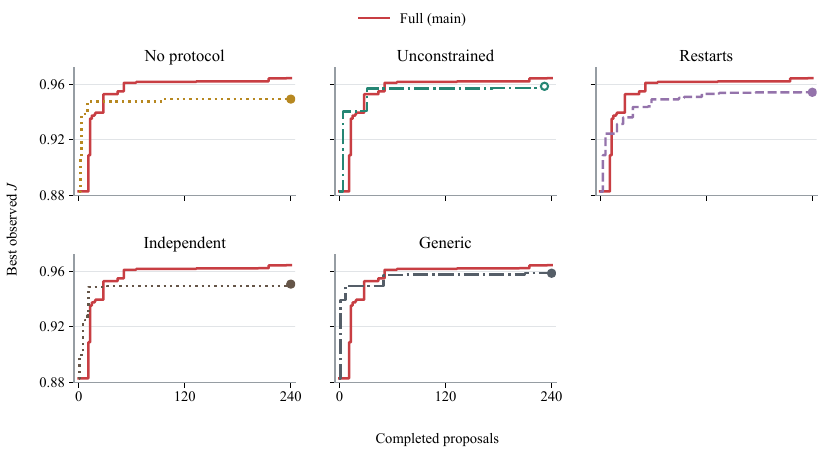}
\caption{\textbf{Framework search trajectories.} Best observed $J$ by
completed proposals, including failures. \blueedit{Each panel compares Full with one of five controls;} the open endpoint marks the available Unconstrained snapshot.}
\label{fig:framework-curves}
\end{figure}

\blueedit{The five control trajectory logs used in Figure~\ref{fig:framework-curves} and
Table~\ref{tab:framework-progress} contain 240 completed proposals per arm,
except Unconstrained revision, whose log contains 232.}

\blueedit{Aggregate feedback is included in the final-program tables;
its completion-order, token-usage and program-access logs were not retained.}

\begin{samepage}
The trajectories separate finding a useful design from refining it further
(Figure~\ref{fig:framework-curves}). Generic reaches $J=0.9495$ at completion
seven and 0.9577 at completion 75, then retains that incumbent through
completion 209. Full crosses 0.96 at completion 51. Across the run,
31 scored proposals exceed this level, spanning 23 distinct program
fingerprints. Table~\ref{tab:framework-progress}(a) summarizes this progression
at common completion counts.
\par
\end{samepage}

Full obtains its higher objectives from fewer valid evaluations than several
controls: it scores 156 proposals, compared with 179 for Generic, 198 for
Independent, and 202 for Restarts. Independent retains its early incumbent
from completion 32 through 239 despite these additional evaluations.
Together, the counts and trajectories locate the difference in the quality
of subsequent designs once a promising program has been found.

\begin{table}[t]
\centering\small
\caption{\textbf{Search progress and historical program access.} $J_n$ is the best objective after $n$ completed proposals, including failures. Scored counts valid objectives; initialization is excluded from counts. Panel (b) counts sessions that successfully read a program after it was scored; cross-stream reads are a subset of historical reads. Both panels use the curve cohort.}
\label{tab:framework-progress}
\definecolor{AppLZero}{HTML}{53799C}
\definecolor{AppLOne}{HTML}{528673}
\definecolor{AppLTwo}{HTML}{B78746}
\definecolor{AppAccent}{HTML}{247E73}
\definecolor{AppMuted}{HTML}{57616B}
\definecolor{AppRule}{HTML}{C4CCD2}
\definecolor{AppHeader}{HTML}{E9EEF2}
\definecolor{AppStripe}{HTML}{F5F7F8}
\makeatletter
\let\AppSavedRuleColor\CT@arc@
\newcommand{\AppRestoreRuleColor}{\global\let\CT@arc@\AppSavedRuleColor}
\makeatother
\arrayrulecolor{AppRule}
\setlength{\arrayrulewidth}{0.35pt}
\setlength{\tabcolsep}{4pt}
\renewcommand{\arraystretch}{1.12}
\fontsize{9}{10.5}\selectfont
\newcommand{\AppKey}[1]{\cellcolor{AppAccent!12}\textbf{#1}}
\newcommand{\AppLabel}[1]{\shortstack[l]{#1}}
\newcommand{\AppBand}[2]{\multicolumn{#1}{@{}>{\columncolor{AppHeader}[0pt][0pt]}l@{}}{\strut\textbf{#2}}}

\fontsize{8}{9.5}\selectfont
\setlength{\tabcolsep}{2pt}
\begin{tabular}{@{}p{82pt}|>{\raggedleft\arraybackslash}p{38pt}>{\raggedleft\arraybackslash}p{34pt}|*{3}{>{\raggedleft\arraybackslash}p{40pt}}>{\columncolor{AppAccent!8}\raggedleft\arraybackslash}p{40pt}|>{\raggedleft\arraybackslash}p{43pt}@{}}
\toprule
\AppBand{8}{(a) Progress in measurement-completion order} \\
\rowcolor{AppHeader}
\textbf{Strategy} & \textbf{Outcomes} & \textbf{Scored} & \textbf{$J_{50}$} & \textbf{$J_{100}$} & \textbf{$J_{200}$} & \textbf{Best $J$} & \textbf{\# $J>0.96$} \\
\midrule
\AppKey{Full} & 240 & 156 & 0.9549 & 0.9616 & 0.9620 & 0.9644 & 31 \\
No protocol & 240 & 162 & 0.9476 & 0.9493 & 0.9493 & 0.9493 & 0 \\
Unconstrained & 232 & 168 & 0.9569 & 0.9569 & 0.9572 & 0.9585 & 0 \\
Restarts & 240 & 202 & 0.9436 & 0.9509 & 0.9541 & 0.9542 & 0 \\
Independent & 240 & 198 & 0.9495 & 0.9495 & 0.9495 & 0.9507 & 0 \\
Generic & 240 & 179 & 0.9574 & 0.9577 & 0.9577 & 0.9585 & 0 \\
\bottomrule
\end{tabular}
\par\medskip
\begin{tabular}{@{}p{82pt}|>{\raggedleft\arraybackslash}p{60pt}|>{\raggedleft\arraybackslash}p{113pt}>{\raggedleft\arraybackslash}p{118pt}@{}}
\toprule
\AppBand{4}{(b) Access to previously measured programs} \\
\rowcolor{AppHeader}
\textbf{Strategy} & \textbf{Sessions} & \textbf{Historical reads} & \textbf{Cross-stream reads} \\
\midrule
\AppKey{Full} & 240 & 220 & 122 \\
No protocol & 240 & 229 & 190 \\
Unconstrained & 232 & 222 & 143 \\
Restarts & 240 & 227 & 185 \\
Independent & 240 & 0 & 0 \\
Generic & 240 & 229 & 224 \\
\bottomrule
\end{tabular}
\AppRestoreRuleColor
\end{table}

\paragraph{\blueedit{Detectors at smaller proposal budgets.}}
\blueedit{At each cutoff, we evaluate the highest-$J$ valid program available
after $n$ completed proposals, including failures, using the protocol in
Appendix~\ref{app:checkpoint-selection}. The last column of
Table~\ref{tab:search-budget-cutoffs} compares the five controls in
Table~\ref{tab:framework-progress} and Aggregate feedback.}

\begin{table}[t]
\centering
\definecolor{AppLZero}{HTML}{53799C}
\definecolor{AppLOne}{HTML}{528673}
\definecolor{AppLTwo}{HTML}{B78746}
\definecolor{AppAccent}{HTML}{247E73}
\definecolor{AppMuted}{HTML}{57616B}
\definecolor{AppRule}{HTML}{C4CCD2}
\definecolor{AppHeader}{HTML}{E9EEF2}
\definecolor{AppStripe}{HTML}{F5F7F8}
\makeatletter
\let\AppSavedRuleColor\CT@arc@
\newcommand{\AppRestoreRuleColor}{\global\let\CT@arc@\AppSavedRuleColor}
\makeatother
\arrayrulecolor{AppRule}
\setlength{\arrayrulewidth}{0.35pt}
\setlength{\tabcolsep}{4pt}
\renewcommand{\arraystretch}{1.12}
\fontsize{9}{10.5}\selectfont
\newcommand{\AppKey}[1]{\cellcolor{AppAccent!12}\textbf{#1}}
\newcommand{\AppLabel}[1]{\shortstack[l]{#1}}
\newcommand{\AppBand}[2]{\multicolumn{#1}{@{}>{\columncolor{AppHeader}[0pt][0pt]}l@{}}{\strut\textbf{#2}}}

\caption{\blueedit{\textbf{Search stopped at fixed proposal counts.}
$n$ counts completed proposals, including failures. bACC (\%, $\uparrow$)
equally weights benchmarks within each level or all 12 overall.}}
\label{tab:search-budget-cutoffs}
\fontsize{8}{9.5}\selectfont
\setlength{\tabcolsep}{4pt}
\begin{tabular}{@{}rlrrrrrr@{}}
\toprule
\rowcolor{AppHeader}
\textbf{$n$} & \textbf{Program} & \textbf{$J$} & \textbf{L0} & \textbf{L1}
& \textbf{L2} & \textbf{All} & \textbf{Best control $J_n$} \\
\midrule
30 & R16/s0 & 0.9528 & 90.85 & 97.74 & 90.51 & 93.03 & 0.9495 \\
60 & R21/s0 & 0.9610 & 92.03 & 97.78 & 92.08 & 93.96 & 0.9574 \\
120 & R35/s0 & 0.9616 & 92.09 & 97.80 & 92.31 & 94.07 & 0.9577 \\
180 & R17/s2 & 0.9620 & 93.18 & 98.05 & 91.43 & 94.22 & 0.9577 \\
\rowcolor{AppStripe}
240 & R35/s1 & 0.9644 & 93.05 & 98.03 & 91.95 & 94.34 & 0.9633 \\
\bottomrule
\end{tabular}
\par\smallskip
\parbox{\linewidth}{\footnotesize Generic gives the best control $J$ at
$n=30,60,120,180$; Aggregate gives it at $n=240$. Retained Aggregate
observations show best $J=0.9469$ after 31 completions and $0.9572$ after 215,
bounding its earlier values below Generic's; its final $J$ is 0.9633.}
\AppRestoreRuleColor
\end{table}

\blueedit{By 60 proposals, Full exceeds every final control and both public
frameworks in Table~\ref{tab:experiment-ablations} on overall and L2 bACC.
From 60 to 240 proposals, $J$ rises from 0.9610 to 0.9644 and overall bACC
from 93.96\% to 94.34\%, while L2 varies non-monotonically between 91.43\%
and 92.31\%. Continued improvement in the development objective therefore
does not guarantee a higher L2 score at each cutoff.}

\begin{samepage}
The per-benchmark results show where the evaluated designs separate
(Table~\ref{tab:framework-benchmarks}). Full's mean advantage is larger on
L2 than on L1 for every control. Within L2, all arms are near ceiling on
DRCT-2M, where several controls slightly exceed Full; the larger differences
occur on DailyBench-Fake, where Full leads every control. This benchmark
\blueedit{contributes the largest L2 gap for six controls}; for Generic, the largest
gap occurs on RealChain.
\par
\end{samepage}

\begin{table}[t]
\centering\small
\caption{\textbf{Framework ablations: individual benchmark results.} Pooled bACC (\%) for the evaluated programs in Table~\ref{tab:experiment-ablations}.}
\label{tab:framework-benchmarks}
\definecolor{AppLZero}{HTML}{53799C}
\definecolor{AppLOne}{HTML}{528673}
\definecolor{AppLTwo}{HTML}{B78746}
\definecolor{AppAccent}{HTML}{247E73}
\definecolor{AppMuted}{HTML}{57616B}
\definecolor{AppRule}{HTML}{C4CCD2}
\definecolor{AppHeader}{HTML}{E9EEF2}
\definecolor{AppStripe}{HTML}{F5F7F8}
\makeatletter
\let\AppSavedRuleColor\CT@arc@
\newcommand{\AppRestoreRuleColor}{\global\let\CT@arc@\AppSavedRuleColor}
\makeatother
\arrayrulecolor{AppRule}
\setlength{\arrayrulewidth}{0.35pt}
\setlength{\tabcolsep}{4pt}
\renewcommand{\arraystretch}{1.12}
\fontsize{9}{10.5}\selectfont
\newcommand{\AppKey}[1]{\cellcolor{AppAccent!12}\textbf{#1}}
\newcommand{\AppLabel}[1]{\shortstack[l]{#1}}
\newcommand{\AppBand}[2]{\multicolumn{#1}{@{}>{\columncolor{AppHeader}[0pt][0pt]}l@{}}{\strut\textbf{#2}}}

\fontsize{7}{8.5}\selectfont
\setlength{\tabcolsep}{1.2pt}
\begin{tabular}{@{}>{\raggedright\arraybackslash}p{72pt}*{4}{>{\columncolor{AppLZero!5}}r}>{\columncolor{AppLZero!15}\bfseries}r*{4}{>{\columncolor{AppLOne!5}}r}>{\columncolor{AppLOne!15}\bfseries}r*{4}{>{\columncolor{AppLTwo!5}}r}>{\columncolor{AppLTwo!15}\bfseries}r>{\columncolor{black!9}\bfseries}r@{}}
\toprule
 & \multicolumn{5}{>{\columncolor{AppLZero!22}}c}{\textbf{L0}} & \multicolumn{5}{>{\columncolor{AppLOne!22}}c}{\textbf{L1}} & \multicolumn{5}{>{\columncolor{AppLTwo!22}}c}{\textbf{L2}} & \cellcolor{black!15}\textbf{All} \\
\cmidrule(lr){2-6}\cmidrule(lr){7-11}\cmidrule(lr){12-16}
\textbf{Strategy} & \rotatebox{80}{AIGI-Now} & \rotatebox{80}{Chameleon} & \rotatebox{80}{SynthWildX} & \rotatebox{80}{AIGIBench} & \rotatebox{80}{Mean} & \rotatebox{80}{GenImage} & \rotatebox{80}{Synthbuster} & \rotatebox{80}{\shortstack[l]{AIGCDetect\\Bench}} & \rotatebox{80}{WildRF} & \rotatebox{80}{Mean} & \rotatebox{80}{\shortstack[l]{Community\\Forensics}} & \rotatebox{80}{DRCT-2M} & \rotatebox{80}{RealChain} & \rotatebox{80}{\shortstack[l]{DailyBench-\\Fake}} & \rotatebox{80}{Mean} & Mean \\
\midrule
\AppKey{Full (main)} & 94.73 & 94.87 & 94.37 & 88.21 & 93.05 & 97.57 & 99.72 & 96.42 & 98.40 & 98.03 & 97.09 & 99.26 & 84.91 & 86.52 & 91.95 & 94.34 \\
\blueedit{Aggregate feedback} & \blueedit{93.37} & \blueedit{94.56} & \blueedit{94.46} & \blueedit{87.70} & \blueedit{92.52} & \blueedit{97.78} & \blueedit{99.62} & \blueedit{95.21} & \blueedit{97.00} & \blueedit{97.40} & \blueedit{96.69} & \blueedit{99.24} & \blueedit{85.92} & \blueedit{80.32} & \blueedit{90.54} & \blueedit{93.49} \\
\blueedit{No research card} & \blueedit{91.09} & \blueedit{94.04} & \blueedit{90.59} & \blueedit{87.70} & \blueedit{90.86} & \blueedit{97.89} & \blueedit{99.60} & \blueedit{95.98} & \blueedit{96.24} & \blueedit{97.43} & \blueedit{96.43} & \blueedit{99.44} & \blueedit{82.39} & \blueedit{80.88} & \blueedit{89.79} & \blueedit{92.69} \\
No hypothesis protocol & 94.16 & 89.54 & 91.54 & 85.96 & 90.30 & 96.75 & 99.20 & 95.32 & 96.16 & 96.86 & 96.21 & 99.30 & 82.04 & 74.80 & 88.09 & 91.75 \\
\blueedit{Unconstrained revision} & \blueedit{91.61} & \blueedit{94.12} & \blueedit{92.70} & \blueedit{90.82} & \blueedit{92.31} & \blueedit{97.98} & \blueedit{99.58} & \blueedit{96.42} & \blueedit{96.24} & \blueedit{97.56} & \blueedit{96.05} & \blueedit{99.68} & \blueedit{83.91} & \blueedit{72.21} & \blueedit{87.96} & \blueedit{92.61} \\
\blueedit{Archive restarts} & \blueedit{91.35} & \blueedit{93.70} & \blueedit{93.17} & \blueedit{87.16} & \blueedit{91.35} & \blueedit{97.06} & \blueedit{99.46} & \blueedit{95.76} & \blueedit{97.20} & \blueedit{97.37} & \blueedit{95.69} & \blueedit{99.56} & \blueedit{84.44} & \blueedit{71.39} & \blueedit{87.77} & \blueedit{92.16} \\
Independent proposals & 88.11 & 94.00 & 93.82 & 87.45 & 90.84 & 97.42 & 99.34 & 95.29 & 97.20 & 97.31 & 95.78 & 99.59 & 83.70 & 72.73 & 87.95 & 92.04 \\
\blueedit{Generic archive search} & \blueedit{94.87} & \blueedit{93.08} & \blueedit{94.59} & \blueedit{85.58} & \blueedit{92.03} & \blueedit{97.24} & \blueedit{99.64} & \blueedit{95.96} & \blueedit{97.60} & \blueedit{97.61} & \blueedit{96.49} & \blueedit{98.22} & \blueedit{82.23} & \blueedit{86.17} & \blueedit{90.78} & \blueedit{93.47} \\
\midrule
OpenEvolve & 90.04 & 93.51 & 92.69 & 87.08 & 90.83 & 96.87 & 99.33 & 94.92 & 96.84 & 96.99 & 95.03 & 99.47 & 85.46 & 71.97 & 87.99 & 91.94 \\
ShinkaEvolve & 90.85 & 93.46 & 92.96 & 87.07 & 91.09 & 97.02 & 99.42 & 95.48 & 96.80 & 97.18 & 95.62 & 99.49 & 85.78 & 73.41 & 88.58 & 92.28 \\
\bottomrule
\end{tabular}
\AppRestoreRuleColor
\end{table}

\subsection{How Experimental Evidence Guides Revisions}
\label{app:framework-patterns}

Historical code is used extensively by both Full and Generic
(Table~\ref{tab:framework-progress}(b)). Generic reads previously scored
programs in 229 sessions and Full in 220; a read is counted only when a
successful tool call occurs after the source program's measurement.
Generic's plateau therefore coexists with substantial access to prior
work. At local round 13 in stream 2 (R13/s2), it combines three scale views,
per-view heads, and a margin loss to reach $J=0.9577$. Its later R35/s0
revises the adaptation loss and downweights view scores far from their
median, reaching 0.9585. The code changes document active reuse, while the
curve records how far those revisions advance the search.

\paragraph{A transferred view exposes a measurable trade-off.}
Full's R5/s1 reads its measured parent R4/s1 and the already scored R21/s0
from another stream. It proposes adding R21/s0's \texttt{resize224} view to
the parent's inverse-variance fusion, predicting better source scores
while preserving \texttt{d5} and processing retention. Source comparison confirms that
only the \texttt{views} attribute changes. The resulting $J$ increases by
0.0070: all four source scores improve, raising their mean from 0.9576 to
0.9682, while the processing mean falls from 0.9421 to 0.9346.
The targeted \texttt{d5} score barely changes (0.8690 to 0.8692), and
processing retention improves; both meet the card's targets despite the
lower absolute processing mean. The comparison identifies the source gain
and its processing cost. In R6/s1, the agent cites the persistent \texttt{d5}
floor across readout variants and tests greater adaptation capacity with
rank-16 attention-and-MLP updates. That attempt times out; R7/s1 restores
the measured adaptation plan and recovers $J=0.9615$.
Appendix~\ref{app:trace-analysis} follows the later resampling and loss
comparisons that lead to the final detector.

\paragraph{Independent proposals cannot build on their early incumbent.}
Independent's R4/s2 combines training-image processing, class-conditional
feature regularization, and a multiview readout, reaching $J=0.9495$ at
completion 32. Its next improvement arrives at completion 240, when R40/s0
reaches 0.9507. That final proposal still frames its hypothesis against the
frozen reference: neither the earlier strong program nor its measurements
are available in the context. The run repeatedly constructs designs from
the initial resources, leaving the promising intermediate detector without
a feedback-guided refinement path.

\paragraph{An archive also supports voluntary comparisons.}
Restarts' R39/s0 chooses the earlier R29/s1 as a control and changes only
the resampling-kernel set, raising $J$ from 0.9541 to 0.9542.
Unconstrained's R36/s2 returns to R20/s2's better training recipe and adds
a difference between half-scale and NPR views to its readout, reaching
0.9585. Relative to its assigned parent, both training and readout change;
relative to the retrieved R20/s2, only the readout changes.
These cases show why the reference program matters when interpreting an
edit. Full makes such comparisons part of scheduled experimental
continuation, linking the chosen reference, predicted effect, and measured
trade-off for the next revision.

\section{Additional Experimental Results}
\label{app:additional-experiments}

\subsection{Additional Detection Results}
\label{app:additional-results}

The gains in bACC are accompanied by better discrimination across decision
thresholds. The round-35 detector raises mean AUROC from 95.77\% with
standard BCE adaptation to 98.16\%, improving on that reference on all
twelve benchmarks (Table~\ref{tab:main-auroc}). The comparison uses the
same benchmark groups as the main bACC table.

\begin{table}[t]
\centering
\caption{\textbf{AUROC results by feedback level.}
Pooled AUROC (\%, $\uparrow$), with the same methods, benchmark order,
and feedback levels as Table~\ref{tab:main-results}.
Means equally weight the four benchmarks in each level or all 12 overall,
and require all constituent scores. \textbf{Bold} and \underline{underline}
mark the best and second-best scores among published detectors and ForenEvolve
in each column, including ties;
* denotes unavailable AUROC results.}
\label{tab:main-auroc}
\begingroup
\definecolor{ResultLZero}{HTML}{53799C}
\definecolor{ResultLOne}{HTML}{528673}
\definecolor{ResultLTwo}{HTML}{B78746}
\setlength{\tabcolsep}{1.5pt}
\renewcommand{\arraystretch}{1.20}
\resizebox{\linewidth}{!}{%
\begin{tabular}{@{}l
*{4}{>{\columncolor{ResultLZero!5}}c}>{\columncolor{ResultLZero!12}}c
*{4}{>{\columncolor{ResultLOne!5}}c}>{\columncolor{ResultLOne!12}}c
*{4}{>{\columncolor{ResultLTwo!5}}c}>{\columncolor{ResultLTwo!12}}c
>{\columncolor{black!7}}c@{}}
\toprule
& \multicolumn{5}{>{\columncolor{ResultLZero!22}}c}{\shortstack{\rule{0pt}{12pt}\textbf{L0}\\Anonymous per-benchmark feedback\rule[-4pt]{0pt}{4pt}}}
& \multicolumn{5}{>{\columncolor{ResultLOne!22}}c}{\shortstack{\rule{0pt}{12pt}\textbf{L1}\\Aggregate-metric feedback\rule[-4pt]{0pt}{4pt}}}
& \multicolumn{5}{>{\columncolor{ResultLTwo!22}}c}{\shortstack{\rule{0pt}{12pt}\textbf{L2}\\Search-excluded\rule[-4pt]{0pt}{4pt}}}
& \cellcolor{black!14}\textbf{All} \\
\cmidrule(lr){2-6}\cmidrule(lr){7-11}\cmidrule(lr){12-16}\cmidrule(l){17-17}
\textbf{Method}
& \rotatebox{65}{AIGI-Now}
& \rotatebox{65}{Chameleon}
& \rotatebox{65}{SynthWildX}
& \rotatebox{65}{AIGIBench}
& \rotatebox{65}{\textbf{Mean L0}}
& \rotatebox{65}{GenImage}
& \rotatebox{65}{Synthbuster}
& \rotatebox{65}{\shortstack[l]{AIGCDetect\\Bench}}
& \rotatebox{65}{WildRF}
& \rotatebox{65}{\textbf{Mean L1}}
& \rotatebox{65}{\shortstack[l]{Community\\ Forensics}}
& \rotatebox{65}{DRCT-2M}
& \rotatebox{65}{RealChain}
& \rotatebox{65}{\shortstack[l]{DailyBench-\\Fake}}
& \rotatebox{65}{\textbf{Mean L2}}
& \rotatebox{65}{\textbf{Overall Mean}} \\
\midrule
\multicolumn{17}{>{\columncolor{black!5}}l}{\small\textbf{Dedicated image detectors}} \\
NPR~\citep{npr} & 45.32 & 51.98 & 49.85 & 70.87 & 54.51 & 44.61 & 51.44 & 91.68 & 67.38 & 63.78 & 96.82 & 14.95 & 51.82 & 58.22 & 55.45 & 57.91 \\
UnivFD~\citep{univfd} & 64.30 & 55.37 & 47.99 & 66.89 & 58.64 & 83.51 & 79.68 & 91.55 & 59.32 & 78.52 & 79.54 & 87.09 & 39.74 & 50.46 & 64.21 & 67.12 \\
FatFormer~\citep{fatformer} & 48.55 & 58.61 & 59.00 & 72.62 & 59.70 & 84.49 & 52.06 & 91.29 & 74.38 & 75.56 & 90.91 & 29.24 & 38.38 & 48.00 & 51.63 & 62.29 \\
AIDE~\citep{aide} & 93.10 & 73.60 & 65.34 & 82.85 & 78.72 & 96.89 & 58.00 & 94.62 & 72.94 & 80.61 & 96.46 & 95.67 & 71.47 & 72.29 & 83.97 & 81.10 \\
DRCT~\citep{chen2024drct} & 78.93 & 71.82 & 63.18 & 95.19 & 77.28 & 95.19 & 89.76 & 88.99 & 61.05 & 83.75 & 87.78 & 94.13 & 61.52 & 60.14 & 75.89 & 78.97 \\
DDA~\citep{dda} & 85.69 & 91.94 & 96.32 & 91.54 & 91.37 & 98.73 & 96.90 & 96.12 & 94.56 & 96.58 & 98.08 & 99.79 & 74.13 & 76.63 & 87.16 & 91.70 \\
GAPL~\citep{gapl} & 92.69 & 82.56 & 93.90 & 94.77 & 90.98 & 99.55 & 97.01 & \textbf{99.75} & 93.84 & 97.54 & \underline{99.28} & 99.79 & 71.34 & 78.33 & \underline{87.19} & 91.90 \\
DGS-Net~\citep{dgsnet} & 75.28 & 43.84 & 56.83 & 88.17 & 66.03 & \textbf{99.88} & 59.50 & \underline{99.72} & 78.28 & 84.35 & 97.02 & 64.29 & 44.33 & 54.54 & 65.05 & 71.81 \\
BCNet~\citep{bcnet} & 88.43 & 91.52 & \underline{97.33} & \underline{95.79} & \underline{93.27} & 99.17 & 98.97 & 98.80 & \underline{99.65} & \underline{99.15} & 98.33 & \underline{99.80} & 68.78 & \underline{81.46} & 87.09 & \underline{93.17} \\
\midrule
\multicolumn{17}{>{\columncolor{black!5}}l}{\small\textbf{Vision-language detectors}} \\
OmniVL-Guard-2B~\citep{omnivlguard} & 95.21 & 85.51 & 82.71 & 74.46 & 84.47 & 96.50 & 89.41 & 86.32 & 86.49 & 89.68 & 96.56 & 86.88 & 71.19 & 44.96 & 74.90 & 83.02 \\
UniGenDet~\citep{unigendet} & \underline{98.08} & 91.68 & 89.49 & 85.16 & \rev{91.10} & 98.47 & \underline{99.31} & 96.23 & 88.84 & 95.71 & 98.96 & 91.02 & \underline{84.36} & 54.07 & 82.10 & \rev{89.64} \\
FakeVLM~\citep{fakevlm} & 91.73 & \underline{94.31} & 88.49 & 88.47 & 90.75 & \underline{99.64} & 91.48 & 95.99 & 85.18 & 93.07 & 95.60 & 87.46 & 77.81 & 70.90 & 82.94 & 88.92 \\
\midrule
\multicolumn{17}{>{\columncolor{black!5}}l}{\small\textbf{Same backbone and training data (DINOv3-H, OpenFake 20K)}} \\
Frozen-feature reference & 88.46 & 92.47 & 95.54 & 90.48 & 91.74 & 94.33 & 99.35 & 92.50 & 98.12 & 96.08 & 90.37 & 96.81 & 84.19 & 81.49 & 88.22 & 92.01 \\
Standard BCE adaptation & 95.18 & 95.08 & 97.14 & 94.06 & 95.37 & 97.99 & 99.89 & 97.96 & 98.75 & 98.65 & 98.97 & 99.51 & 86.81 & 87.94 & 93.31 & 95.77 \\
SAFE$^\dagger$~\citep{safe} & 94.01 & 96.17 & 96.75 & 93.32 & 95.06 & 96.70 & 99.50 & 96.72 & 98.96 & 97.97 & 95.25 & 99.33 & 88.93 & 92.48 & 94.00 & 95.68 \\
Effort$^\dagger$~\citep{effort} & 94.50 & 97.42 & 97.34 & 95.01 & 96.07 & 97.53 & 99.74 & 96.77 & 99.06 & 98.28 & 97.67 & 99.64 & 89.32 & 91.20 & 94.46 & 96.27 \\
DDA-style data$^\dagger$~\citep{dda} & 89.39 & 91.74 & 96.55 & 93.50 & 92.80 & 99.09 & 99.49 & 97.17 & 97.65 & 98.35 & 98.49 & 99.81 & 87.68 & 88.12 & 93.53 & 94.89 \\
\cellcolor{black!8}\textbf{ForenEvolve} & \cellcolor{ResultLZero!16}\textbf{98.13} & \cellcolor{ResultLZero!16}\textbf{99.00} & \cellcolor{ResultLZero!16}\textbf{99.10} & \cellcolor{ResultLZero!16}\textbf{95.81} & \cellcolor{ResultLZero!26}\textbf{98.01} & \cellcolor{ResultLOne!16}99.22 & \cellcolor{ResultLOne!16}\textbf{100.00} & \cellcolor{ResultLOne!16}99.05 & \cellcolor{ResultLOne!16}\textbf{99.90} & \cellcolor{ResultLOne!26}\textbf{99.54} & \cellcolor{ResultLTwo!16}\textbf{99.41} & \cellcolor{ResultLTwo!16}\textbf{99.94} & \cellcolor{ResultLTwo!16}\textbf{93.77} & \cellcolor{ResultLTwo!16}\textbf{94.53} & \cellcolor{ResultLTwo!26}\textbf{96.91} & \cellcolor{black!14}\textbf{98.16} \\
\bottomrule
\end{tabular}}
\par\smallskip
\parbox{\linewidth}{\footnotesize The last group uses our runs on DINOv3-H
and the 20K OpenFake split, with a linear readout, a training-selected threshold,
and the same evaluation; adapted rows train for two epochs. $^\dagger$Core recipe
transplanted onto this setting (Appendix~\ref{app:same-backbone}). Only ForenEvolve
from this group enters the bold and underline ranking.}
\endgroup
\end{table}

\paragraph{Generator and source differences.}

Tables~\ref{tab:pergen-aigi-now}--\ref{tab:pergen-dailybench-fake}
show where benchmark averages conceal differences between generators or
source subsets. On DRCT-2M, ForenEvolve exceeds 98\% bACC on all thirteen
evaluated generators. RealChain has a wider spread: Flux1 reaches 97.81\%,
Seedream4 reaches 71.76\%, and the \texttt{i2i} subset reaches 64.71\%.
DailyBench-Fake spans 83.47--89.72\% across its seven generators, including
FLUX2, GPT-Image2, and Qwen-Image-2512. These breakdowns locate the remaining
detection gaps within the search-excluded benchmarks.
The complete breakdown and metric conventions appear in
Appendix~\ref{app:per-generator}.

\subsection{Same-Backbone Recipe Baselines}
\label{app:same-backbone}

The last group of Table~\ref{tab:main-results} separates the contribution of
search from that of the backbone and training data. Every row in this group
uses DINOv3-H+/16 (about 841M parameters, pooled output as the feature) and the
20K OpenFake split used by the main search: 10,000 real images from 14 sources
and 10,000 generated images from 55 generators. \blueedit{Default} adapted rows train for two
epochs with batch size 32, AdamW (weight decay 0.01), bf16 autocast, and
224-pixel center crops at native resolution, all with seed 0. After adaptation,
the baselines re-extract features and fit an $\ell_2$-normalized raw-view
readout by logistic regression ($C=1$); ForenEvolve uses its discovered
three-view readout. Every row freezes the threshold that maximizes training
bACC. Evaluation covers all 848,940 eligible images of the 12 benchmarks with
the preprocessing of the main comparison.

Each baseline transplants the core practice of a published recipe onto this
shared setting (Table~\ref{tab:same-backbone-recipes}). Holding the backbone,
data, \blueedit{training schedule, raw-view readout,} and evaluation fixed isolates the practice itself; the
table lists what each row keeps and what it replaces. AIDE's two-branch
architecture does not fit a shared-backbone adapter, so SAFE represents
transformation-based training.

\begin{table}[h]
\centering\small
\caption{\textbf{Transplanted recipes.} All rows share the setting described
in the text. Time is the cumulative wall-clock time of two training epochs.}
\label{tab:same-backbone-recipes}
\definecolor{AppLZero}{HTML}{53799C}
\definecolor{AppLOne}{HTML}{528673}
\definecolor{AppLTwo}{HTML}{B78746}
\definecolor{AppAccent}{HTML}{247E73}
\definecolor{AppMuted}{HTML}{57616B}
\definecolor{AppRule}{HTML}{C4CCD2}
\definecolor{AppHeader}{HTML}{E9EEF2}
\definecolor{AppStripe}{HTML}{F5F7F8}
\makeatletter
\let\AppSavedRuleColor\CT@arc@
\newcommand{\AppRestoreRuleColor}{\global\let\CT@arc@\AppSavedRuleColor}
\makeatother
\arrayrulecolor{AppRule}
\setlength{\arrayrulewidth}{0.35pt}
\setlength{\tabcolsep}{4pt}
\renewcommand{\arraystretch}{1.12}
\fontsize{9}{10.5}\selectfont
\newcommand{\AppKey}[1]{\cellcolor{AppAccent!12}\textbf{#1}}
\newcommand{\AppLabel}[1]{\shortstack[l]{#1}}
\newcommand{\AppBand}[2]{\multicolumn{#1}{@{}>{\columncolor{AppHeader}[0pt][0pt]}l@{}}{\strut\textbf{#2}}}

\fontsize{8}{9.5}\selectfont
\setlength{\tabcolsep}{3pt}
\begin{tabular}{@{}>{\raggedright\arraybackslash\bfseries}p{.13\linewidth}|>{\raggedright\arraybackslash}p{.33\linewidth}|rr|>{\raggedright\arraybackslash}p{.28\linewidth}@{}}
\toprule
\rowcolor{AppHeader}
\textbf{Recipe} & \textbf{Transplanted practice} & \textbf{\shortstack{Trainable\\params}} & \textbf{\shortstack{Time\\(s)}} & \textbf{Replaced} \\
\midrule
Standard BCE & LoRA ($r=8$, $\alpha=16$) on query, key, value, and output
projections; learning rate $10^{-4}$; BCE loss. & 2.62M & 404 & -- \\
\rowcolor{AppStripe}
SAFE~\citep{safe} & Official training transformations applied to the full
image before cropping: horizontal flip ($p=0.5$); rotation in
$[-180^\circ,180^\circ]$ with black fill; brightness, contrast, and saturation
jitter in $[0.5,1.5]$; $16{\times}16$ patch masking ($p=0.5$, ratio in
$[0,0.75]$). LoRA as in standard BCE. & 2.62M & 1,827 & ResNet-50 with
wavelet high-frequency input $\rightarrow$ DINOv3-H RGB; 20 $\rightarrow$ 2
epochs; random $\rightarrow$ center crop. \\
Effort~\citep{effort} & SVD of the 128 attention projections; all but the
smallest singular component stay frozen; biases frozen; learning rate
$2\times10^{-4}$ as released; BCE loss. & 0.33M & 840 & CLIP ViT-L/14
$\rightarrow$ DINOv3-H; 10 $\rightarrow$ 2 epochs; orthogonality and
singular-value terms follow the released training code, which disables them. \\
\rowcolor{AppStripe}
DDA-style data~\citep{dda} & Each real training image receives an
SD2.1-VAE reconstruction twin in the same batch; twins receive JPEG
requantization ($p=0.5$) and pixel and frequency blending ($p=0.2$ each,
ratio in $[0,0.8]$). LoRA as in standard BCE. & 2.62M & 1,353 & COCO-only
training $\rightarrow$ twins added to OpenFake 20K (real:generated 1:2);
DINOv2-L, 336-pixel crops, LoRA $\alpha=1$, one epoch, and paired rescaling
not adopted. \\
\bottomrule
\end{tabular}
\AppRestoreRuleColor
\end{table}

The discovered detector leads the standard BCE row and every \blueedit{default} transplanted
recipe on all 12 benchmarks in both bACC and AUROC
(Tables~\ref{tab:main-results} and~\ref{tab:main-auroc}). Its smallest margins
over Effort, the strongest \blueedit{default} recipe, are 0.30 bACC points on AIGIBench and 0.26
AUROC points on Synthbuster. Relative to standard BCE, Effort is higher on
8 of the 12 benchmarks in bACC, SAFE on 4, and DDA-style data on 1.
A paired bootstrap confirms the overall differences
(Table~\ref{tab:same-backbone-bootstrap}): within each benchmark, generator
groups and real-image sources are resampled with replacement within class,
over 1,000 draws on the 848,940 matched rows.

\begin{table}[h]
\centering\small
\caption{\textbf{Paired bootstrap against \blueedit{default} transplanted recipes.} Differences
are ForenEvolve minus the recipe in 12-benchmark mean score (points), with 95\%
intervals; every one of the 1,000 draws is positive for each recipe and metric.}
\label{tab:same-backbone-bootstrap}
\definecolor{AppLZero}{HTML}{53799C}
\definecolor{AppLOne}{HTML}{528673}
\definecolor{AppLTwo}{HTML}{B78746}
\definecolor{AppAccent}{HTML}{247E73}
\definecolor{AppMuted}{HTML}{57616B}
\definecolor{AppRule}{HTML}{C4CCD2}
\definecolor{AppHeader}{HTML}{E9EEF2}
\definecolor{AppStripe}{HTML}{F5F7F8}
\makeatletter
\let\AppSavedRuleColor\CT@arc@
\newcommand{\AppRestoreRuleColor}{\global\let\CT@arc@\AppSavedRuleColor}
\makeatother
\arrayrulecolor{AppRule}
\setlength{\arrayrulewidth}{0.35pt}
\setlength{\tabcolsep}{4pt}
\renewcommand{\arraystretch}{1.12}
\fontsize{9}{10.5}\selectfont
\newcommand{\AppKey}[1]{\cellcolor{AppAccent!12}\textbf{#1}}
\newcommand{\AppLabel}[1]{\shortstack[l]{#1}}
\newcommand{\AppBand}[2]{\multicolumn{#1}{@{}>{\columncolor{AppHeader}[0pt][0pt]}l@{}}{\strut\textbf{#2}}}

\begin{tabular}{@{}l|>{\columncolor{AppLZero!7}}c|>{\columncolor{AppLOne!7}}c@{}}
\toprule
\rowcolor{AppHeader}
\textbf{Recipe} & \textbf{$\Delta$bACC [95\% CI]} & \textbf{$\Delta$AUROC [95\% CI]} \\
\midrule
Effort & $+2.62$ [2.17, 3.03] & $+1.89$ [1.50, 2.31] \\
SAFE & $+4.34$ [3.92, 4.76] & $+2.48$ [1.98, 3.00] \\
DDA-style data & $+6.25$ [5.22, 7.22] & \blueedit{$+3.27$} [2.60, 4.00] \\
\bottomrule
\end{tabular}
\AppRestoreRuleColor
\end{table}

\paragraph{\blueedit{Tuning and readout comparison.}}
\blueedit{Each of Standard BCE, Effort, SAFE, and DDA-style training receives
30 random-search trials, including its default configuration. Configurations are selected
by the highest valid $J$ under the same preflight and reproduction checks as
search candidates. After selection, each saved adapter is evaluated with both
the raw-view readout and the discovered three-view readout, which fuses raw,
half-scale, and resize224 features. The readout is refit on training data
without further adapter training; the searched adapter is not re-tuned.}

\blueedit{All recipes vary learning rate (log-uniform in
$[2{\times}10^{-5},10^{-3}]$), epochs ($1$--$4$), batch size
($16,32,64$), and target modules (all attention projections, query/value only,
or attention plus MLP). Standard BCE, SAFE, and DDA-style training also vary
LoRA rank ($4,8,16,32$), $\alpha/r$ ($1,2,4$), and dropout ($0,0.05,0.1$).
Effort varies residual rank ($1,2,4,8$) and regularization strength ($0,0.1,1$).
SAFE additionally varies flip probability ($0,0.5$), maximum rotation
($0,10,30,90,180$ degrees), color-jitter strength ($0,0.1,0.25,0.5$),
mask probability ($0,0.25,0.5$), and maximum mask ratio ($0.25,0.5,0.75$).}

\begin{table}[t]
\centering
\definecolor{AppLZero}{HTML}{53799C}
\definecolor{AppLOne}{HTML}{528673}
\definecolor{AppLTwo}{HTML}{B78746}
\definecolor{AppAccent}{HTML}{247E73}
\definecolor{AppMuted}{HTML}{57616B}
\definecolor{AppRule}{HTML}{C4CCD2}
\definecolor{AppHeader}{HTML}{E9EEF2}
\definecolor{AppStripe}{HTML}{F5F7F8}
\makeatletter
\let\AppSavedRuleColor\CT@arc@
\newcommand{\AppRestoreRuleColor}{\global\let\CT@arc@\AppSavedRuleColor}
\makeatother
\arrayrulecolor{AppRule}
\setlength{\arrayrulewidth}{0.35pt}
\setlength{\tabcolsep}{4pt}
\renewcommand{\arraystretch}{1.12}
\fontsize{9}{10.5}\selectfont
\newcommand{\AppKey}[1]{\cellcolor{AppAccent!12}\textbf{#1}}
\newcommand{\AppLabel}[1]{\shortstack[l]{#1}}
\newcommand{\AppBand}[2]{\multicolumn{#1}{@{}>{\columncolor{AppHeader}[0pt][0pt]}l@{}}{\strut\textbf{#2}}}

\caption{\blueedit{\textbf{Adapter tuning and readout comparison.}
Pooled bACC (\%, $\uparrow$) averaged over all 12 benchmarks (All) or the
four search-excluded benchmarks (L2). Each baseline receives 30 tuning trials;
changing the readout keeps the adapter fixed.}}
\label{tab:recipe-readout-tuning}
\fontsize{8}{9.5}\selectfont
\setlength{\tabcolsep}{3pt}
\begin{tabular}{@{}l*{8}{r}@{}}
\toprule
\rowcolor{AppHeader}
& \multicolumn{4}{c}{\textbf{Default adapter}} & \multicolumn{4}{c}{\textbf{Tuned adapter}} \\
\cmidrule(lr){2-5}\cmidrule(lr){6-9}
& \multicolumn{2}{c}{Raw view} & \multicolumn{2}{c}{Three views}
& \multicolumn{2}{c}{Raw view} & \multicolumn{2}{c}{Three views} \\
\cmidrule(lr){2-3}\cmidrule(lr){4-5}\cmidrule(lr){6-7}\cmidrule(lr){8-9}
\textbf{Recipe} & \textbf{All} & \textbf{L2} & \textbf{All} & \textbf{L2}
& \textbf{All} & \textbf{L2} & \textbf{All} & \textbf{L2} \\
\midrule
Standard BCE & 90.20 & 87.44 & 92.55 & 90.16 & 91.83 & 88.78 & 92.86 & 90.61 \\
Effort & 91.72 & 89.13 & 92.69 & 90.77 & 91.54 & 87.81 & 92.56 & 90.13 \\
SAFE & 90.00 & 88.08 & 91.72 & 90.35 & 91.75 & 88.92 & 93.16 & 90.84 \\
DDA-style & 88.09 & 86.92 & 90.72 & 90.16 & 90.68 & 90.08 & 92.70 & 90.97 \\
\rowcolor{AppStripe}
\textbf{ForenEvolve} & 92.81 & 88.85 & \textbf{94.34} & \textbf{91.95}
& -- & -- & -- & -- \\
\bottomrule
\end{tabular}
\par\smallskip
\parbox{\linewidth}{\footnotesize ForenEvolve uses the searched adapter in
both readout columns and is not re-tuned.}
\AppRestoreRuleColor
\end{table}

\blueedit{The three-view readout improves all four default adapters by
0.97--2.63 bACC points overall and 1.64--3.24 on L2
(Table~\ref{tab:recipe-readout-tuning}). With tuned adapters and the same
readout, ForenEvolve remains best overall: 94.34\% versus 93.16\% for SAFE.
On L2 it reaches 91.95\%, versus 90.97\% for DDA-style training, the strongest
baseline on this metric. Thus both the discovered readout and the searched
adapter contribute to the detection gains.}

\paragraph{Implementation notes.}
The Effort row computes the trainable singular component as a separate branch
and is exported as an equivalent rank-2 LoRA (maximum error
$1.19\times10^{-7}$) to share the evaluation pipeline; an earlier variant that
merged it into bf16 weights gives 12-benchmark means within 0.03 points. The
DDA-style row measures aligned twins added to our training set, which shifts
the class ratio to 1:2 and the training-selected threshold to $+1.17$, compared
with $-0.70$ to $-0.32$ for the other recipes. Recipe features are extracted
with TF32 matrix multiplication and the other rows with FP32; on the standard
BCE adapter, TF32 changes bACC by $+0.08$ and AUROC by $+0.001$ points.

\subsection{\blueedit{Repeated Full and Generic Searches}}
\label{app:repeated-searches}

\blueedit{Full and Generic archive search are each run with seeds 0, 1, and 2.
All six runs share the backbone, proposer, training data, six proposal streams,
40 rounds, objective, and evaluation protocol of
Section~\ref{sec:experimental-setup}. Each run completes 240 proposals and
follows the detector selection and evaluation protocol in
Appendix~\ref{app:checkpoint-selection}; L2 enters neither search nor selection. Table~\ref{tab:repeated-searches} reports both arms;
Table~\ref{tab:repeated-searches-benchmarks} gives Full's per-benchmark bACC.}

All three \blueedit{Full} searches raise $J$ from 0.8830 to 0.9626--0.9658 and select
detectors with overall bACC of 93.87--94.34\% ($94.10\pm0.23$) and L2 bACC of
91.23--91.95\% ($91.66\pm0.38$). Every run exceeds the strongest published
detector by 8.65--9.12 points overall and by 9.15--9.87 points on L2, and
ranks first on 8--10 of the 12 benchmarks, including at least three of the
four L2 benchmarks. On the same backbone and training data, every run exceeds
standard BCE adaptation on all 12 benchmarks, by 3.67--4.14 points overall,
and exceeds Effort by 2.15--2.62 points overall; the only benchmark on which
a run trails Effort is RealChain for seed 1 (83.32\% vs.\ 83.66\%). \blueedit{The 0.23-point standard deviation of overall bACC is small relative
to the 2.15--2.62-point margin over Effort, the strongest default recipe.}

\blueedit{Generic reaches $J=0.9585\pm0.0016$, overall bACC of
$93.36\pm0.28\%$, and L2 bACC of $90.94\pm0.18\%$
(mean $\pm$ sample standard deviation). Every Generic seed stays below the
weakest Full seed on $J$, L0, L1, L2, and overall bACC. Two-sided Welch tests
across the three independent searches per arm give $p=0.0116$ for $J$,
$p=0.0267$ overall, and $p=0.0641$ on L2. Full's gains are significant on
$J$ and overall bACC; the L2 gain is consistent across seeds.}

\blueedit{The Full runs} reach their selected programs through different lineages: seed 0
at round 35 of stream 1, seed 1 at round 21 of stream 1, and seed 2 at
round 28 of stream 2. Seed 2 attains the highest $J$ (0.9658) and seed 0
the highest overall bACC; the three detectors differ by at most 0.47 points
overall, so selection by $J$ yields comparable detectors across runs.

\begin{table}[h]
\centering\small
\caption{\textbf{\blueedit{Repeated Full and Generic searches.}} Program R$r$/s$k$ is the candidate
of round $r$ in proposal stream $k$. Scored counts proposals with a valid
objective. bACC (\%) uses full-coverage evaluation; same-backbone rows are
from Table~\ref{tab:main-results}.}
\label{tab:repeated-searches}
\setlength{\tabcolsep}{4pt}
\resizebox{\linewidth}{!}{%
\begin{tabular}{@{}lllccccc@{}}
\toprule
Run & Program & Scored & $J$ & L0 & L1 & L2 & All \\
\midrule
\blueedit{Full seed 0 (main)} & R35/s1 & 156/240 & 0.9644 & 93.05 & 98.03 & 91.95 & 94.34 \\
\blueedit{Full seed 1} & R21/s1 & 138/240 & 0.9626 & 92.63 & 97.76 & 91.23 & 93.87 \\
\blueedit{Full seed 2} & R28/s2 & 157/240 & 0.9658 & 92.61 & 97.79 & 91.82 & 94.07 \\
\midrule
\blueedit{Full mean $\pm$ SD} & -- & -- & 0.9643 $\pm$ 0.0016 & 92.76 $\pm$ 0.25 & 97.86 $\pm$ 0.15 & 91.66 $\pm$ 0.38 & 94.10 $\pm$ 0.23 \\
\midrule
\blueedit{Generic seed 0} & \blueedit{R35/s0} & \blueedit{179/240} & \blueedit{0.9585} & \blueedit{92.03} & \blueedit{97.61} & \blueedit{90.78} & \blueedit{93.47} \\
\blueedit{Generic seed 1} & \blueedit{R15/s1} & \blueedit{134/240} & \blueedit{0.9569} & \blueedit{91.33} & \blueedit{96.86} & \blueedit{90.91} & \blueedit{93.03} \\
\blueedit{Generic seed 2} & \blueedit{R24/s1} & \blueedit{169/240} & \blueedit{0.9601} & \blueedit{92.11} & \blueedit{97.44} & \blueedit{91.14} & \blueedit{93.56} \\
\blueedit{Generic mean $\pm$ SD} & \blueedit{--} & \blueedit{--} & \blueedit{0.9585 $\pm$ 0.0016} & \blueedit{91.82 $\pm$ 0.43} & \blueedit{97.30 $\pm$ 0.39} & \blueedit{90.94 $\pm$ 0.18} & \blueedit{93.36 $\pm$ 0.28} \\
\midrule
Standard BCE adaptation & -- & -- & -- & 87.16 & 95.99 & 87.44 & 90.20 \\
Effort$^\dagger$ & -- & -- & -- & 90.29 & 95.73 & 89.13 & 91.72 \\
\bottomrule
\end{tabular}}
\end{table}

\begin{table}[h]
\centering\small
\caption{\textbf{Benchmark bACC (\%) of repeated full searches.} The last two
columns repeat the same-backbone rows of Table~\ref{tab:main-results}.}
\label{tab:repeated-searches-benchmarks}
\setlength{\tabcolsep}{4pt}
\begin{tabular}{@{}llccccc c@{}}
\toprule
Level & Benchmark & Seed 0 & Seed 1 & Seed 2 & Mean $\pm$ s.d. & BCE & Effort$^\dagger$ \\
\midrule
L0 & AIGI-Now & 94.73 & 94.64 & 94.88 & 94.75 $\pm$ 0.12 & 87.28 & 89.60 \\
L0 & Chameleon & 94.87 & 93.01 & 93.09 & 93.66 $\pm$ 1.05 & 84.74 & 92.31 \\
L0 & SynthWildX & 94.37 & 94.55 & 93.54 & 94.15 $\pm$ 0.54 & 90.19 & 91.35 \\
L0 & AIGIBench & 88.21 & 88.31 & 88.94 & 88.49 $\pm$ 0.40 & 86.43 & 87.91 \\
\midrule
L1 & GenImage & 97.57 & 97.29 & 96.91 & 97.26 $\pm$ 0.33 & 95.92 & 95.35 \\
L1 & Synthbuster & 99.72 & 99.68 & 99.24 & 99.55 $\pm$ 0.27 & 98.82 & 98.73 \\
L1 & AIGCDetectBench & 96.42 & 96.68 & 96.46 & 96.52 $\pm$ 0.14 & 94.16 & 92.66 \\
L1 & WildRF & 98.40 & 97.40 & 98.56 & 98.12 $\pm$ 0.63 & 95.05 & 96.16 \\
\midrule
L2 & Community Forensics & 97.09 & 96.64 & 97.42 & 97.05 $\pm$ 0.39 & 95.21 & 94.19 \\
L2 & DRCT-2M & 99.26 & 99.13 & 99.32 & 99.24 $\pm$ 0.10 & 98.78 & 98.93 \\
L2 & RealChain & 84.91 & 83.32 & 85.20 & 84.48 $\pm$ 1.01 & 78.83 & 83.66 \\
L2 & DailyBench-Fake & 86.52 & 85.82 & 85.33 & 85.89 $\pm$ 0.60 & 76.95 & 79.73 \\
\bottomrule
\end{tabular}
\end{table}

\subsection{Per-Benchmark Capability and Configuration Results}
\label{app:configuration-results}

Tables~\ref{tab:capability-benchmarks}--\ref{tab:configuration-benchmarks}
expand the main-text means into pooled bACC for each benchmark, using the
configurations in Appendix~\ref{app:baseline-configurations}. Community Forensics
contains 51,636 evaluated images in the local runs and 51,836 in the
proposer and training-source runs; each score uses its run's exported cohort.

\begin{table}[t]
\centering\small
\caption{\textbf{Capability search: individual benchmark results.} Pooled bACC (\%, $\uparrow$) after 30 proposals; row labels specify the two streams.}
\label{tab:capability-benchmarks}
\definecolor{AppLZero}{HTML}{53799C}
\definecolor{AppLOne}{HTML}{528673}
\definecolor{AppLTwo}{HTML}{B78746}
\definecolor{AppAccent}{HTML}{247E73}
\definecolor{AppMuted}{HTML}{57616B}
\definecolor{AppRule}{HTML}{C4CCD2}
\definecolor{AppHeader}{HTML}{E9EEF2}
\definecolor{AppStripe}{HTML}{F5F7F8}
\makeatletter
\let\AppSavedRuleColor\CT@arc@
\newcommand{\AppRestoreRuleColor}{\global\let\CT@arc@\AppSavedRuleColor}
\makeatother
\arrayrulecolor{AppRule}
\setlength{\arrayrulewidth}{0.35pt}
\setlength{\tabcolsep}{4pt}
\renewcommand{\arraystretch}{1.12}
\fontsize{9}{10.5}\selectfont
\newcommand{\AppKey}[1]{\cellcolor{AppAccent!12}\textbf{#1}}
\newcommand{\AppLabel}[1]{\shortstack[l]{#1}}
\newcommand{\AppBand}[2]{\multicolumn{#1}{@{}>{\columncolor{AppHeader}[0pt][0pt]}l@{}}{\strut\textbf{#2}}}

\fontsize{7}{8.5}\selectfont
\setlength{\tabcolsep}{1.2pt}
\begin{tabular}{@{}>{\raggedright\arraybackslash}p{72pt}|*{4}{>{\columncolor{AppLZero!5}}r}>{\columncolor{AppLZero!15}\bfseries}r|*{4}{>{\columncolor{AppLOne!5}}r}>{\columncolor{AppLOne!15}\bfseries}r|*{4}{>{\columncolor{AppLTwo!5}}r}>{\columncolor{AppLTwo!15}\bfseries}r|>{\columncolor{black!9}\bfseries}r@{}}
\toprule
 & \multicolumn{5}{>{\columncolor{AppLZero!22}}c|}{\textbf{L0}} & \multicolumn{5}{>{\columncolor{AppLOne!22}}c|}{\textbf{L1}} & \multicolumn{5}{>{\columncolor{AppLTwo!22}}c|}{\textbf{L2}} & \cellcolor{black!15}\textbf{All} \\
\cmidrule(lr){2-6}\cmidrule(lr){7-11}\cmidrule(lr){12-16}
\textbf{Setting} & \rotatebox{80}{AIGI-Now} & \rotatebox{80}{Chameleon} & \rotatebox{80}{SynthWildX} & \rotatebox{80}{AIGIBench} & \rotatebox{80}{Mean} & \rotatebox{80}{GenImage} & \rotatebox{80}{Synthbuster} & \rotatebox{80}{\shortstack[l]{AIGCDetect\\Bench}} & \rotatebox{80}{WildRF} & \rotatebox{80}{Mean} & \rotatebox{80}{\shortstack[l]{Community\\Forensics}} & \rotatebox{80}{DRCT-2M} & \rotatebox{80}{RealChain} & \rotatebox{80}{\shortstack[l]{DailyBench-\\Fake}} & \rotatebox{80}{Mean} & Mean \\
\midrule
Frozen reference & 77.51 & 82.82 & 87.78 & 80.57 & 82.17 & 88.33 & 97.78 & 84.18 & 92.85 & 90.79 & 82.76 & 89.28 & 76.44 & 70.67 & 79.79 & 84.25 \\
T0, T0 & 82.12 & 88.46 & 92.08 & 82.69 & 86.34 & 90.34 & 98.51 & 87.23 & 94.92 & 92.75 & 86.00 & 90.99 & 78.82 & 74.60 & 82.60 & 87.23 \\
T0, T1 & 81.81 & 86.28 & 92.09 & 81.77 & 85.49 & 89.20 & 98.79 & 85.76 & 95.84 & 92.40 & 84.52 & 88.65 & 79.52 & 75.71 & 82.10 & 86.66 \\
T2, T2 & 91.45 & 94.00 & 91.37 & 88.15 & 91.24 & 96.73 & 99.46 & 95.00 & 96.24 & 96.86 & 95.03 & 99.34 & 80.63 & 80.86 & 88.97 & 92.36 \\
\bottomrule
\end{tabular}
\AppRestoreRuleColor
\end{table}

\begin{table}[t]
\centering\small
\caption{\textbf{Backbone initialization and discovered detectors.} Pooled bACC (\%, $\uparrow$) before and after each 240-proposal search.}
\label{tab:backbone-benchmarks}
\definecolor{AppLZero}{HTML}{53799C}
\definecolor{AppLOne}{HTML}{528673}
\definecolor{AppLTwo}{HTML}{B78746}
\definecolor{AppAccent}{HTML}{247E73}
\definecolor{AppMuted}{HTML}{57616B}
\definecolor{AppRule}{HTML}{C4CCD2}
\definecolor{AppHeader}{HTML}{E9EEF2}
\definecolor{AppStripe}{HTML}{F5F7F8}
\makeatletter
\let\AppSavedRuleColor\CT@arc@
\newcommand{\AppRestoreRuleColor}{\global\let\CT@arc@\AppSavedRuleColor}
\makeatother
\arrayrulecolor{AppRule}
\setlength{\arrayrulewidth}{0.35pt}
\setlength{\tabcolsep}{4pt}
\renewcommand{\arraystretch}{1.12}
\fontsize{9}{10.5}\selectfont
\newcommand{\AppKey}[1]{\cellcolor{AppAccent!12}\textbf{#1}}
\newcommand{\AppLabel}[1]{\shortstack[l]{#1}}
\newcommand{\AppBand}[2]{\multicolumn{#1}{@{}>{\columncolor{AppHeader}[0pt][0pt]}l@{}}{\strut\textbf{#2}}}

\fontsize{7}{8.5}\selectfont
\setlength{\tabcolsep}{1.2pt}
\begin{tabular}{@{}>{\raggedright\arraybackslash}p{72pt}|*{4}{>{\columncolor{AppLZero!5}}r}>{\columncolor{AppLZero!15}\bfseries}r|*{4}{>{\columncolor{AppLOne!5}}r}>{\columncolor{AppLOne!15}\bfseries}r|*{4}{>{\columncolor{AppLTwo!5}}r}>{\columncolor{AppLTwo!15}\bfseries}r|>{\columncolor{black!9}\bfseries}r@{}}
\toprule
 & \multicolumn{5}{>{\columncolor{AppLZero!22}}c|}{\textbf{L0}} & \multicolumn{5}{>{\columncolor{AppLOne!22}}c|}{\textbf{L1}} & \multicolumn{5}{>{\columncolor{AppLTwo!22}}c|}{\textbf{L2}} & \cellcolor{black!15}\textbf{All} \\
\cmidrule(lr){2-6}\cmidrule(lr){7-11}\cmidrule(lr){12-16}
\textbf{Setting} & \rotatebox{80}{AIGI-Now} & \rotatebox{80}{Chameleon} & \rotatebox{80}{SynthWildX} & \rotatebox{80}{AIGIBench} & \rotatebox{80}{Mean} & \rotatebox{80}{GenImage} & \rotatebox{80}{Synthbuster} & \rotatebox{80}{\shortstack[l]{AIGCDetect\\Bench}} & \rotatebox{80}{WildRF} & \rotatebox{80}{Mean} & \rotatebox{80}{\shortstack[l]{Community\\Forensics}} & \rotatebox{80}{DRCT-2M} & \rotatebox{80}{RealChain} & \rotatebox{80}{\shortstack[l]{DailyBench-\\Fake}} & \rotatebox{80}{Mean} & Mean \\
\midrule
DINOv3-H, initial & 77.51 & 82.82 & 87.78 & 80.57 & 82.17 & 88.33 & 97.78 & 84.18 & 92.85 & 90.79 & 82.76 & 89.28 & 76.44 & 70.67 & 79.79 & 84.25 \\
DINOv3-H, discovered & 94.73 & 94.87 & 94.37 & 88.21 & 93.05 & 97.57 & 99.72 & 96.42 & 98.40 & 98.03 & 97.09 & 99.26 & 84.91 & 86.52 & 91.95 & 94.34 \\
\addlinespace[2pt]
DINOv3-L, initial & 75.73 & 79.37 & 87.63 & 80.23 & 80.74 & 77.71 & 93.85 & 74.62 & 90.69 & 84.22 & 75.46 & 82.95 & 74.78 & 66.10 & 74.82 & 79.93 \\
DINOv3-L, discovered & 93.35 & 89.42 & 90.18 & 86.53 & 89.87 & 92.02 & 98.67 & 91.23 & 96.00 & 94.48 & 94.35 & 96.82 & 80.24 & 74.54 & 86.49 & 90.28 \\
\addlinespace[2pt]
DINOv2-L, initial & 61.59 & 61.02 & 76.93 & 72.16 & 67.93 & 55.74 & 81.13 & 56.22 & 81.42 & 68.63 & 62.36 & 56.53 & 69.55 & 55.44 & 60.97 & 65.84 \\
DINOv2-L, discovered & 87.59 & 76.14 & 84.87 & 80.21 & 82.20 & 78.77 & 92.09 & 74.24 & 89.61 & 83.68 & 86.02 & 91.65 & 77.70 & 74.12 & 82.37 & 82.75 \\
\addlinespace[2pt]
CLIP-L, initial & 66.39 & 56.62 & 74.66 & 69.95 & 66.91 & 64.19 & 80.24 & 62.62 & 81.06 & 72.03 & 71.17 & 74.26 & 66.54 & 59.03 & 67.75 & 68.89 \\
CLIP-L, discovered & 85.84 & 75.07 & 82.51 & 86.84 & 82.57 & 80.25 & 89.68 & 77.00 & 87.98 & 83.73 & 84.93 & 88.43 & 79.83 & 54.95 & 77.04 & 81.11 \\
\addlinespace[2pt]
ResNet-50, initial & 53.86 & 62.39 & 73.44 & 62.23 & 62.98 & 52.96 & 75.14 & 53.28 & 73.99 & 63.84 & 58.52 & 49.50 & 67.16 & 58.31 & 58.37 & 61.73 \\
ResNet-50, discovered & 75.51 & 84.61 & 76.71 & 67.24 & 76.02 & 76.07 & 70.45 & 66.30 & 78.99 & 72.95 & 73.41 & 85.35 & 72.46 & 55.49 & 71.68 & 73.55 \\
\bottomrule
\end{tabular}
\AppRestoreRuleColor
\end{table}

\begin{table}[t]
\centering\small
\caption{\textbf{Proposer and training-source results.} Pooled bACC (\%, $\uparrow$). The reference uses Qwen3.8-27B and OpenFake.}
\label{tab:configuration-benchmarks}
\definecolor{AppLZero}{HTML}{53799C}
\definecolor{AppLOne}{HTML}{528673}
\definecolor{AppLTwo}{HTML}{B78746}
\definecolor{AppAccent}{HTML}{247E73}
\definecolor{AppMuted}{HTML}{57616B}
\definecolor{AppRule}{HTML}{C4CCD2}
\definecolor{AppHeader}{HTML}{E9EEF2}
\definecolor{AppStripe}{HTML}{F5F7F8}
\makeatletter
\let\AppSavedRuleColor\CT@arc@
\newcommand{\AppRestoreRuleColor}{\global\let\CT@arc@\AppSavedRuleColor}
\makeatother
\arrayrulecolor{AppRule}
\setlength{\arrayrulewidth}{0.35pt}
\setlength{\tabcolsep}{4pt}
\renewcommand{\arraystretch}{1.12}
\fontsize{9}{10.5}\selectfont
\newcommand{\AppKey}[1]{\cellcolor{AppAccent!12}\textbf{#1}}
\newcommand{\AppLabel}[1]{\shortstack[l]{#1}}
\newcommand{\AppBand}[2]{\multicolumn{#1}{@{}>{\columncolor{AppHeader}[0pt][0pt]}l@{}}{\strut\textbf{#2}}}

\fontsize{7}{8.5}\selectfont
\setlength{\tabcolsep}{1.2pt}
\begin{tabular}{@{}>{\raggedright\arraybackslash}p{72pt}|*{4}{>{\columncolor{AppLZero!5}}r}>{\columncolor{AppLZero!15}\bfseries}r|*{4}{>{\columncolor{AppLOne!5}}r}>{\columncolor{AppLOne!15}\bfseries}r|*{4}{>{\columncolor{AppLTwo!5}}r}>{\columncolor{AppLTwo!15}\bfseries}r|>{\columncolor{black!9}\bfseries}r@{}}
\toprule
 & \multicolumn{5}{>{\columncolor{AppLZero!22}}c|}{\textbf{L0}} & \multicolumn{5}{>{\columncolor{AppLOne!22}}c|}{\textbf{L1}} & \multicolumn{5}{>{\columncolor{AppLTwo!22}}c|}{\textbf{L2}} & \cellcolor{black!15}\textbf{All} \\
\cmidrule(lr){2-6}\cmidrule(lr){7-11}\cmidrule(lr){12-16}
\textbf{Setting} & \rotatebox{80}{AIGI-Now} & \rotatebox{80}{Chameleon} & \rotatebox{80}{SynthWildX} & \rotatebox{80}{AIGIBench} & \rotatebox{80}{Mean} & \rotatebox{80}{GenImage} & \rotatebox{80}{Synthbuster} & \rotatebox{80}{\shortstack[l]{AIGCDetect\\Bench}} & \rotatebox{80}{WildRF} & \rotatebox{80}{Mean} & \rotatebox{80}{\shortstack[l]{Community\\Forensics}} & \rotatebox{80}{DRCT-2M} & \rotatebox{80}{RealChain} & \rotatebox{80}{\shortstack[l]{DailyBench-\\Fake}} & \rotatebox{80}{Mean} & Mean \\
\midrule
\AppKey{Main reference} & 94.73 & 94.87 & 94.37 & 88.21 & 93.05 & 97.57 & 99.72 & 96.42 & 98.40 & 98.03 & 97.09 & 99.26 & 84.91 & 86.52 & 91.95 & 94.34 \\
DeepSeek-Flash & 93.56 & 93.68 & 93.66 & 87.17 & 92.02 & 97.50 & 99.54 & 96.68 & 96.72 & 97.61 & 96.30 & 99.47 & 87.24 & 85.10 & 92.03 & 93.89 \\
GPT-5.6-Terra & 91.21 & 93.02 & 93.75 & 87.91 & 91.47 & 97.66 & 99.54 & 95.87 & 97.04 & 97.53 & 96.38 & 99.22 & 81.81 & 80.63 & 89.51 & 92.84 \\
GenImage 20K & 80.29 & 93.29 & 95.25 & 90.18 & 89.75 & 99.29 & 98.96 & 98.62 & 96.56 & 98.36 & 96.12 & 99.92 & 78.14 & 84.54 & 89.68 & 92.60 \\
Community Forensics 20K & 86.60 & 84.76 & 88.93 & 84.97 & 86.31 & 97.61 & 99.46 & 92.62 & 94.00 & 95.92 & 95.10 & 99.05 & 84.04 & 72.45 & 87.66 & 89.97 \\
\bottomrule
\end{tabular}
\AppRestoreRuleColor
\end{table}

\paragraph{Where adaptation helps.}
At 30 proposals, T2 search exceeds T0+T1 on eleven of the twelve benchmarks;
SynthWildX is the exception. The advantage therefore extends across sources.
With the full search budget, all three DINO backbones improve over their
frozen references on every benchmark. CLIP-L and ResNet-50 improve
on eleven and ten, respectively, while both lose accuracy on DailyBench-Fake
and ResNet-50 also declines on Synthbuster. Higher level means thus coexist
with source-specific weaknesses in the discovered programs.

\paragraph{Where configurations differ.}
Changing the proposer or training source also changes the distribution of
gains. DeepSeek slightly exceeds the main run on L2, helped by RealChain,
while the main run leads overall. GenImage training yields the highest L1
mean, but its lower AIGI-Now and RealChain scores leave OpenFake training
stronger overall. The tables retain the main benchmark groups; GenImage
and Community Forensics serve as training-source evaluations in their
respective training runs.

\subsection{Search Trajectories across Models}
\label{app:model-trajectories}
\label{app:configuration-curves}

\begin{figure}[t]
\centering
\includegraphics[width=\linewidth]{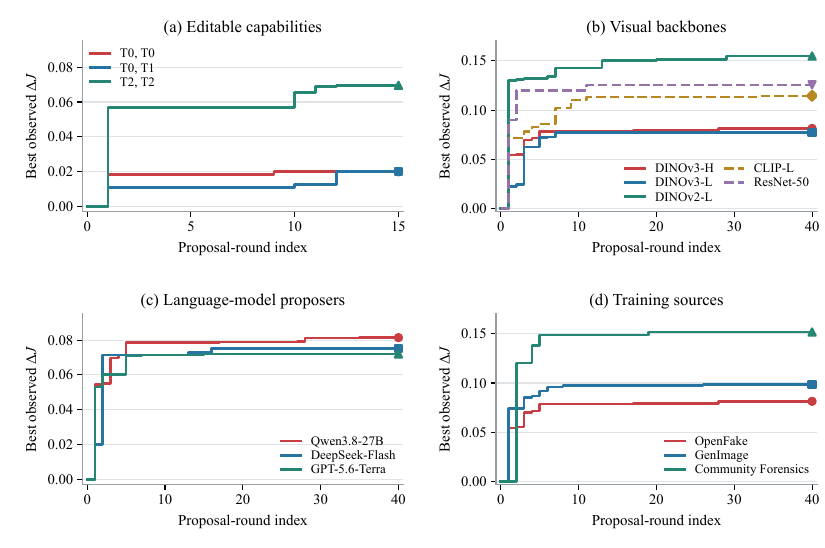}
\caption{\textbf{Search across capabilities, models, and data sources.}
Best observed $\Delta J$ over each initialization, aggregated through each
local proposal index across streams, with failed proposals retaining their
positions. Streams run asynchronously, so index order differs from the
completion order used in Figure~\ref{fig:search-progress}.}
\label{fig:configuration-curves}
\end{figure}

The configuration searches reach their strongest programs through different
design paths (Figure~\ref{fig:configuration-curves} and
Table~\ref{tab:configuration-trace-summary}). DINOv3-L reaches its best
objective at local index 7, whereas CLIP-L improves through index 40.
The main Qwen run combines training resampling with patch geometry;
Appendix~\ref{app:trace-analysis} follows that lineage. The comparisons below
show how other proposers and backbones use measured alternatives, with the
resulting recipes collected in Appendix~\ref{app:configuration-recipes}.

\begin{table}[t]
\centering\small
\caption{\textbf{Trajectory profiles across proposers and backbones.}
Scored proposals count new accepted or rejected evaluations out of all
recorded proposal outcomes, excluding initialization. The selected program
is identified by local round/stream.}
\label{tab:configuration-trace-summary}
\definecolor{AppLZero}{HTML}{53799C}
\definecolor{AppLOne}{HTML}{528673}
\definecolor{AppLTwo}{HTML}{B78746}
\definecolor{AppAccent}{HTML}{247E73}
\definecolor{AppMuted}{HTML}{57616B}
\definecolor{AppRule}{HTML}{C4CCD2}
\definecolor{AppHeader}{HTML}{E9EEF2}
\definecolor{AppStripe}{HTML}{F5F7F8}
\makeatletter
\let\AppSavedRuleColor\CT@arc@
\newcommand{\AppRestoreRuleColor}{\global\let\CT@arc@\AppSavedRuleColor}
\makeatother
\arrayrulecolor{AppRule}
\setlength{\arrayrulewidth}{0.35pt}
\setlength{\tabcolsep}{4pt}
\renewcommand{\arraystretch}{1.12}
\fontsize{9}{10.5}\selectfont
\newcommand{\AppKey}[1]{\cellcolor{AppAccent!12}\textbf{#1}}
\newcommand{\AppLabel}[1]{\shortstack[l]{#1}}
\newcommand{\AppBand}[2]{\multicolumn{#1}{@{}>{\columncolor{AppHeader}[0pt][0pt]}l@{}}{\strut\textbf{#2}}}

\begin{tabular}{@{}l|r|>{\columncolor{AppAccent!7}}r|l@{}}
\toprule
\rowcolor{AppHeader}
\textbf{Configuration} & \textbf{Scored proposals} & \textbf{Best $J$ $\uparrow$} & \textbf{Selected program} \\
\midrule
\AppKey{DINOv3-H / Qwen} & 156/240 & 0.9644 & R35/s1 \\
DINOv3-L / Qwen & 171/240 & 0.9410 & R7/s1 \\
DINOv2-L / Qwen & 143/240 & 0.8916 & R29/s1 \\
CLIP-L / Qwen & 110/240 & 0.8767 & R40/s0 \\
ResNet-50 / Qwen & 94/240 & 0.8243 & R11/s2 \\
\midrule
DINOv3-H / DeepSeek & 86/188 & 0.9581 & R16/s1 \\
DINOv3-H / Terra & 166/210 & 0.9548 & R15/s2 \\
\bottomrule
\end{tabular}
\AppRestoreRuleColor
\end{table}

\paragraph{Transferring a measured adaptation configuration.}
\label{app:proposer-traces}
DeepSeek first develops a three-view detector with JPEG, resampling, and
blur during training. Widening the resampling range leaves $J$ unchanged
at 0.9555, prompting a test of an adaptation configuration already measured
in another stream. This transfer changes LoRA rank and scaling, target
modules, dropout, and training duration while preserving the views, image
operation, loss, and readout. It raises $J$ to 0.9581 and the processing
mean from 0.9259 to 0.9352. The experiment develops the existing augmentation recipe by
changing how the backbone learns from it.

\paragraph{Revisiting a loss construction.}
Terra's research card cites an earlier program using inclusive class
compactness. Restoring that construction in place of leave-one-out
compactness changes only the adaptation-loss method: $J$ rises from 0.9538
to 0.9548 and source score \texttt{g1} from 0.9375 to 0.9428, while the
processing mean stays nearly unchanged (0.9319 to 0.9317). The result ties
the cited program and locates the recovered benefit in source performance.

\paragraph{Combining designs on DINO backbones.}
\label{app:backbone-traces}
DINOv3-L retains a two-view degradation-trained recipe and adds patch
supervision with a revised consistency loss. This exploratory combination
raises $J$ from 0.9362 to 0.9410 and the joint-processing score
\texttt{d5} from 0.8257 to 0.8407. DINOv2-L instead combines a patch-norm
regularizer from a linear-readout program with a three-view MLP, using a
shorter readout fit. Its $J$ reaches 0.8916, above both source programs
(0.8878 and 0.8859). In both cases, measured programs supply complementary
designs for a subsequent combination.

\paragraph{Separating source gains from processing gains.}
CLIP-L and ResNet-50 simplify expensive training operations to obtain
scored revisions. CLIP-L adds a cheaper resampling branch to its JPEG
recipe, raising $J$ from 0.8613 to 0.8767. Source score \texttt{g3} rises
from 0.7624 to 0.8174, but \texttt{d5} falls from 0.7065 to 0.6819,
contrary to the proposal's prediction. Compared with an earlier program
without a custom training-image operation, ResNet-50's JPEG-only recipe
has higher $J$ (0.8243 versus 0.8184) and a lower processing mean
(0.8686 versus 0.8726). These breakdowns reveal
the source--processing tradeoffs behind an improved aggregate objective.

\paragraph{\blueedit{Processing profiles across backbones.}}
\blueedit{Transferable real/fake discrimination benefits from complementary
image scales. DDA~\citep{dda} and Aligned Datasets~\citep{aligneddatasets}
reduce mismatches between real and synthetic training images through
alignment. At inference, resizing and recompression preserve these labels
but can change how well the same representation separates the classes.
Across all five backbones, frozen and selected programs have their two
lowest condition AUROCs on d4/d5 (Table~\ref{tab:program-condition-auroc}).
Both conditions downscale the final image and compress twice; d3 instead
downscales and restores the size. Adding a half-scale readout to R35's raw
view improves d4/d5 by 0.028/0.046, against 0.002 on JPEG-only d2.
Removing training resampling lowers d4 below all three R35 seeds, whose
AUROC spans are 0.015 on d4 and 0.009 on d5. With DDA-style's default
adapter fixed, the three-view readout improves L2 bACC by 3.24 points
(Table~\ref{tab:recipe-readout-tuning}). \textbf{Covering image scale at
inference} complements training-data alignment by improving transferable
discrimination from the same learned representation.}

\blueedit{Cross-source discrimination and processing robustness are distinct
dimensions of generalization. UnivFD~\citep{univfd} demonstrates the
transferability of frozen CLIP features across generators. CLIP-L's mean
AUROC over the four development source collections
rises from 0.774 to 0.885 after BCE adaptation, while d5 falls from 0.895
to 0.832. DINOv2-L, under the same ViT-L/14 architecture and adaptation
setting, reaches a similar source mean of 0.883 and a higher d5
of 0.894, reversing their frozen d5 ordering (CLIP-L 0.895 versus
DINOv2-L 0.843). \textbf{Source discrimination can improve while processing
robustness declines}, even for a backbone with strong frozen-feature
transfer. CLIP-L's 15 highest-$J$
programs all use high-pass views, compared with none for the other four
backbones. Transferring R35's unchanged RGB recipe to CLIP-L raises d5
AUROC from its selected program's 0.831 to 0.901 and $J$ from 0.8767 to
0.8935, showing that the reduction in processing robustness depends on
the recipe. With this same complete recipe, overall/L2 bACC rises from
81.11/77.04 to 82.92/78.90 (Table~\ref{tab:recipe-transfer}).}

\begin{table}[t]
\centering\small
\caption{\blueedit{\textbf{Processing-condition AUROC and program views.} (a) AUROC on the same 1,640-image pool; conditions d0--d7 are defined in Table~\ref{tab:feedback-processing}. The source mean averages AUROC over the four development source collections. The original search $d$-scores average AUROC and bACC. (b) R35/s1 retraining and readout checks. (c) High-pass use among the 15 highest-$J$ valid programs per backbone.}}
\label{tab:program-condition-auroc}
\textbf{(a) Frozen, BCE, selected and transferred programs}\par\smallskip
\setlength{\tabcolsep}{3pt}
\begin{tabular}{@{}llccccccccc@{}}
\toprule
Backbone & Program & d0 & d1 & d2 & d3 & d4 & d5 & d6 & d7 & Source mean \\
\midrule
DINOv3-H & Frozen & 0.944 & 0.940 & 0.925 & 0.920 & 0.895 & 0.880 & 0.899 & 0.912 & 0.934 \\
 & BCE & 0.992 & 0.990 & 0.972 & 0.980 & 0.903 & 0.886 & 0.977 & 0.972 & 0.961 \\
 & Selected R35/s1 & 0.990 & 0.990 & 0.972 & 0.988 & 0.958 & 0.935 & 0.978 & 0.982 & 0.990 \\
\midrule
DINOv3-L & Frozen & 0.930 & 0.927 & 0.917 & 0.913 & 0.873 & 0.872 & 0.889 & 0.898 & 0.914 \\
 & BCE & 0.994 & 0.992 & 0.978 & 0.987 & 0.884 & 0.860 & 0.982 & 0.972 & 0.927 \\
 & Selected R7/s1 & 0.991 & 0.990 & 0.973 & 0.988 & 0.936 & 0.914 & 0.982 & 0.980 & 0.974 \\
\midrule
DINOv2-L & Frozen & 0.890 & 0.889 & 0.861 & 0.886 & 0.856 & 0.843 & 0.876 & 0.882 & 0.761 \\
 & BCE & 0.985 & 0.984 & 0.936 & 0.961 & 0.908 & 0.894 & 0.970 & 0.962 & 0.883 \\
 & Selected R29/s1 & 0.987 & 0.986 & 0.960 & 0.973 & 0.933 & 0.918 & 0.972 & 0.977 & 0.926 \\
\midrule
CLIP-L & Frozen & 0.964 & 0.961 & 0.932 & 0.956 & 0.900 & 0.895 & 0.951 & 0.918 & 0.774 \\
 & BCE & 0.994 & 0.993 & 0.977 & 0.987 & 0.803 & 0.832 & 0.991 & 0.969 & 0.885 \\
 & Selected R40/s0 & 0.995 & 0.994 & 0.982 & 0.992 & 0.877 & 0.831 & 0.990 & 0.983 & 0.913 \\
 & R35 transfer & 0.995 & 0.995 & 0.981 & 0.994 & 0.913 & 0.901 & 0.993 & 0.985 & 0.929 \\
\midrule
ResNet-50 & Frozen & 0.903 & 0.899 & 0.875 & 0.876 & 0.861 & 0.848 & 0.876 & 0.886 & 0.714 \\
 & Selected R11/s2 & 0.975 & 0.974 & 0.953 & 0.945 & 0.853 & 0.791 & 0.957 & 0.952 & 0.863 \\
\bottomrule
\end{tabular}
\par\medskip
\textbf{(b) R35 component checks (AUROC)}\par\smallskip
\begin{tabular}{@{}lccc@{}}
\toprule
Variant & d2 & d4 & d5 \\
\midrule
R35 seed 0 & 0.972 & 0.958 & 0.935 \\
R35 seed 1 & 0.975 & 0.948 & 0.934 \\
R35 seed 2 & 0.980 & 0.963 & 0.943 \\
\midrule
Remove resampling & 0.965 & 0.934 & 0.923 \\
Raw readout & 0.971 & 0.927 & 0.886 \\
Raw + half readout & 0.973 & 0.955 & 0.932 \\
\bottomrule
\end{tabular}
\par\medskip
\textbf{(c) High-pass view use}\par\smallskip
\begin{tabular}{@{}lccccc@{}}
\toprule
Backbone & DINOv3-H & DINOv3-L & DINOv2-L & CLIP-L & ResNet-50 \\
\midrule
High-pass / top 15 & 0/15 & 0/15 & 0/15 & 15/15 & 0/15 \\
\bottomrule
\end{tabular}
\end{table}

\subsection{Robustness to Image Processing}
\label{app:robustness}

We evaluate JPEG recompression, resizing, and Gaussian blur, following the
three perturbation families studied by DDA~\citep{dda}. The six benchmarks
cover each feedback level: AIGI-Now and Chameleon (L0), GenImage and
Synthbuster (L1), and DRCT-2M and DailyBench-Fake (L2). We compare ForenEvolve
with NPR, UnivFD, DRCT, GAPL, and BCNet.

\begin{figure}[t]
\centering
\includegraphics[width=\linewidth]{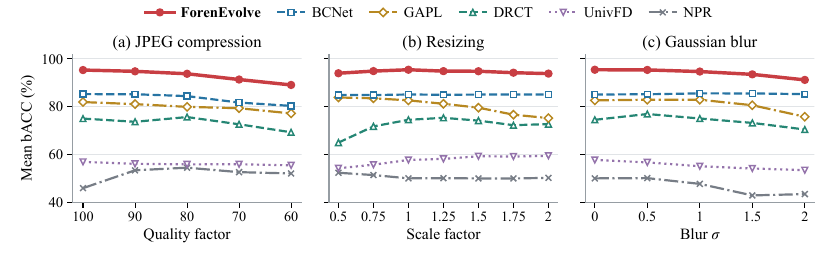}
\caption{\textbf{Robustness to image processing.} Mean bACC over six benchmarks,
equally weighted, under JPEG compression, resizing, and Gaussian blur.}
\label{fig:degradation-robustness}
\end{figure}

\paragraph{Mean results.}
Search feedback contains mild versions of these operations on a fixed pool of
1,640 images (JPEG quality 75--95, resizing by 0.70--1.15, and blur
$\sigma=0.6$ within a blur--noise--JPEG composite); this study sweeps stronger
settings on new images. ForenEvolve achieves the highest mean bACC at every
tested setting (Figure~\ref{fig:degradation-robustness}). At JPEG quality 60,
resize factor 2, and blur $\sigma=2$, all outside the feedback range, it
reaches 89.14\%, 93.88\%, and 91.25\%, exceeding BCNet by 8.76, 8.71, and
5.96 percentage points. The detector's robustness thus extends beyond the
severities used as feedback.

\begin{figure}[p]
\centering
\includegraphics[width=\linewidth]{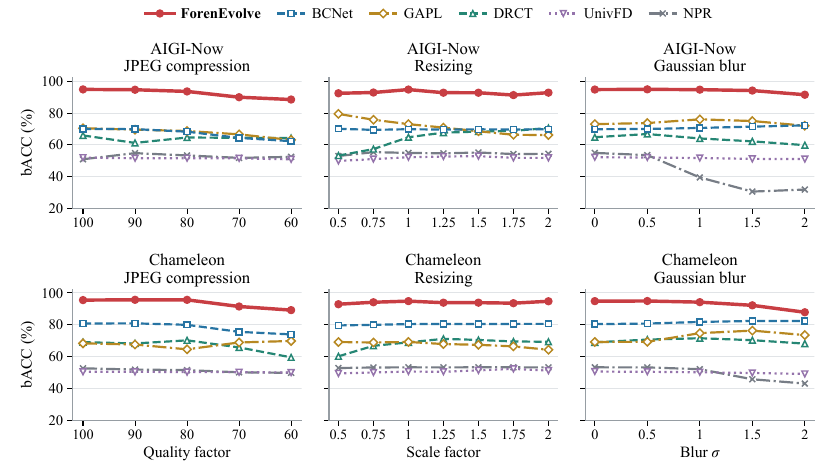}
\caption{\textbf{Robustness on L0 benchmarks.} bACC on AIGI-Now and Chameleon
under JPEG compression, resizing, and Gaussian blur.}
\label{fig:robustness-l0}
\end{figure}

\begin{figure}[p]
\centering
\includegraphics[width=\linewidth]{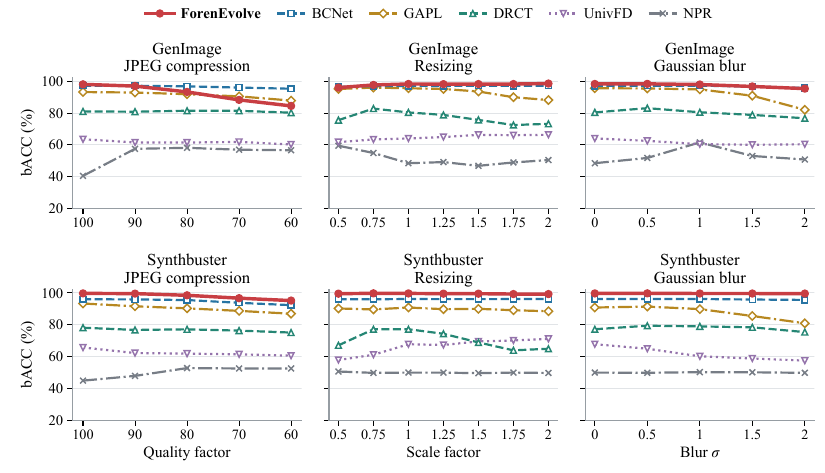}
\caption{\textbf{Robustness on L1 benchmarks.} bACC on GenImage and Synthbuster
under JPEG compression, resizing, and Gaussian blur.}
\label{fig:robustness-l1}
\end{figure}

\begin{figure}[p]
\centering
\includegraphics[width=\linewidth]{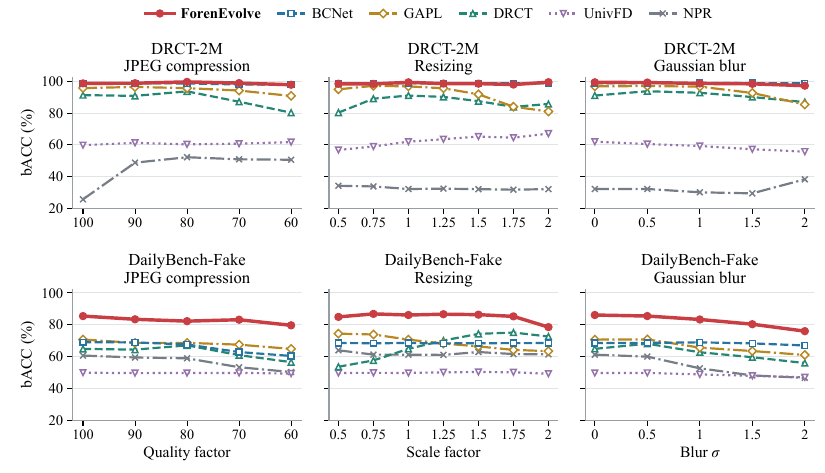}
\caption{\textbf{Robustness on L2 benchmarks.} bACC on DRCT-2M and DailyBench-Fake
under JPEG compression, resizing, and Gaussian blur.}
\label{fig:robustness-l2}
\end{figure}

\paragraph{Conditions and aggregation.}
JPEG quality factors are $q\in\{100,90,80,70,60\}$. Resizing uses factors
$r\in\{0.5,0.75,1.0,1.25,1.5,1.75,2.0\}$, and Gaussian blur uses
$\sigma\in\{0,0.5,1.0,1.5,2.0\}$. The clean reference is unmodified;
JPEG quality 100 includes recompression, while scale 1 and blur 0 are
identity conditions. Figure~\ref{fig:degradation-robustness} weights the
six benchmarks equally at each condition. Figures~\ref{fig:robustness-l0}--\ref{fig:robustness-l2}
show the individual benchmarks using consistent axes and method colors.

All three processing families also occur in search feedback
(Table~\ref{tab:feedback-processing}). The selected detector's training
operation uses bilinear downscaling and restoration at scales $[0.60,1]$
with probability 0.70. The final tests sweep each family separately to
measure sensitivity to its severity; the resampling trials that led to the
training operation are reconstructed in Appendix~\ref{app:trace-analysis}.

Table~\ref{tab:robustness-drops} complements the absolute-score curves
with clean bACC minus treated bACC, in percentage points. It reports JPEG
quality 60, blur $\sigma=2$, and each benchmark's worst nonidentity resize
scale. Its resize mean averages these per-benchmark worst cases, whereas
Figure~\ref{fig:degradation-robustness} averages benchmarks at a common scale.

\begin{table}[t]
\centering
\small
\caption{\textbf{ForenEvolve's degradation sensitivity.}
Clean bACC is in percent; drops are in percentage points.
Resize reports each benchmark's largest drop over nonidentity scales.
The last row averages the six benchmark rows.}
\label{tab:robustness-drops}
\definecolor{AppLZero}{HTML}{53799C}
\definecolor{AppLOne}{HTML}{528673}
\definecolor{AppLTwo}{HTML}{B78746}
\definecolor{AppAccent}{HTML}{247E73}
\definecolor{AppMuted}{HTML}{57616B}
\definecolor{AppRule}{HTML}{C4CCD2}
\definecolor{AppHeader}{HTML}{E9EEF2}
\definecolor{AppStripe}{HTML}{F5F7F8}
\makeatletter
\let\AppSavedRuleColor\CT@arc@
\newcommand{\AppRestoreRuleColor}{\global\let\CT@arc@\AppSavedRuleColor}
\makeatother
\arrayrulecolor{AppRule}
\setlength{\arrayrulewidth}{0.35pt}
\setlength{\tabcolsep}{4pt}
\renewcommand{\arraystretch}{1.12}
\fontsize{9}{10.5}\selectfont
\newcommand{\AppKey}[1]{\cellcolor{AppAccent!12}\textbf{#1}}
\newcommand{\AppLabel}[1]{\shortstack[l]{#1}}
\newcommand{\AppBand}[2]{\multicolumn{#1}{@{}>{\columncolor{AppHeader}[0pt][0pt]}l@{}}{\strut\textbf{#2}}}

\begin{tabular}{@{}ll|>{\columncolor{AppAccent!6}}r|rrr@{}}
\toprule
\rowcolor{AppHeader}
\textbf{Level} & \textbf{Benchmark} & \shortstack{\textbf{Clean}\\\textbf{bACC}} & \shortstack{\textbf{JPEG 60}\\\textbf{Drop}} & \shortstack{\textbf{Resize}\\\textbf{Max. drop}} & \shortstack{\textbf{Blur 2}\\\textbf{Drop}} \\
\midrule
\cellcolor{AppLZero!16}\textbf{L0} & AIGI-Now & 94.73 & 6.26 & 3.47 & 3.24 \\
\cellcolor{AppLZero!16}\textbf{L0} & Chameleon & 94.88 & 5.64 & 1.94 & 6.98 \\
\cellcolor{AppLOne!16}\textbf{L1} & GenImage & 98.23 & 13.77 & 2.28 & 2.91 \\
\cellcolor{AppLOne!16}\textbf{L1} & Synthbuster & 99.72 & 4.51 & 0.42 & 0.11 \\
\cellcolor{AppLTwo!16}\textbf{L2} & DRCT-2M & 99.26 & 1.51 & 1.39 & 2.11 \\
\cellcolor{AppLTwo!16}\textbf{L2} & DailyBench-Fake & 86.17 & 6.46 & 7.59 & 10.13 \\
\midrule
\rowcolor{AppHeader}\multicolumn{2}{l|}{\textbf{Six-benchmark mean}} & 95.50 & 6.36 & 2.85 & 4.25 \\
\bottomrule
\end{tabular}
\AppRestoreRuleColor
\end{table}

\paragraph{Variation across benchmarks.}
The most sensitive benchmark depends on the operation. GenImage has the
largest JPEG-60 drop (13.77 points), whereas DailyBench-Fake loses most
under blur at $\sigma=2$ (10.13 points) and has the largest worst-case
resize drop. Synthbuster remains above 99\% bACC at every tested resize
and blur setting. Thus, the aggregate curves combine substantial robustness
on some sources with concentrated weaknesses on others; the benchmark
breakdowns identify which source--operation pairs remain difficult.

\clearpage
\subsection{\blueedit{Recipe Components and Reuse without Search}}
\label{app:recipe-reuse}

\begingroup
\setlength{\intextsep}{8pt}
\paragraph{\blueedit{Component contributions.}}
\blueedit{DDA~\citep{dda} aligns real images and reconstructed synthetic
counterparts in pixel and frequency domains. R35 promotes
\textbf{local real/fake similarity} through cosine alignment of class-mean
directions at each patch position, alongside an image-level margin
(Appendix~\ref{app:discovered-recipe}). Removing cosine or margin lowers
L2 bACC from 91.95\% to 90.27\% and 91.00\%, respectively
(Table~\ref{tab:recipe-component-ablation}). Local alignment supports
image-level generalization without paired reconstructions.}

\begin{table}[h]
\centering\small
\caption{\blueedit{\textbf{Component ablation of the R35/s1 recipe.} Variants retrain the fixed recipe with seed 0, reproducing the original program when unchanged. Additional training seeds measure retraining variation. All and L2 report bACC (\%).}}
\label{tab:recipe-component-ablation}
\setlength{\tabcolsep}{6pt}
\begin{tabular}{@{}lccc@{}}
\toprule
Variant & $J$ & All & L2 \\
\midrule
R35, seed 0 & 0.9644 & 94.34 & 91.95 \\
R35, seed 1 & 0.9608 & 93.40 & 91.17 \\
R35, seed 2 & 0.9648 & 94.05 & 91.85 \\
\midrule
Remove training-image resampling & 0.9585 & 93.35 & 91.63 \\
BCE loss; retain resampling and readout & 0.9581 & 93.69 & 90.75 \\
Remove patch geometry & 0.9590 & 93.75 & 90.62 \\
Remove inter-class cosine only & 0.9507 & 93.04 & 90.27 \\
Remove PCL margin only & 0.9546 & 93.37 & 91.00 \\
Readout: raw + half-scale & 0.9509 & 93.68 & 89.54 \\
Readout: raw only & 0.9447 & 92.81 & 88.85 \\
\midrule
Standard BCE, seed 0 & 0.9219 & 90.20 & 87.44 \\
Standard BCE, seed 1 & 0.9151 & 89.00 & 86.21 \\
Standard BCE, seed 2 & 0.9171 & 89.45 & 87.09 \\
\bottomrule
\end{tabular}
\end{table}

\paragraph{\blueedit{Reuse without search.}}
\blueedit{The unchanged R35 recipe significantly improves on standard BCE
on all three other Transformer backbones, both overall and on L2
(Table~\ref{tab:recipe-transfer}). It also exceeds the DINOv2-L and CLIP-L
searches overall. On the two new training sets, direct reuse significantly
improves overall bACC over BCE, while each setting's own search achieves
larger gains.}

\begin{table}[h]
\centering\small
\caption{\blueedit{\textbf{Reuse of R35 without further search.} (a) bACC (\%) for standard BCE, the fixed R35 recipe, and each setting's own 240-proposal search. (b) 95\% CIs for R35 minus BCE, in percentage points.}}
\label{tab:recipe-transfer}
\textbf{(a) Detection performance}\par\smallskip
\setlength{\tabcolsep}{5pt}
\begin{tabular}{@{}lcccccc@{}}
\toprule
 & \multicolumn{2}{c}{Standard BCE} & \multicolumn{2}{c}{R35, no search} & \multicolumn{2}{c}{Own search} \\
\cmidrule(lr){2-3}\cmidrule(lr){4-5}\cmidrule(l){6-7}
Setting & All & L2 & All & L2 & All & L2 \\
\midrule
DINOv3-L & 85.36 & 81.28 & 89.70 & 85.47 & 90.28 & 86.49 \\
DINOv2-L & 80.34 & 80.01 & 84.17 & 81.59 & 82.75 & 82.37 \\
CLIP-L & 77.24 & 73.53 & 82.92 & 78.90 & 81.11 & 77.04 \\
\midrule
GenImage training & 81.41 & 74.92 & 86.11 & 78.78 & 92.60 & 89.68 \\
Community Forensics training & 83.99 & 82.85 & 86.27 & 84.38 & 89.97 & 87.66 \\
\bottomrule
\end{tabular}
\par\medskip
\textbf{(b) Paired bootstrap intervals}\par\smallskip
\setlength{\tabcolsep}{8pt}
\begin{tabular}{@{}lcc@{}}
\toprule
Setting & All & L2 \\
\midrule
DINOv3-L & [3.65, 5.07] & [3.26, 5.24] \\
DINOv2-L & [2.78, 4.94] & [0.28, 3.09] \\
CLIP-L & [4.74, 6.62] & [4.14, 6.68] \\
\midrule
GenImage training & [3.74, 5.83] & [2.13, 5.84] \\
Community Forensics training & [1.80, 2.79] & [1.06, 1.87] \\
\bottomrule
\end{tabular}
\par\smallskip
\begin{minipage}{\linewidth}\footnotesize
CIs use 2,000 paired bootstrap draws, resampling generator groups within each
benchmark and class, then applying item-level Poisson weights with fixed
training-selected thresholds. For the two alternative training sets, the
matching benchmark is in-distribution.
\end{minipage}
\end{table}

\endgroup

\section{Experimental Lineages and Discovered Detectors}
\label{app:lineages}

\subsection{Trace Analysis Protocol}
\label{app:trace-protocol}

We reconstruct experiments from timestamped agent interactions, research
cards, program snapshots, and measurement events. A historical read counts
when a tool successfully returns a program or observation after the source
experiment was measured. We deduplicate repeated reads of the same record
within a session. Table~\ref{tab:trace-statistics} summarizes the main run;
its program-read counts use the same 240-session denominator as
Table~\ref{tab:framework-progress}(b).

Code adoption is checked against the retrieved programs. We compare
executable program members after removing comments, docstrings, and source
locations; source-matched pairs preserve all members outside the declared
component. For exploratory combinations, we identify retained components
and donor expressions separately. The resulting links connect what the
agent read, what it changed, and the measured outcome. The two cases below
use these links to examine a revised hypothesis and a cumulative design.

\begin{table}[t]
\centering\small
\caption{\textbf{Main-run trace coverage.} Initialization is excluded.
Read counts refer to sessions with a successful retrieval of a previously
measured program. Changes in $J$ use the recorded score precision.}
\label{tab:trace-statistics}
\definecolor{AppLZero}{HTML}{53799C}
\definecolor{AppLOne}{HTML}{528673}
\definecolor{AppLTwo}{HTML}{B78746}
\definecolor{AppAccent}{HTML}{247E73}
\definecolor{AppMuted}{HTML}{57616B}
\definecolor{AppRule}{HTML}{C4CCD2}
\definecolor{AppHeader}{HTML}{E9EEF2}
\definecolor{AppStripe}{HTML}{F5F7F8}
\makeatletter
\let\AppSavedRuleColor\CT@arc@
\newcommand{\AppRestoreRuleColor}{\global\let\CT@arc@\AppSavedRuleColor}
\makeatother
\arrayrulecolor{AppRule}
\setlength{\arrayrulewidth}{0.35pt}
\setlength{\tabcolsep}{4pt}
\renewcommand{\arraystretch}{1.12}
\fontsize{9}{10.5}\selectfont
\newcommand{\AppKey}[1]{\cellcolor{AppAccent!12}\textbf{#1}}
\newcommand{\AppLabel}[1]{\shortstack[l]{#1}}
\newcommand{\AppBand}[2]{\multicolumn{#1}{@{}>{\columncolor{AppHeader}[0pt][0pt]}l@{}}{\strut\textbf{#2}}}

\begin{tabular}{@{}l|>{\columncolor{AppAccent!6}}r@{}}
\toprule
\rowcolor{AppHeader}
\textbf{Statistic} & \textbf{Count} \\
\midrule
Proposal sessions & 240 \\
Candidates with a valid objective & 156/240 \\
Sessions reading historical programs & 220/240 \\
Sessions reading programs from another stream & 122/240 \\
Source-matched pairs with objectives & 45/47 \\
Improved / unchanged / decreased $J$ among scored pairs & 20 / 6 / 19 \\
\bottomrule
\end{tabular}
\AppRestoreRuleColor
\end{table}

\subsection{Hypothesis Tests and Cumulative Design}
\label{app:trace-analysis}

\paragraph{A measured tradeoff changes the next test.}
\label{app:genimage-hypothesis}
In the GenImage search, R26/s2 revisits patch geometry at LoRA rank 16,
using R24/s2 as its measured reference. The agent expects the patch term
to be neutral or harmful for processing robustness. Its revision enables
patch features and sets the patch-loss weight to 0.30, while refactoring
loss and readout code; the views, training-image operation, and LoRA plan
are retained. Table~\ref{tab:genimage-hypothesis} compares the prospective
bounds with the measured changes. The gain in $J$ falls within the
predicted bound, but the processing gains exceed the agent's expectations
and in-domain AUROC falls more than anticipated. The condition breakdown
therefore changes the interpretation of a modest objective gain.

\begin{table}[t]
\centering\small
\caption{\textbf{A prospective patch-geometry test in the GenImage search.}
Research-card bounds and measured changes for R26/s2 relative to R24/s2.
All changes are in score units.}
\label{tab:genimage-hypothesis}
\definecolor{AppLZero}{HTML}{53799C}
\definecolor{AppLOne}{HTML}{528673}
\definecolor{AppLTwo}{HTML}{B78746}
\definecolor{AppAccent}{HTML}{247E73}
\definecolor{AppMuted}{HTML}{57616B}
\definecolor{AppRule}{HTML}{C4CCD2}
\definecolor{AppHeader}{HTML}{E9EEF2}
\definecolor{AppStripe}{HTML}{F5F7F8}
\makeatletter
\let\AppSavedRuleColor\CT@arc@
\newcommand{\AppRestoreRuleColor}{\global\let\CT@arc@\AppSavedRuleColor}
\makeatother
\arrayrulecolor{AppRule}
\setlength{\arrayrulewidth}{0.35pt}
\setlength{\tabcolsep}{4pt}
\renewcommand{\arraystretch}{1.12}
\fontsize{9}{10.5}\selectfont
\newcommand{\AppKey}[1]{\cellcolor{AppAccent!12}\textbf{#1}}
\newcommand{\AppLabel}[1]{\shortstack[l]{#1}}
\newcommand{\AppBand}[2]{\multicolumn{#1}{@{}>{\columncolor{AppHeader}[0pt][0pt]}l@{}}{\strut\textbf{#2}}}

\begin{tabular}{@{}l|r|>{\columncolor{AppAccent!6}}r@{}}
\toprule
\rowcolor{AppHeader}
\textbf{Quantity} & \textbf{Predicted change} & \textbf{Measured change} \\
\midrule
$J$ & $<0.002$ & $+0.0018$ \\
Processing mean & $<0.003$ & $+0.0116$ \\
\texttt{d5} & $<0.005$ & $+0.0124$ \\
In-domain development AUROC & $\geq-0.002$ & $-0.0041$ \\
\bottomrule
\end{tabular}
\AppRestoreRuleColor
\end{table}

The next research card responds to this tradeoff by proposing a lower
patch-loss weight. The scored R28/s2 revision changes only
\texttt{PATCH\_W}, from 0.30 to 0.15, relative to R26/s2. In-domain AUROC
recovers from 0.9944 to 0.9975, while the processing mean falls from 0.7092
to 0.7004. The recorded question has shifted from whether patch geometry
helps to how much of its processing benefit can be retained while
recovering ranking quality.

\paragraph{A controlled resampling test supplies a reusable design.}
In the main run, R27/s1 widens the training-resampling interval from
$[0.85,1]$ to $[0.70,1]$. R28/s1 then reads that program and tests a further
extension to $[0.60,1]$, changing only \texttt{RESAMPLE\_MIN}.
Its card predicts $\texttt{d5}\geq0.858$ while preserving source ranking
(Table~\ref{tab:research-card-example}). The measured $\Delta J=0.0020$
and $\Delta\texttt{d5}=0.0032$ support this extension, with mean development
AUROC rising from 0.9938 to 0.9944. The archive stores the comparison
alongside its prediction.

\paragraph{Processing gains can have a ranking cost.}
R29--R34/s1 test JPEG probabilities from 0.50 to 0.02
(Table~\ref{tab:trace-lineage}). Every tested program raises
\texttt{d5} above R28/s1, but all have lower $J$ and mean development AUROC.
The sequence contains both controlled probability changes and exploratory
revisions. Together, the measurements motivate recovering the earlier
resampling recipe while seeking a different way to improve processing
performance.

\paragraph{Retrieval turns an earlier result into a later component.}
At R35/s1, the proposer reads both R28/s1 and the variance-floor program
R34/s2. The new program retains twenty executable members from R28/s1,
including its training-image operation and readout; it revises the
adaptation loss and geometry helper and adds a variance-floor attribute.
The three assignment expressions that compute the patch variance, floor,
and penalty match the donor. This exploratory combination reaches
$J=0.9644$, with higher \texttt{d5} and lower mean development AUROC than
R28/s1. The program reads and source matches show how designs from separate
experiments become components of the final detector.

\begin{table}[t]
\centering\small
\caption{\textbf{Measurements and sources in the final lineage.}
R denotes local round and s denotes stream. C marks a source-matched
comparison; E marks exploration. Sources identify the reference program,
or the two design donors for R35/s1. Dev.\ AUROC is the mean across
development benchmarks.}
\label{tab:trace-lineage}
\definecolor{AppLZero}{HTML}{53799C}
\definecolor{AppLOne}{HTML}{528673}
\definecolor{AppLTwo}{HTML}{B78746}
\definecolor{AppAccent}{HTML}{247E73}
\definecolor{AppMuted}{HTML}{57616B}
\definecolor{AppRule}{HTML}{C4CCD2}
\definecolor{AppHeader}{HTML}{E9EEF2}
\definecolor{AppStripe}{HTML}{F5F7F8}
\makeatletter
\let\AppSavedRuleColor\CT@arc@
\newcommand{\AppRestoreRuleColor}{\global\let\CT@arc@\AppSavedRuleColor}
\makeatother
\arrayrulecolor{AppRule}
\setlength{\arrayrulewidth}{0.35pt}
\setlength{\tabcolsep}{4pt}
\renewcommand{\arraystretch}{1.12}
\fontsize{9}{10.5}\selectfont
\newcommand{\AppKey}[1]{\cellcolor{AppAccent!12}\textbf{#1}}
\newcommand{\AppLabel}[1]{\shortstack[l]{#1}}
\newcommand{\AppBand}[2]{\multicolumn{#1}{@{}>{\columncolor{AppHeader}[0pt][0pt]}l@{}}{\strut\textbf{#2}}}

\fontsize{8}{9.5}\selectfont
\setlength{\tabcolsep}{2pt}
\begin{tabular}{@{}>{\raggedright\arraybackslash}p{.12\linewidth}|>{\raggedright\arraybackslash}p{.29\linewidth}|>{\raggedright\arraybackslash}p{.17\linewidth}c|rrr@{}}
\toprule
\rowcolor{AppHeader}
\textbf{Program} & \textbf{Design} & \textbf{Source(s)} & \textbf{Type} & \textbf{$J$} & \textbf{\texttt{d5}} & \textbf{Dev.\ AUROC} \\
\midrule
R26/s1 & Pair-loss weight 0.25 & R25/s1 & C & 0.9607 & 0.8492 & 0.9936 \\
R27/s1 & Resampling floor 0.70 & R26/s1 & E & 0.9621 & 0.8572 & 0.9938 \\
R28/s1 & Resampling floor 0.60 & R27/s1 & C & 0.9641 & 0.8604 & 0.9944 \\
R29/s1 & JPEG probability 0.50 & R28/s1 & E & 0.9581 & 0.8750 & 0.9911 \\
R30/s1 & JPEG probability 0.30 & R29/s1 & E & 0.9587 & 0.8755 & 0.9917 \\
R31/s1 & JPEG probability 0.15 & R30/s1 & C & 0.9608 & 0.8707 & 0.9924 \\
R32/s1 & JPEG probability 0.10 & R31/s1 & E & 0.9613 & 0.8753 & 0.9929 \\
R33/s1 & JPEG probability 0.05 & R32/s1 & C & 0.9615 & 0.8763 & 0.9933 \\
R34/s1 & JPEG probability 0.02 & R33/s1 & C & 0.9610 & 0.8742 & 0.9932 \\
\midrule
R34/s2 & Variance-floor donor & R33/s2 & E & 0.9614 & 0.8489 & 0.9936 \\
\AppKey{R35/s1} & Resampling recipe + variance floor & R28/s1, R34/s2 & E & 0.9644 & 0.8653 & 0.9934 \\
\bottomrule
\end{tabular}
\AppRestoreRuleColor
\end{table}

\subsection{Discovered Detector Recipes}
\label{app:discovered-recipe}

\paragraph{Training and inference.}
The selected main-run program, R35/s1 (\texttt{cand\_i3035\_s1\_0}), uses
attention LoRA with rank eight, alpha 16, zero dropout, two epochs, learning
rate $10^{-4}$, batch size 32, and 20,000 training images. For images whose
short side is at least 256 pixels, its training operation applies bilinear
downscaling and restoration with probability 0.70, drawing the scale
uniformly from $[0.60,1]$. Both labels receive the same operation.
At inference, the program normalizes the raw, half-scale, and resize224
feature vectors individually, averages them, and normalizes the result.
A linear logistic readout uses inverse regularization strength one and
a maximum of 30 fitting iterations. The archived adapter and training-side
readout and threshold fitting follow Appendix~\ref{app:checkpoint-selection}.

\paragraph{Adaptation objective.}
The loss combines BCE with constraints on patch variation, class-mean
directions, and distances between images. Let
$P\in\mathbb R^{B\times N\times C}$ contain patch features for $B$ images,
$N$ patches, and $C$ feature channels. The implemented objective is
\begin{align}
\mathcal L &= \mathcal L_{\rm BCE}
 +0.5(\mathcal L_{\rm var}+\mathcal L_{\rm cos})+0.25\mathcal L_{\rm pair},
\label{eq:discovered-loss}\\
\mathcal L_{\rm var} &= \frac1{BC}\sum_{b,c}
 [0.5-\operatorname{Var}_{n}(P_{bnc})]_+,\\
\mathcal L_{\rm cos} &= \frac1N\sum_n
 [1-\cos(\mu_{{\rm fake},n},\mu_{{\rm real},n})].
\end{align}
Here $[a]_+=\max(a,0)$, variance uses the population normalization, and
$\mu_{{\rm fake},n}$ and $\mu_{{\rm real},n}$ are class means at patch
position $n$, with class counts clamped to at least one. The variance term
penalizes within-image patch variance below 0.5 on the unnormalized
features. Minimizing the cosine term aligns the two class-mean directions
at each patch position.

The pairwise term acts on normalized mean patch features
$z_b=\operatorname{norm}(N^{-1}\sum_nP_{bn})$:
\begin{equation}
\mathcal L_{\rm pair}=\frac1{|S|}\sum_{(i,j)\in S}
 \left(\mathbf{1}_{y_i=y_j}\|z_i-z_j\|^2+
 \mathbf{1}_{y_i\ne y_j}[2-\|z_i-z_j\|^2]_+\right).
\end{equation}
It contracts same-class image pairs and imposes a squared-distance margin
of two on different-class pairs. The set $S$ contains all unordered pairs
when there are at most 64, otherwise a subset of 64 drawn with seed 12345.
The auxiliary terms return zero for absent patch features or a singleton
batch.

\paragraph{Strategies across configurations.}
\label{app:configuration-recipes}

Multiview features recur in all seven selected programs, with different
fusion and adaptation designs (Table~\ref{tab:configuration-recipes}).
DINOv2-L uses an MLP, DINOv3-L averages standardized per-view linear scores,
and the main DINOv3-H program averages normalized feature vectors.
The table records the resulting designs; Appendix~\ref{app:model-trajectories}
describes how their experiments lead to them.

\begin{table}[p]
\centering\small
\caption{\textbf{Programs discovered under different configurations.}
Each row describes the highest-objective program reported for that run.
Qwen denotes Qwen3.8-27B. Training operations apply equally to both labels;
all readouts use fixed training-fitted parameters at evaluation.}
\label{tab:configuration-recipes}
\definecolor{AppLZero}{HTML}{53799C}
\definecolor{AppLOne}{HTML}{528673}
\definecolor{AppLTwo}{HTML}{B78746}
\definecolor{AppAccent}{HTML}{247E73}
\definecolor{AppMuted}{HTML}{57616B}
\definecolor{AppRule}{HTML}{C4CCD2}
\definecolor{AppHeader}{HTML}{E9EEF2}
\definecolor{AppStripe}{HTML}{F5F7F8}
\makeatletter
\let\AppSavedRuleColor\CT@arc@
\newcommand{\AppRestoreRuleColor}{\global\let\CT@arc@\AppSavedRuleColor}
\makeatother
\arrayrulecolor{AppRule}
\setlength{\arrayrulewidth}{0.35pt}
\setlength{\tabcolsep}{4pt}
\renewcommand{\arraystretch}{1.12}
\fontsize{9}{10.5}\selectfont
\newcommand{\AppKey}[1]{\cellcolor{AppAccent!12}\textbf{#1}}
\newcommand{\AppLabel}[1]{\shortstack[l]{#1}}
\newcommand{\AppBand}[2]{\multicolumn{#1}{@{}>{\columncolor{AppHeader}[0pt][0pt]}l@{}}{\strut\textbf{#2}}}

\setlength{\tabcolsep}{3pt}
\begin{tabular}{@{}>{\raggedright\arraybackslash\bfseries}p{.19\linewidth}|>{\raggedright\arraybackslash}p{.28\linewidth}|>{\raggedright\arraybackslash}p{.48\linewidth}@{}}
\toprule
\rowcolor{AppHeader}
\textbf{Configuration} & \textbf{Views and final readout} & \textbf{Adaptation and training design} \\
\midrule
DINOv3-H / Qwen &
Raw, half-scale, resize224. Normalize each view, average, normalize again;
linear head. &
Rank-8 attention LoRA, two epochs. Resample with probability 0.70,
scale $[0.60,1]$. BCE plus patch-variance floor, cosine-distance,
and pairwise terms. \\
\addlinespace
\rowcolor{AppStripe}
DINOv3-L / Qwen &
Raw, half-scale. Separate linear heads; standardize scores using training
statistics, then average. &
Rank-8 attention LoRA, two epochs. A 50\% clean-image branch;
otherwise JPEG and resampling. BCE plus cosine class margin,
feature/score consistency, and patch-to-class margin. \\
\addlinespace
DINOv2-L / Qwen &
Raw, half-scale, median residual. Concatenate normalized views;
256-unit MLP trained for 30 epochs. &
Rank-32 attention LoRA, two epochs. Apply a mild JPEG/resampling chain
to 15\% of images. BCE plus pooled cosine-margin and relative
patch-norm variance penalties. \\
\addlinespace
\rowcolor{AppStripe}
CLIP-L / Qwen &
Raw, high-pass, nearest-neighbor resampling residual. Concatenate views,
then normalize; linear head. &
Rank-8 attention LoRA, two epochs. JPEG with probability 0.60
and resampling with probability 0.35. BCE plus within-class
angular compactness on pooled features. \\
\addlinespace
ResNet-50 / Qwen &
Raw, half-scale. Concatenate normalized views; linear head. &
Full backbone fine-tuning, one epoch. JPEG with probability 0.35,
quality $[20,95]$. Standard BCE adaptation. \\
\midrule
\rowcolor{AppStripe}
DINOv3-H / DeepSeek &
Raw, half-scale, log-DCT. Concatenate normalized views; linear head. &
Rank-16 query/value LoRA, three epochs. Random-order JPEG/resampling/blur
chain with 20\% clean images. BCE plus within-class radius-band
and between-class centroid-margin penalties. \\
\addlinespace
DINOv3-H / Terra &
Raw, half-scale. Normalize and fuse; concatenate a fixed 256-dimensional
random projection with a class-centroid margin; linear head. &
Rank-8 query/value LoRA, two epochs. Identity training-image operation.
BCE plus inclusive class compactness, centroid separation,
and softly weighted patch-to-image agreement. \\
\bottomrule
\end{tabular}
\AppRestoreRuleColor
\end{table}

The auxiliary objectives constrain different representations. DINOv3-L
uses a patch-to-class softplus margin and fixed-direction consistency;
DINOv2-L penalizes relative patch-norm variance with weight 0.1, and
CLIP-L weights pooled angular compactness by 0.1. On DINOv3-H, DeepSeek
constrains the within-class radius to $[0.35,0.85]$ and the centroid distance
to a margin of 1.0, with total geometry weight 0.1. Terra weights inclusive
compactness and centroid separation by 0.1 each, and patch-to-image
agreement by 0.15; its detached patch weights use temperature 0.25.
These recipes specify representation-dependent choices for fusion and
regularization within the common program interfaces.

\section{Limitations}
\label{app:limitations}

\paragraph{Evaluation scope.}
The evaluation covers public image benchmarks and prescribed processing
conditions. Repeated use of fixed development feedback can favor designs
adapted to that suite; L2 measures transfer beyond it. Later generator
releases and evolving processing distributions would extend this assessment,
with an independent evaluation stream maintained as the feedback suite changes.

\paragraph{Search variability and attribution.}
The main configuration is repeated with three seeds
(Appendix~\ref{app:repeated-searches}); each other configuration is
represented by one search trajectory. Repeated runs of the framework controls
would quantify their variability from proposals, training, and asynchronous
execution. Framework controls compare experimental protocols,
some of which change several constraints together
(Appendix~\ref{app:framework-ablations}). More targeted controls would
separate the contributions of hypothesis registration, edit restrictions,
and question continuation.

\paragraph{Search space and cost.}
The search explores designs expressible through the program interfaces,
available pretrained representations, and candidate budgets. Training and
evaluation require substantial computation
(Appendix~\ref{app:search-budget}). Adaptive allocation between inexpensive
screening and full evaluation could support longer training and broader
architectural changes within a fixed budget. Evaluating that allocation
would require accounting for both proposal generation and candidate execution.

\clearpage
\section{Per-Generator and Source-Subset Results}
\label{app:per-generator}

\paragraph{Reading the subset tables.}
Each subset's bACC averages fake recall and real recall on its paired or
shared real pool. ForenEvolve uses the threshold in
Appendix~\ref{app:checkpoint-selection}; the supplied baseline exports
use $P(\mathrm{fake})>0.5$. AIDE uses SD14 and DRCT uses
DRCT2M-UnivFD-SDv1. The tables preserve the exports' evaluation support
and real-pool conventions, so their baseline aggregates can differ from
Table~\ref{tab:main-results}. Summary rows give unweighted source means
and population standard deviations, describing variation across sources.
Main-table pooled bACC weights images within each class. AIGI-Now summaries
first average pixel and semantic results within each generator; DRCT-2M
summaries use the thirteen generators evaluated by ForenEvolve.

The $n_{\mathrm r}$ and $n_{\mathrm f}$ columns count ForenEvolve's evaluated
images; shared real pools count once in benchmark totals. Superscript $*$
marks exclusion of unusable predictions, $\dagger$ denotes a table-specific
pooling or coverage exception, and -- denotes an unavailable result.
Captions specify support differences, including Community Forensics' shared
real pool and UniGenDet's differing subsets. Scores retain source precision;
summaries use unrounded values where available.

\begingroup
\definecolor{AppLZero}{HTML}{53799C}
\definecolor{AppLOne}{HTML}{528673}
\definecolor{AppLTwo}{HTML}{B78746}
\definecolor{AppAccent}{HTML}{247E73}
\definecolor{AppMuted}{HTML}{57616B}
\definecolor{AppRule}{HTML}{C4CCD2}
\definecolor{AppHeader}{HTML}{E9EEF2}
\definecolor{AppStripe}{HTML}{F5F7F8}
\makeatletter
\let\AppSavedRuleColor\CT@arc@
\newcommand{\AppRestoreRuleColor}{\global\let\CT@arc@\AppSavedRuleColor}
\makeatother
\arrayrulecolor{AppRule}
\setlength{\arrayrulewidth}{0.35pt}
\setlength{\tabcolsep}{4pt}
\renewcommand{\arraystretch}{1.12}
\fontsize{9}{10.5}\selectfont
\newcommand{\AppKey}[1]{\cellcolor{AppAccent!12}\textbf{#1}}
\newcommand{\AppLabel}[1]{\shortstack[l]{#1}}
\newcommand{\AppBand}[2]{\multicolumn{#1}{@{}>{\columncolor{AppHeader}[0pt][0pt]}l@{}}{\strut\textbf{#2}}}

\fontsize{7}{8.5}\selectfont
\setlength{\tabcolsep}{1pt}
\renewcommand{\arraystretch}{1.05}
\setlength{\LTcapwidth}{\linewidth}
\setlength{\LTpre}{6pt}
\setlength{\LTpost}{12pt}
\clearpage
\begin{longtable}{@{}>{\raggedright\arraybackslash}p{70pt}|*{9}{r}|*{2}{r}|>{\color{AppMuted}}r>{\color{AppMuted}}r|>{\columncolor{AppAccent!10}}r@{}}
\caption{\textbf{AIGI-Now (L0).} Per-generator/source-subset bACC (\%). $n_{\mathrm r},n_{\mathrm f}$ count ForenEvolve's evaluated real and fake images. Pixel and semantic views remain separate; summary statistics first average the two views for each of nine generators. $*$ marks excluded unusable predictions; -- denotes unavailable results.}\label{tab:pergen-aigi-now}\\
\toprule
\multirow{2}{*}{\shortstack[l]{\textbf{Generator /}\\\textbf{source subset}}}
& \multicolumn{9}{>{\columncolor{AppLZero!15}}c|}{\textbf{Dedicated image detectors}}
& \multicolumn{2}{>{\columncolor{black!7}}c|}{\shortstack{\textbf{Vision-language}\\\textbf{detectors}}}
& \multicolumn{3}{>{\columncolor{AppAccent!15}}c@{}}{\textbf{ForenEvolve}} \\
\cmidrule(lr){2-10}\cmidrule(lr){11-12}\cmidrule(l){13-15}
& NPR & \shortstack{Univ\\FD} & \shortstack{Fat\\Former} & \shortstack{AIDE\\SD14} & DRCT & DDA & GAPL & \shortstack{DGS\\Net} & \shortstack{BC\\Net} & \shortstack{OmniVL\\Guard\\2B} & \shortstack{Fake\\VLM} & $n_{\mathrm r}$ & $n_{\mathrm f}$ & bACC \\
\midrule
\endfirsthead
\caption[]{\textbf{AIGI-Now (continued).} Per-generator/source-subset bACC (\%).}\\
\toprule
\multirow{2}{*}{\shortstack[l]{\textbf{Generator /}\\\textbf{source subset}}}
& \multicolumn{9}{>{\columncolor{AppLZero!15}}c|}{\textbf{Dedicated image detectors}}
& \multicolumn{2}{>{\columncolor{black!7}}c|}{\shortstack{\textbf{Vision-language}\\\textbf{detectors}}}
& \multicolumn{3}{>{\columncolor{AppAccent!15}}c@{}}{\textbf{ForenEvolve}} \\
\cmidrule(lr){2-10}\cmidrule(lr){11-12}\cmidrule(l){13-15}
& NPR & \shortstack{Univ\\FD} & \shortstack{Fat\\Former} & \shortstack{AIDE\\SD14} & DRCT & DDA & GAPL & \shortstack{DGS\\Net} & \shortstack{BC\\Net} & \shortstack{OmniVL\\Guard\\2B} & \shortstack{Fake\\VLM} & $n_{\mathrm r}$ & $n_{\mathrm f}$ & bACC \\
\midrule
\endhead
\midrule
\multicolumn{15}{r}{\textit{Continued on the next page.}} \\
\endfoot
\bottomrule
\endlastfoot
Nano/pixel & 78.75 & 50.95 & 55.75 & 96.30 & 68.90 & 81.55 & 84.05 & 99.75 & 64.50 & 98.95 & 99.30 & 1,000 & 1,000 & \cellcolor{AppAccent!10}98.65 \\
Nano/semantic & 45.65 & 51.35 & 49.95 & 57.40 & 63.40 & 56.20 & 65.50 & 49.65 & 70.80 & 97.60 & 97.85 & 1,000 & 1,000 & \cellcolor{AppAccent!10}97.05 \\
\rowcolor{AppStripe}flux-\allowbreak dev/pixel & 80.90 & 50.15 & 52.80 & 89.20 & 86.55 & 91.55 & 95.85 & 96.70 & 82.95 & 97.65 & 98.60\textsuperscript{$*$} & 1,000 & 1,000 & \cellcolor{AppAccent!10}99.00 \\
\rowcolor{AppStripe}flux-\allowbreak dev/semantic & 45.45 & 49.25 & 50.00 & 61.25 & 62.65 & 51.15 & 67.15 & 49.35 & 76.55 & 96.45 & 92.94\textsuperscript{$*$} & 1,000 & 1,000 & \cellcolor{AppAccent!10}98.50 \\
flux-\allowbreak kera/pixel & 48.65 & 51.30 & 50.30 & 51.95 & 82.30 & 59.35 & 79.35 & 50.15 & 66.15 & 94.50 & 89.30 & 1,000 & 1,000 & \cellcolor{AppAccent!10}96.65 \\
flux-\allowbreak kera/semantic & 45.25 & 51.10 & 50.00 & 59.80 & 63.35 & 50.00 & 61.05 & 49.50 & 58.25 & 93.60 & 83.95 & 1,000 & 1,000 & \cellcolor{AppAccent!10}89.25 \\
\rowcolor{AppStripe}flux-\allowbreak kontext/pixel & 80.35 & 57.50 & 64.50 & 88.85 & 86.95 & 82.70 & 92.30 & 98.55 & 68.25 & 75.65 & 82.83\textsuperscript{$*$} & 1,000 & 1,000 & \cellcolor{AppAccent!10}91.15 \\
\rowcolor{AppStripe}flux-\allowbreak kontext/semantic & 46.65 & 55.20 & 49.95 & 63.55 & 60.85 & 52.85 & 64.15 & 49.90 & 63.95 & 85.60 & 71.00 & 1,000 & 1,000 & \cellcolor{AppAccent!10}82.70 \\
\end{longtable}

\begin{longtable}{@{}>{\raggedright\arraybackslash}p{70pt}|*{9}{r}|*{3}{r}|>{\color{AppMuted}}r>{\color{AppMuted}}r|>{\columncolor{AppAccent!10}}r@{}}
\caption{\textbf{Chameleon (L0).} Per-generator/source-subset bACC (\%). $n_{\mathrm r},n_{\mathrm f}$ count ForenEvolve's evaluated real and fake images. The export provides one mixed subset rather than individual generator identities. $*$ marks excluded unusable predictions; -- denotes unavailable results.}\label{tab:pergen-chameleon}\\
\toprule
\multirow{2}{*}{\shortstack[l]{\textbf{Generator /}\\\textbf{source subset}}}
& \multicolumn{9}{>{\columncolor{AppLZero!15}}c|}{\textbf{Dedicated image detectors}}
& \multicolumn{3}{>{\columncolor{black!7}}c|}{\shortstack{\textbf{Vision-language}\\\textbf{detectors}}}
& \multicolumn{3}{>{\columncolor{AppAccent!15}}c@{}}{\textbf{ForenEvolve}} \\
\cmidrule(lr){2-10}\cmidrule(lr){11-13}\cmidrule(l){14-16}
& NPR & \shortstack{Univ\\FD} & \shortstack{Fat\\Former} & \shortstack{AIDE\\SD14} & DRCT & DDA & GAPL & \shortstack{DGS\\Net} & \shortstack{BC\\Net} & \shortstack{OmniVL\\Guard\\2B} & \shortstack{UniGen\\Det} & \shortstack{Fake\\VLM} & $n_{\mathrm r}$ & $n_{\mathrm f}$ & bACC \\
\midrule
\endfirsthead
\caption[]{\textbf{Chameleon (continued).} Per-generator/source-subset bACC (\%).}\\
\toprule
\multirow{2}{*}{\shortstack[l]{\textbf{Generator /}\\\textbf{source subset}}}
& \multicolumn{9}{>{\columncolor{AppLZero!15}}c|}{\textbf{Dedicated image detectors}}
& \multicolumn{3}{>{\columncolor{black!7}}c|}{\shortstack{\textbf{Vision-language}\\\textbf{detectors}}}
& \multicolumn{3}{>{\columncolor{AppAccent!15}}c@{}}{\textbf{ForenEvolve}} \\
\cmidrule(lr){2-10}\cmidrule(lr){11-13}\cmidrule(l){14-16}
& NPR & \shortstack{Univ\\FD} & \shortstack{Fat\\Former} & \shortstack{AIDE\\SD14} & DRCT & DDA & GAPL & \shortstack{DGS\\Net} & \shortstack{BC\\Net} & \shortstack{OmniVL\\Guard\\2B} & \shortstack{UniGen\\Det} & \shortstack{Fake\\VLM} & $n_{\mathrm r}$ & $n_{\mathrm f}$ & bACC \\
\midrule
\endhead
\midrule
\multicolumn{16}{r}{\textit{Continued on the next page.}} \\
\endfoot
\bottomrule
\endlastfoot
mixed & 53.36 & 50.71 & 51.11 & 59.56 & 60.90 & 82.41 & 74.42 & 52.70 & 80.47 & 83.60 & 60.62 & 70.30\textsuperscript{$*$} & 14,863 & 11,170 & \cellcolor{AppAccent!10}94.87 \\
\midrule
\rowcolor{AppHeader}\textbf{Mean (1 groups)} & 53.36 & 50.71 & 51.11 & 59.56 & 60.90 & 82.41 & 74.42 & 52.70 & 80.47 & 83.60 & 60.62 & 70.30 & -- & -- & 94.87 \\
\rowcolor{AppStripe}\textbf{Population std.} & 0.00 & 0.00 & 0.00 & 0.00 & 0.00 & 0.00 & 0.00 & 0.00 & 0.00 & 0.00 & 0.00 & 0.00 & -- & -- & 0.00 \\
\end{longtable}

\begin{longtable}{@{}>{\raggedright\arraybackslash}p{70pt}|*{9}{r}|*{3}{r}|>{\color{AppMuted}}r>{\color{AppMuted}}r|>{\columncolor{AppAccent!10}}r@{}}
\caption{\textbf{SynthWildX (L0).} Per-generator/source-subset bACC (\%). $n_{\mathrm r},n_{\mathrm f}$ count ForenEvolve's evaluated real and fake images. ForenEvolve and the three vision-language exports use 428 shared real images; the reference manifest lists 429. $*$ marks excluded unusable predictions; -- denotes unavailable results.}\label{tab:pergen-synthwildx}\\
\toprule
\multirow{2}{*}{\shortstack[l]{\textbf{Generator /}\\\textbf{source subset}}}
& \multicolumn{9}{>{\columncolor{AppLZero!15}}c|}{\textbf{Dedicated image detectors}}
& \multicolumn{3}{>{\columncolor{black!7}}c|}{\shortstack{\textbf{Vision-language}\\\textbf{detectors}}}
& \multicolumn{3}{>{\columncolor{AppAccent!15}}c@{}}{\textbf{ForenEvolve}} \\
\cmidrule(lr){2-10}\cmidrule(lr){11-13}\cmidrule(l){14-16}
& NPR & \shortstack{Univ\\FD} & \shortstack{Fat\\Former} & \shortstack{AIDE\\SD14} & DRCT & DDA & GAPL & \shortstack{DGS\\Net} & \shortstack{BC\\Net} & \shortstack{OmniVL\\Guard\\2B} & \shortstack{UniGen\\Det} & \shortstack{Fake\\VLM} & $n_{\mathrm r}$ & $n_{\mathrm f}$ & bACC \\
\midrule
\endfirsthead
\caption[]{\textbf{SynthWildX (continued).} Per-generator/source-subset bACC (\%).}\\
\toprule
\multirow{2}{*}{\shortstack[l]{\textbf{Generator /}\\\textbf{source subset}}}
& \multicolumn{9}{>{\columncolor{AppLZero!15}}c|}{\textbf{Dedicated image detectors}}
& \multicolumn{3}{>{\columncolor{black!7}}c|}{\shortstack{\textbf{Vision-language}\\\textbf{detectors}}}
& \multicolumn{3}{>{\columncolor{AppAccent!15}}c@{}}{\textbf{ForenEvolve}} \\
\cmidrule(lr){2-10}\cmidrule(lr){11-13}\cmidrule(l){14-16}
& NPR & \shortstack{Univ\\FD} & \shortstack{Fat\\Former} & \shortstack{AIDE\\SD14} & DRCT & DDA & GAPL & \shortstack{DGS\\Net} & \shortstack{BC\\Net} & \shortstack{OmniVL\\Guard\\2B} & \shortstack{UniGen\\Det} & \shortstack{Fake\\VLM} & $n_{\mathrm r}$ & $n_{\mathrm f}$ & bACC \\
\midrule
\endhead
\midrule
\multicolumn{16}{r}{\textit{Continued on the next page.}} \\
\endfoot
\bottomrule
\endlastfoot
dalle3 & 40.86 & 45.51 & 48.12 & 67.86 & 62.34 & 92.35 & 87.14 & 49.07 & 95.05 & 84.59 & 66.82 & 70.48 & 428 & 438 & \cellcolor{AppAccent!10}95.33 \\
\rowcolor{AppStripe}firefly & 60.77 & 64.72 & 61.55 & 52.10 & 58.91 & 87.28 & 87.45 & 51.89 & 88.59 & 75.10 & 66.19 & 70.62 & 428 & 478 & \cellcolor{AppAccent!10}92.61 \\
midjourney\_\allowbreak v5 & 42.35 & 45.74 & 50.52 & 52.91 & 59.83 & 93.03 & 84.63 & 49.18 & 95.05 & 79.45 & 66.59 & 69.68 & 428 & 438 & \cellcolor{AppAccent!10}95.33 \\
\midrule
\rowcolor{AppHeader}\textbf{Mean (3 groups)} & 47.99 & 51.99 & 53.40 & 57.62 & 60.36 & 90.89 & 86.41 & 50.05 & 92.90 & 79.71 & 66.53 & 70.26 & -- & -- & 94.42 \\
\rowcolor{AppStripe}\textbf{Population std.} & 9.05 & 9.00 & 5.85 & 7.25 & 1.45 & 2.57 & 1.26 & 1.30 & 3.05 & 3.88 & 0.26 & 0.41 & -- & -- & 1.28 \\
\end{longtable}

\clearpage
\begin{longtable}{@{}>{\raggedright\arraybackslash}p{70pt}|*{9}{r}|*{3}{r}|>{\color{AppMuted}}r>{\color{AppMuted}}r|>{\columncolor{AppAccent!10}}r@{}}
\caption{\textbf{AIGIBench (L0).} Per-generator/source-subset bACC (\%). $n_{\mathrm r},n_{\mathrm f}$ count ForenEvolve's evaluated real and fake images. Each generator uses its paired real split, including UniGenDet; this differs from its pooled-real macro convention in the main table. $*$ marks excluded unusable predictions; -- denotes unavailable results.}\label{tab:pergen-aigibench}\\
\toprule
\multirow{2}{*}{\shortstack[l]{\textbf{Generator /}\\\textbf{source subset}}}
& \multicolumn{9}{>{\columncolor{AppLZero!15}}c|}{\textbf{Dedicated image detectors}}
& \multicolumn{3}{>{\columncolor{black!7}}c|}{\shortstack{\textbf{Vision-language}\\\textbf{detectors}}}
& \multicolumn{3}{>{\columncolor{AppAccent!15}}c@{}}{\textbf{ForenEvolve}} \\
\cmidrule(lr){2-10}\cmidrule(lr){11-13}\cmidrule(l){14-16}
& NPR & \shortstack{Univ\\FD} & \shortstack{Fat\\Former} & \shortstack{AIDE\\SD14} & DRCT & DDA & GAPL & \shortstack{DGS\\Net} & \shortstack{BC\\Net} & \shortstack{OmniVL\\Guard\\2B} & \shortstack{UniGen\\Det} & \shortstack{Fake\\VLM} & $n_{\mathrm r}$ & $n_{\mathrm f}$ & bACC \\
\midrule
\endfirsthead
\caption[]{\textbf{AIGIBench (continued).} Per-generator/source-subset bACC (\%).}\\
\toprule
\multirow{2}{*}{\shortstack[l]{\textbf{Generator /}\\\textbf{source subset}}}
& \multicolumn{9}{>{\columncolor{AppLZero!15}}c|}{\textbf{Dedicated image detectors}}
& \multicolumn{3}{>{\columncolor{black!7}}c|}{\shortstack{\textbf{Vision-language}\\\textbf{detectors}}}
& \multicolumn{3}{>{\columncolor{AppAccent!15}}c@{}}{\textbf{ForenEvolve}} \\
\cmidrule(lr){2-10}\cmidrule(lr){11-13}\cmidrule(l){14-16}
& NPR & \shortstack{Univ\\FD} & \shortstack{Fat\\Former} & \shortstack{AIDE\\SD14} & DRCT & DDA & GAPL & \shortstack{DGS\\Net} & \shortstack{BC\\Net} & \shortstack{OmniVL\\Guard\\2B} & \shortstack{UniGen\\Det} & \shortstack{Fake\\VLM} & $n_{\mathrm r}$ & $n_{\mathrm f}$ & bACC \\
\midrule
\endhead
\midrule
\multicolumn{16}{r}{\textit{Continued on the next page.}} \\
\endfoot
\bottomrule
\endlastfoot
BLIP & 90.18 & 58.44 & 81.39 & 96.60 & 65.42 & 97.89 & 96.93 & 98.51 & 96.49 & 71.02 & 73.82 & 83.37\textsuperscript{$*$} & 4,500 & 4,500 & \cellcolor{AppAccent!10}94.74 \\
\rowcolor{AppStripe}BlendFace & 23.76 & 50.60 & 44.19 & 50.49 & 78.88 & 78.62 & 59.42 & 68.31 & 63.97 & 64.40 & 36.14 & 61.83\textsuperscript{$*$} & 4,500 & 4,500 & \cellcolor{AppAccent!10}58.02 \\
CommunityAI & 55.70 & 51.14 & 52.02 & 61.75 & 67.65 & 84.62 & 76.59 & 54.62 & 82.53 & 81.75 & 56.42 & 65.49\textsuperscript{$*$} & 6,000 & 6,000 & \cellcolor{AppAccent!10}96.78 \\
\rowcolor{AppStripe}DALLE-\allowbreak 3 & 66.91 & 53.36 & 50.84 & 71.34 & 74.94 & 94.89 & 91.93 & 42.00 & 94.49 & 67.74 & 67.88 & 82.50\textsuperscript{$*$} & 4,002 & 4,000 & \cellcolor{AppAccent!10}94.65 \\
E4S & 24.73 & 74.37 & 68.44 & 53.06 & 80.21 & 84.66 & 78.64 & 56.64 & 83.79 & 67.36 & 52.26 & 73.37\textsuperscript{$*$} & 4,500 & 4,500 & \cellcolor{AppAccent!10}67.53 \\
\rowcolor{AppStripe}FLUX1-\allowbreak dev & 79.87 & 48.33 & 47.37 & 79.01 & 52.61 & 92.99 & 94.81 & 88.61 & 90.32 & 67.28 & 67.78 & 82.68\textsuperscript{$*$} & 4,500 & 4,500 & \cellcolor{AppAccent!10}94.20 \\
FaceSwap & 35.85 & 73.80 & 76.56 & 60.55 & 75.20 & 72.92 & 69.46 & 76.19 & 71.25 & 70.21 & 69.21 & 82.26 & 4,500 & 4,400 & \cellcolor{AppAccent!10}57.76 \\
\rowcolor{AppStripe}GLIDE & 80.17 & 59.89 & 83.49 & 83.29 & 70.94 & 84.70 & 97.19 & 92.17 & 96.13 & 70.30 & 71.66 & 83.27 & 4,500 & 4,500 & \cellcolor{AppAccent!10}93.19 \\
\end{longtable}

\begin{longtable}{@{}>{\raggedright\arraybackslash}p{70pt}|*{9}{r}|*{3}{r}|>{\color{AppMuted}}r>{\color{AppMuted}}r|>{\columncolor{AppAccent!10}}r@{}}
\caption{\textbf{GenImage (L1).} Per-generator/source-subset bACC (\%). $n_{\mathrm r},n_{\mathrm f}$ count ForenEvolve's evaluated real and fake images. $\dagger$: UniGenDet uses 5,750 real images per generator (7,750 for SD v1.5); the reference splits contain 6,000 (8,000). $*$ marks excluded unusable predictions; -- denotes unavailable results.}\label{tab:pergen-genimage}\\
\toprule
\multirow{2}{*}{\shortstack[l]{\textbf{Generator /}\\\textbf{source subset}}}
& \multicolumn{9}{>{\columncolor{AppLOne!15}}c|}{\textbf{Dedicated image detectors}}
& \multicolumn{3}{>{\columncolor{black!7}}c|}{\shortstack{\textbf{Vision-language}\\\textbf{detectors}}}
& \multicolumn{3}{>{\columncolor{AppAccent!15}}c@{}}{\textbf{ForenEvolve}} \\
\cmidrule(lr){2-10}\cmidrule(lr){11-13}\cmidrule(l){14-16}
& NPR & \shortstack{Univ\\FD} & \shortstack{Fat\\Former} & \shortstack{AIDE\\SD14} & DRCT & DDA & GAPL & \shortstack{DGS\\Net} & \shortstack{BC\\Net} & \shortstack{OmniVL\\Guard\\2B} & \shortstack{UniGen\\Det} & \shortstack{Fake\\VLM} & $n_{\mathrm r}$ & $n_{\mathrm f}$ & bACC \\
\midrule
\endfirsthead
\caption[]{\textbf{GenImage (continued).} Per-generator/source-subset bACC (\%).}\\
\toprule
\multirow{2}{*}{\shortstack[l]{\textbf{Generator /}\\\textbf{source subset}}}
& \multicolumn{9}{>{\columncolor{AppLOne!15}}c|}{\textbf{Dedicated image detectors}}
& \multicolumn{3}{>{\columncolor{black!7}}c|}{\shortstack{\textbf{Vision-language}\\\textbf{detectors}}}
& \multicolumn{3}{>{\columncolor{AppAccent!15}}c@{}}{\textbf{ForenEvolve}} \\
\cmidrule(lr){2-10}\cmidrule(lr){11-13}\cmidrule(l){14-16}
& NPR & \shortstack{Univ\\FD} & \shortstack{Fat\\Former} & \shortstack{AIDE\\SD14} & DRCT & DDA & GAPL & \shortstack{DGS\\Net} & \shortstack{BC\\Net} & \shortstack{OmniVL\\Guard\\2B} & \shortstack{UniGen\\Det} & \shortstack{Fake\\VLM} & $n_{\mathrm r}$ & $n_{\mathrm f}$ & bACC \\
\midrule
\endhead
\midrule
\multicolumn{16}{r}{\textit{Continued on the next page.}} \\
\endfoot
\bottomrule
\endlastfoot
ADM & 34.12 & 62.52 & 78.44 & 78.48 & 75.84 & 89.55 & 95.03 & 97.37 & 91.22 & 96.23 & 96.41\textsuperscript{$\dagger$} & 99.68\textsuperscript{$*$} & 6,000 & 6,000 & \cellcolor{AppAccent!10}86.04 \\
\rowcolor{AppStripe}BigGAN & 76.78 & 84.38 & 96.79 & 66.85 & 88.21 & 86.52 & 97.82 & 95.74 & 99.81 & 91.00 & 96.68\textsuperscript{$\dagger$} & 99.72\textsuperscript{$*$} & 6,000 & 6,000 & \cellcolor{AppAccent!10}98.92 \\
Midjourney & 49.96 & 55.10 & 56.09 & 81.39 & 86.48 & 95.60 & 90.03 & 93.77 & 85.11 & 87.09 & 96.36\textsuperscript{$\dagger$} & 98.07\textsuperscript{$*$} & 6,000 & 6,000 & \cellcolor{AppAccent!10}98.29 \\
\rowcolor{AppStripe}VQDM & 37.03 & 76.88 & 86.87 & 80.25 & 89.90 & 76.58 & 98.02 & 99.55 & 99.76 & 95.62 & 96.50\textsuperscript{$\dagger$} & 99.44\textsuperscript{$*$} & 6,000 & 6,000 & \cellcolor{AppAccent!10}99.11 \\
glide & 33.13 & 61.28 & 88.03 & 91.76 & 88.17 & 89.58 & 97.88 & 99.30 & 99.62 & 99.04 & 96.61\textsuperscript{$\dagger$} & 99.64\textsuperscript{$*$} & 6,000 & 6,000 & \cellcolor{AppAccent!10}98.58 \\
\rowcolor{AppStripe}stable\_\allowbreak diffusion\_\allowbreak v\_\allowbreak 1\_\allowbreak 4 & 52.44 & 55.58 & 67.83 & 99.74 & 93.06 & 98.72 & 97.98 & 99.74 & 99.86 & 95.33 & 96.42\textsuperscript{$\dagger$} & 99.57\textsuperscript{$*$} & 6,000 & 6,000 & \cellcolor{AppAccent!10}99.67 \\
stable\_\allowbreak diffusion\_\allowbreak v\_\allowbreak 1\_\allowbreak 5 & 52.26 & 55.67 & 68.06 & 99.74 & 92.58 & 98.55 & 97.82 & 99.57 & 99.77 & 94.79 & 96.83\textsuperscript{$\dagger$} & 99.44\textsuperscript{$*$} & 8,000 & 8,000 & \cellcolor{AppAccent!10}99.64 \\
\rowcolor{AppStripe}wukong & 52.52 & 61.08 & 73.06 & 98.85 & 93.03 & 98.78 & 97.96 & 99.67 & 99.79 & 92.27 & 96.70\textsuperscript{$\dagger$} & 99.42\textsuperscript{$*$} & 6,000 & 6,000 & \cellcolor{AppAccent!10}99.59 \\
\end{longtable}

\clearpage
\begin{longtable}{@{}>{\raggedright\arraybackslash}p{70pt}|*{9}{r}|*{3}{r}|>{\color{AppMuted}}r>{\color{AppMuted}}r|>{\columncolor{AppAccent!10}}r@{}}
\caption{\textbf{Synthbuster (L1).} Per-generator/source-subset bACC (\%). $n_{\mathrm r},n_{\mathrm f}$ count ForenEvolve's evaluated real and fake images. The nine generators share a pool of 1,000 real images. $*$ marks excluded unusable predictions; -- denotes unavailable results.}\label{tab:pergen-synthbuster}\\
\toprule
\multirow{2}{*}{\shortstack[l]{\textbf{Generator /}\\\textbf{source subset}}}
& \multicolumn{9}{>{\columncolor{AppLOne!15}}c|}{\textbf{Dedicated image detectors}}
& \multicolumn{3}{>{\columncolor{black!7}}c|}{\shortstack{\textbf{Vision-language}\\\textbf{detectors}}}
& \multicolumn{3}{>{\columncolor{AppAccent!15}}c@{}}{\textbf{ForenEvolve}} \\
\cmidrule(lr){2-10}\cmidrule(lr){11-13}\cmidrule(l){14-16}
& NPR & \shortstack{Univ\\FD} & \shortstack{Fat\\Former} & \shortstack{AIDE\\SD14} & DRCT & DDA & GAPL & \shortstack{DGS\\Net} & \shortstack{BC\\Net} & \shortstack{OmniVL\\Guard\\2B} & \shortstack{UniGen\\Det} & \shortstack{Fake\\VLM} & $n_{\mathrm r}$ & $n_{\mathrm f}$ & bACC \\
\midrule
\endfirsthead
\caption[]{\textbf{Synthbuster (continued).} Per-generator/source-subset bACC (\%).}\\
\toprule
\multirow{2}{*}{\shortstack[l]{\textbf{Generator /}\\\textbf{source subset}}}
& \multicolumn{9}{>{\columncolor{AppLOne!15}}c|}{\textbf{Dedicated image detectors}}
& \multicolumn{3}{>{\columncolor{black!7}}c|}{\shortstack{\textbf{Vision-language}\\\textbf{detectors}}}
& \multicolumn{3}{>{\columncolor{AppAccent!15}}c@{}}{\textbf{ForenEvolve}} \\
\cmidrule(lr){2-10}\cmidrule(lr){11-13}\cmidrule(l){14-16}
& NPR & \shortstack{Univ\\FD} & \shortstack{Fat\\Former} & \shortstack{AIDE\\SD14} & DRCT & DDA & GAPL & \shortstack{DGS\\Net} & \shortstack{BC\\Net} & \shortstack{OmniVL\\Guard\\2B} & \shortstack{UniGen\\Det} & \shortstack{Fake\\VLM} & $n_{\mathrm r}$ & $n_{\mathrm f}$ & bACC \\
\midrule
\endhead
\midrule
\multicolumn{16}{r}{\textit{Continued on the next page.}} \\
\endfoot
\bottomrule
\endlastfoot
dalle2 & 50.55 & 83.50 & 54.10 & 37.25 & 77.10 & 86.30 & 91.90 & 53.05 & 97.40 & 83.55 & 98.55 & 60.05 & 1,000 & 1,000 & \cellcolor{AppAccent!10}99.15 \\
\rowcolor{AppStripe}dalle3 & 51.55 & 47.35 & 35.85 & 37.00 & 86.50 & 89.95 & 74.75 & 4.10 & 98.55 & 99.55 & 98.55 & 61.50 & 1,000 & 1,000 & \cellcolor{AppAccent!10}99.95 \\
firefly & 46.10 & 89.95 & 60.20 & 23.75 & 79.85 & 91.90 & 91.75 & 27.35 & 77.80 & 70.70 & 92.40 & 60.45 & 1,000 & 1,000 & \cellcolor{AppAccent!10}99.15 \\
\rowcolor{AppStripe}glide & 48.40 & 53.25 & 67.75 & 63.90 & 82.60 & 76.45 & 93.50 & 53.30 & 99.60 & 98.70 & 98.55 & 61.55\textsuperscript{$*$} & 1,000 & 1,000 & \cellcolor{AppAccent!10}99.55 \\
midjourney-\allowbreak v5 & 52.55 & 52.45 & 44.45 & 57.70 & 73.65 & 93.45 & 90.90 & 52.20 & 93.80 & 61.30 & 94.70 & 61.35 & 1,000 & 1,000 & \cellcolor{AppAccent!10}99.95 \\
\rowcolor{AppStripe}stable-\allowbreak diffusion-\allowbreak 1-\allowbreak 3 & 51.40 & 70.40 & 52.95 & 73.15 & 86.50 & 92.85 & 93.80 & 54.00 & 99.70 & 97.95 & 98.55 & 61.30 & 1,000 & 1,000 & \cellcolor{AppAccent!10}99.95 \\
stable-\allowbreak diffusion-\allowbreak 1-\allowbreak 4 & 51.50 & 69.90 & 53.70 & 72.90 & 86.55 & 92.65 & 93.80 & 54.00 & 99.70 & 98.20 & 98.55 & 61.20 & 1,000 & 1,000 & \cellcolor{AppAccent!10}99.95 \\
\rowcolor{AppStripe}stable-\allowbreak diffusion-\allowbreak 2 & 45.90 & 75.65 & 51.55 & 53.95 & 83.15 & 93.30 & 92.90 & 53.50 & 99.65 & 74.30 & 91.95 & 58.90 & 1,000 & 1,000 & \cellcolor{AppAccent!10}99.85 \\
\end{longtable}

\begin{longtable}{@{}>{\raggedright\arraybackslash}p{70pt}|*{9}{r}|*{3}{r}|>{\color{AppMuted}}r>{\color{AppMuted}}r|>{\columncolor{AppAccent!10}}r@{}}
\caption{\textbf{AIGCDetectBench (L1).} Per-generator/source-subset bACC (\%). $n_{\mathrm r},n_{\mathrm f}$ count ForenEvolve's evaluated real and fake images. $\dagger$: UniGenDet uses the benchmark-wide real pool for CycleGAN, ProGAN, StyleGAN, and StyleGAN2 after deduplication. $*$ marks excluded unusable predictions; -- denotes unavailable results.}\label{tab:pergen-aigcdetectbench}\\
\toprule
\multirow{2}{*}{\shortstack[l]{\textbf{Generator /}\\\textbf{source subset}}}
& \multicolumn{9}{>{\columncolor{AppLOne!15}}c|}{\textbf{Dedicated image detectors}}
& \multicolumn{3}{>{\columncolor{black!7}}c|}{\shortstack{\textbf{Vision-language}\\\textbf{detectors}}}
& \multicolumn{3}{>{\columncolor{AppAccent!15}}c@{}}{\textbf{ForenEvolve}} \\
\cmidrule(lr){2-10}\cmidrule(lr){11-13}\cmidrule(l){14-16}
& NPR & \shortstack{Univ\\FD} & \shortstack{Fat\\Former} & \shortstack{AIDE\\SD14} & DRCT & DDA & GAPL & \shortstack{DGS\\Net} & \shortstack{BC\\Net} & \shortstack{OmniVL\\Guard\\2B} & \shortstack{UniGen\\Det} & \shortstack{Fake\\VLM} & $n_{\mathrm r}$ & $n_{\mathrm f}$ & bACC \\
\midrule
\endfirsthead
\caption[]{\textbf{AIGCDetectBench (continued).} Per-generator/source-subset bACC (\%).}\\
\toprule
\multirow{2}{*}{\shortstack[l]{\textbf{Generator /}\\\textbf{source subset}}}
& \multicolumn{9}{>{\columncolor{AppLOne!15}}c|}{\textbf{Dedicated image detectors}}
& \multicolumn{3}{>{\columncolor{black!7}}c|}{\shortstack{\textbf{Vision-language}\\\textbf{detectors}}}
& \multicolumn{3}{>{\columncolor{AppAccent!15}}c@{}}{\textbf{ForenEvolve}} \\
\cmidrule(lr){2-10}\cmidrule(lr){11-13}\cmidrule(l){14-16}
& NPR & \shortstack{Univ\\FD} & \shortstack{Fat\\Former} & \shortstack{AIDE\\SD14} & DRCT & DDA & GAPL & \shortstack{DGS\\Net} & \shortstack{BC\\Net} & \shortstack{OmniVL\\Guard\\2B} & \shortstack{UniGen\\Det} & \shortstack{Fake\\VLM} & $n_{\mathrm r}$ & $n_{\mathrm f}$ & bACC \\
\midrule
\endhead
\midrule
\multicolumn{16}{r}{\textit{Continued on the next page.}} \\
\endfoot
\bottomrule
\endlastfoot
ADM & 69.91 & 66.85 & 78.45 & 78.48 & 75.84 & 88.20 & 95.08 & 97.34 & 91.22 & 96.42 & 96.41 & 99.68\textsuperscript{$*$} & 6,000 & 6,000 & \cellcolor{AppAccent!10}86.04 \\
\rowcolor{AppStripe}DALLE2 & 64.87\textsuperscript{$*$} & 50.75\textsuperscript{$*$} & 69.60\textsuperscript{$*$} & 95.00\textsuperscript{$*$} & 92.10\textsuperscript{$*$} & 92.90\textsuperscript{$*$} & 95.80\textsuperscript{$*$} & 99.55\textsuperscript{$*$} & 92.85\textsuperscript{$*$} & 88.90\textsuperscript{$*$} & 99.25 & 98.15\textsuperscript{$*$} & 999 & 1,000 & \cellcolor{AppAccent!10}97.40 \\
Glide & 78.52 & 62.44 & 88.01 & 91.76 & 88.17 & 86.29 & 97.86 & 99.17 & 99.62 & 99.02 & 96.58 & 99.64\textsuperscript{$*$} & 6,000 & 6,000 & \cellcolor{AppAccent!10}98.58 \\
\rowcolor{AppStripe}Midjourney & 78.03 & 56.14 & 56.08 & 81.39 & 86.48 & 96.16 & 90.02 & 93.74 & 85.11 & 87.57 & 96.33 & 98.07\textsuperscript{$*$} & 6,000 & 6,000 & \cellcolor{AppAccent!10}98.29 \\
VQDM & 78.47 & 85.32 & 86.87 & 80.25 & 89.90 & 72.00 & 97.95 & 99.59 & 99.76 & 96.03 & 96.46 & 99.44\textsuperscript{$*$} & 6,000 & 6,000 & \cellcolor{AppAccent!10}99.11 \\
\rowcolor{AppStripe}biggan & 84.35 & 95.08 & 99.50 & 77.20 & 82.20 & 83.65 & 98.67 & 84.35 & 99.75 & 71.15 & 52.73 & 94.32\textsuperscript{$*$} & 2,000 & 2,000 & \cellcolor{AppAccent!10}99.60 \\
cyclegan & 96.10 & 98.33 & 99.32 & 74.38 & 89.40 & 63.89 & 98.45 & 98.83 & 97.96 & 78.08 & 89.75\textsuperscript{$\dagger$} & 98.86 & 1,321 & 1,321 & \cellcolor{AppAccent!10}97.27 \\
\rowcolor{AppStripe}gaugan & 82.50 & 99.47 & 99.41 & 64.35 & 83.20 & 89.95 & 99.65 & 79.09 & 99.91 & 67.18 & 50.18 & 90.39\textsuperscript{$*$} & 5,000 & 5,000 & \cellcolor{AppAccent!10}98.91 \\
\end{longtable}

\clearpage
\begin{longtable}{@{}>{\raggedright\arraybackslash}p{70pt}|*{9}{r}|*{3}{r}|>{\color{AppMuted}}r>{\color{AppMuted}}r|>{\columncolor{AppAccent!10}}r@{}}
\caption{\textbf{WildRF (L1).} Per-generator/source-subset bACC (\%). $n_{\mathrm r},n_{\mathrm f}$ count ForenEvolve's evaluated real and fake images. Rows denote social-media source subsets rather than generator architectures. $*$ marks excluded unusable predictions; -- denotes unavailable results.}\label{tab:pergen-wildrf}\\
\toprule
\multirow{2}{*}{\shortstack[l]{\textbf{Generator /}\\\textbf{source subset}}}
& \multicolumn{9}{>{\columncolor{AppLOne!15}}c|}{\textbf{Dedicated image detectors}}
& \multicolumn{3}{>{\columncolor{black!7}}c|}{\shortstack{\textbf{Vision-language}\\\textbf{detectors}}}
& \multicolumn{3}{>{\columncolor{AppAccent!15}}c@{}}{\textbf{ForenEvolve}} \\
\cmidrule(lr){2-10}\cmidrule(lr){11-13}\cmidrule(l){14-16}
& NPR & \shortstack{Univ\\FD} & \shortstack{Fat\\Former} & \shortstack{AIDE\\SD14} & DRCT & DDA & GAPL & \shortstack{DGS\\Net} & \shortstack{BC\\Net} & \shortstack{OmniVL\\Guard\\2B} & \shortstack{UniGen\\Det} & \shortstack{Fake\\VLM} & $n_{\mathrm r}$ & $n_{\mathrm f}$ & bACC \\
\midrule
\endfirsthead
\caption[]{\textbf{WildRF (continued).} Per-generator/source-subset bACC (\%).}\\
\toprule
\multirow{2}{*}{\shortstack[l]{\textbf{Generator /}\\\textbf{source subset}}}
& \multicolumn{9}{>{\columncolor{AppLOne!15}}c|}{\textbf{Dedicated image detectors}}
& \multicolumn{3}{>{\columncolor{black!7}}c|}{\shortstack{\textbf{Vision-language}\\\textbf{detectors}}}
& \multicolumn{3}{>{\columncolor{AppAccent!15}}c@{}}{\textbf{ForenEvolve}} \\
\cmidrule(lr){2-10}\cmidrule(lr){11-13}\cmidrule(l){14-16}
& NPR & \shortstack{Univ\\FD} & \shortstack{Fat\\Former} & \shortstack{AIDE\\SD14} & DRCT & DDA & GAPL & \shortstack{DGS\\Net} & \shortstack{BC\\Net} & \shortstack{OmniVL\\Guard\\2B} & \shortstack{UniGen\\Det} & \shortstack{Fake\\VLM} & $n_{\mathrm r}$ & $n_{\mathrm f}$ & bACC \\
\midrule
\endhead
\midrule
\multicolumn{16}{r}{\textit{Continued on the next page.}} \\
\endfoot
\bottomrule
\endlastfoot
facebook & 75.62 & 48.75 & 54.69 & 59.38 & 49.06 & 92.81 & 85.31 & 53.12 & 95.00 & 73.44 & 54.69 & 64.06 & 160 & 160 & \cellcolor{AppAccent!10}96.88 \\
\rowcolor{AppStripe}reddit & 65.20 & 59.47 & 69.67 & 71.93 & 58.60 & 86.80 & 81.40 & 75.93 & 97.80 & 85.60 & 68.20 & 71.18\textsuperscript{$*$} & 750 & 750 & \cellcolor{AppAccent!10}99.13 \\
twitter & 50.52 & 55.97 & 55.11 & 59.20 & 50.48 & 90.93 & 86.08 & 52.63 & 97.37 & 86.52 & 61.00 & 65.99 & 341 & 342 & \cellcolor{AppAccent!10}97.51 \\
\midrule
\rowcolor{AppHeader}\textbf{Mean (3 groups)} & 63.78 & 54.73 & 59.82 & 63.50 & 52.71 & 90.18 & 84.26 & 60.56 & 96.72 & 81.85 & 61.30 & 67.08 & -- & -- & 97.84 \\
\rowcolor{AppStripe}\textbf{Population std.} & 10.30 & 4.46 & 6.96 & 5.96 & 4.20 & 2.51 & 2.05 & 10.87 & 1.23 & 5.96 & 5.52 & 3.01 & -- & -- & 0.95 \\
\end{longtable}

\begin{longtable}{@{}>{\raggedright\arraybackslash}p{70pt}|*{9}{r}|*{3}{r}|>{\color{AppMuted}}r>{\color{AppMuted}}r|>{\columncolor{AppAccent!10}}r@{}}
\caption{\textbf{Community Forensics (L2).} Per-generator/source-subset bACC (\%). $n_{\mathrm r},n_{\mathrm f}$ count ForenEvolve's evaluated real and fake images. $\dagger$: ForenEvolve uses a shared pool of 25,918 real images; other available columns use paired real subsets. UniGenDet's Hourglass subset has 1,000 fake images. FakeVLM/OmniVL provide only pooled bACC (93.06/94.37), so their subset cells remain unavailable. $*$ marks excluded unusable predictions; -- denotes unavailable results.}\label{tab:pergen-community-forensics}\\
\toprule
\multirow{2}{*}{\shortstack[l]{\textbf{Generator /}\\\textbf{source subset}}}
& \multicolumn{9}{>{\columncolor{AppLTwo!15}}c|}{\textbf{Dedicated image detectors}}
& \multicolumn{3}{>{\columncolor{black!7}}c|}{\shortstack{\textbf{Vision-language}\\\textbf{detectors}}}
& \multicolumn{3}{>{\columncolor{AppAccent!15}}c@{}}{\textbf{ForenEvolve}} \\
\cmidrule(lr){2-10}\cmidrule(lr){11-13}\cmidrule(l){14-16}
& NPR & \shortstack{Univ\\FD} & \shortstack{Fat\\Former} & \shortstack{AIDE\\SD14} & DRCT & DDA & GAPL & \shortstack{DGS\\Net} & \shortstack{BC\\Net} & \shortstack{OmniVL\\Guard\\2B} & \shortstack{UniGen\\Det} & \shortstack{Fake\\VLM} & $n_{\mathrm r}$ & $n_{\mathrm f}$ & bACC \\
\midrule
\endfirsthead
\caption[]{\textbf{Community Forensics (continued).} Per-generator/source-subset bACC (\%).}\\
\toprule
\multirow{2}{*}{\shortstack[l]{\textbf{Generator /}\\\textbf{source subset}}}
& \multicolumn{9}{>{\columncolor{AppLTwo!15}}c|}{\textbf{Dedicated image detectors}}
& \multicolumn{3}{>{\columncolor{black!7}}c|}{\shortstack{\textbf{Vision-language}\\\textbf{detectors}}}
& \multicolumn{3}{>{\columncolor{AppAccent!15}}c@{}}{\textbf{ForenEvolve}} \\
\cmidrule(lr){2-10}\cmidrule(lr){11-13}\cmidrule(l){14-16}
& NPR & \shortstack{Univ\\FD} & \shortstack{Fat\\Former} & \shortstack{AIDE\\SD14} & DRCT & DDA & GAPL & \shortstack{DGS\\Net} & \shortstack{BC\\Net} & \shortstack{OmniVL\\Guard\\2B} & \shortstack{UniGen\\Det} & \shortstack{Fake\\VLM} & $n_{\mathrm r}$ & $n_{\mathrm f}$ & bACC \\
\midrule
\endhead
\midrule
\multicolumn{16}{r}{\textit{Continued on the next page.}} \\
\endfoot
\bottomrule
\endlastfoot
DFGAN & 95.50 & 98.80 & 100.00 & 76.30 & 89.60 & 96.15 & 98.70 & 99.90 & 99.95 & -- & 94.00 & -- & 25,918 & 912 & \cellcolor{AppAccent!10}99.66\textsuperscript{$\dagger$} \\
\rowcolor{AppStripe}Dalle2 & 98.45 & 77.85 & 61.45 & 75.70 & 79.55 & 93.50 & 97.40 & 99.65 & 94.25 & -- & 93.75 & -- & 25,918 & 1,000 & \cellcolor{AppAccent!10}97.06\textsuperscript{$\dagger$} \\
Dalle3 & 99.40 & 59.70 & 68.65 & 99.05 & 87.60 & 98.95 & 98.55 & 99.90 & 96.40 & -- & 93.70 & -- & 25,918 & 1,000 & \cellcolor{AppAccent!10}99.66\textsuperscript{$\dagger$} \\
\rowcolor{AppStripe}DeciDiffusionV2 & 97.70 & 60.00 & 57.35 & 92.80 & 88.10 & 99.10 & 98.00 & 99.65 & 99.80 & -- & 93.55 & -- & 25,918 & 1,000 & \cellcolor{AppAccent!10}99.66\textsuperscript{$\dagger$} \\
FLUX-\allowbreak dev & 99.45 & 49.20 & 54.10 & 93.65 & 74.70 & 95.60 & 98.10 & 98.40 & 89.10 & -- & 92.95 & -- & 25,918 & 994 & \cellcolor{AppAccent!10}99.41\textsuperscript{$\dagger$} \\
\rowcolor{AppStripe}FLUX-\allowbreak schnell & 97.80 & 50.05 & 55.85 & 88.25 & 72.90 & 97.95 & 98.15 & 94.70 & 89.85 & -- & 92.80 & -- & 25,918 & 991 & \cellcolor{AppAccent!10}99.31\textsuperscript{$\dagger$} \\
Firefly\_\allowbreak Image2 & 64.13 & 83.71 & 54.19 & 60.85 & 88.57 & 93.91 & 97.19 & 50.05 & 87.82 & -- & 94.07 & -- & 25,918 & 1,877 & \cellcolor{AppAccent!10}94.78\textsuperscript{$\dagger$} \\
\rowcolor{AppStripe}Firefly\_\allowbreak Image3 & 56.49 & 71.36 & 54.54 & 64.32 & 87.60 & 89.30 & 95.46 & 50.03 & 92.12 & -- & 93.84 & -- & 25,918 & 1,928 & \cellcolor{AppAccent!10}95.77\textsuperscript{$\dagger$} \\
\end{longtable}

\clearpage
\begin{longtable}{@{}>{\raggedright\arraybackslash}p{70pt}|*{9}{r}|*{3}{r}|>{\color{AppMuted}}r>{\color{AppMuted}}r|>{\columncolor{AppAccent!10}}r@{}}
\caption{\textbf{DRCT-2M (L2).} Per-generator/source-subset bACC (\%). $n_{\mathrm r},n_{\mathrm f}$ count ForenEvolve's evaluated real and fake images. The first 13 generators define ForenEvolve's 57K view. $\dagger$: UniGenDet uses 2,000 shared real images and different fake counts. The final three inpainting rows are available only for the vision-language detectors and are excluded from the 13-generator summaries. $*$ marks excluded unusable predictions; -- denotes unavailable results.}\label{tab:pergen-drct-2m}\\
\toprule
\multirow{2}{*}{\shortstack[l]{\textbf{Generator /}\\\textbf{source subset}}}
& \multicolumn{9}{>{\columncolor{AppLTwo!15}}c|}{\textbf{Dedicated image detectors}}
& \multicolumn{3}{>{\columncolor{black!7}}c|}{\shortstack{\textbf{Vision-language}\\\textbf{detectors}}}
& \multicolumn{3}{>{\columncolor{AppAccent!15}}c@{}}{\textbf{ForenEvolve}} \\
\cmidrule(lr){2-10}\cmidrule(lr){11-13}\cmidrule(l){14-16}
& NPR & \shortstack{Univ\\FD} & \shortstack{Fat\\Former} & \shortstack{AIDE\\SD14} & DRCT & DDA & GAPL & \shortstack{DGS\\Net} & \shortstack{BC\\Net} & \shortstack{OmniVL\\Guard\\2B} & \shortstack{UniGen\\Det} & \shortstack{Fake\\VLM} & $n_{\mathrm r}$ & $n_{\mathrm f}$ & bACC \\
\midrule
\endfirsthead
\caption[]{\textbf{DRCT-2M (continued).} Per-generator/source-subset bACC (\%).}\\
\toprule
\multirow{2}{*}{\shortstack[l]{\textbf{Generator /}\\\textbf{source subset}}}
& \multicolumn{9}{>{\columncolor{AppLTwo!15}}c|}{\textbf{Dedicated image detectors}}
& \multicolumn{3}{>{\columncolor{black!7}}c|}{\shortstack{\textbf{Vision-language}\\\textbf{detectors}}}
& \multicolumn{3}{>{\columncolor{AppAccent!15}}c@{}}{\textbf{ForenEvolve}} \\
\cmidrule(lr){2-10}\cmidrule(lr){11-13}\cmidrule(l){14-16}
& NPR & \shortstack{Univ\\FD} & \shortstack{Fat\\Former} & \shortstack{AIDE\\SD14} & DRCT & DDA & GAPL & \shortstack{DGS\\Net} & \shortstack{BC\\Net} & \shortstack{OmniVL\\Guard\\2B} & \shortstack{UniGen\\Det} & \shortstack{Fake\\VLM} & $n_{\mathrm r}$ & $n_{\mathrm f}$ & bACC \\
\midrule
\endhead
\midrule
\multicolumn{16}{r}{\textit{Continued on the next page.}} \\
\endfoot
\bottomrule
\endlastfoot
controlnet-\allowbreak canny-\allowbreak sdxl-\allowbreak 1.0 & 35.18 & 74.87 & 60.94 & 57.11 & 76.08 & 99.19 & 95.22 & 52.15 & 99.37 & 79.63 & 81.83\textsuperscript{$\dagger$} & 87.70\textsuperscript{$*$} & 5,000 & 4,000 & \cellcolor{AppAccent!10}99.48 \\
\rowcolor{AppStripe}lcm-\allowbreak lora-\allowbreak sdv1-\allowbreak 5 & 33.09 & 54.41 & 48.64 & 75.05 & 77.98 & 94.33 & 98.73 & 49.94 & 99.88 & 99.25 & 96.45\textsuperscript{$\dagger$} & 97.70\textsuperscript{$*$} & 5,000 & 4,000 & \cellcolor{AppAccent!10}99.59 \\
lcm-\allowbreak lora-\allowbreak sdxl & 31.03 & 65.81 & 50.08 & 55.74 & 87.78 & 98.31 & 95.38 & 49.84 & 97.99 & 95.26 & 96.45\textsuperscript{$\dagger$} & 94.13\textsuperscript{$*$} & 5,000 & 4,000 & \cellcolor{AppAccent!10}99.39 \\
\rowcolor{AppStripe}ldm-\allowbreak text2im-\allowbreak large-\allowbreak 256 & 31.14 & 85.41 & 54.75 & 64.21 & 90.91 & 99.03 & 99.32 & 50.49 & 99.89 & 96.87 & 96.23\textsuperscript{$\dagger$} & 60.64\textsuperscript{$*$} & 5,000 & 4,000 & \cellcolor{AppAccent!10}99.63 \\
sd-\allowbreak controlnet-\allowbreak canny & 30.66 & 67.34 & 49.77 & 70.67 & 84.85 & 98.56 & 98.29 & 50.13 & 99.75 & 66.83 & 81.59\textsuperscript{$\dagger$} & 85.03\textsuperscript{$*$} & 5,000 & 4,000 & \cellcolor{AppAccent!10}99.34 \\
\rowcolor{AppStripe}sd-\allowbreak turbo & 32.23 & 56.19 & 48.58 & 54.69 & 77.54 & 97.04 & 95.56 & 49.84 & 99.42 & 98.52 & 96.45\textsuperscript{$\dagger$} & 98.24\textsuperscript{$*$} & 5,000 & 4,000 & \cellcolor{AppAccent!10}99.49 \\
sd21-\allowbreak controlnet-\allowbreak canny & 30.63 & 64.85 & 50.23 & 55.90 & 78.46 & 99.03 & 96.59 & 49.90 & 99.62 & 60.99 & 81.46\textsuperscript{$\dagger$} & 87.66\textsuperscript{$*$} & 5,000 & 4,000 & \cellcolor{AppAccent!10}99.18 \\
\rowcolor{AppStripe}sdxl-\allowbreak turbo & 32.92 & 52.75 & 48.54 & 55.11 & 78.34 & 92.88 & 93.57 & 49.84 & 98.30 & 98.06 & 96.45\textsuperscript{$\dagger$} & 97.83\textsuperscript{$*$} & 5,000 & 4,000 & \cellcolor{AppAccent!10}99.12 \\
\end{longtable}

\clearpage
\begin{longtable}{@{}>{\raggedright\arraybackslash}p{70pt}|*{9}{r}|*{3}{r}|>{\color{AppMuted}}r>{\color{AppMuted}}r|>{\columncolor{AppAccent!10}}r@{}}
\caption{\textbf{RealChain (L2).} Per-generator/source-subset bACC (\%). $n_{\mathrm r},n_{\mathrm f}$ count ForenEvolve's evaluated real and fake images. Rows share each export's real pool: 7,000 nominal images, 6,999 evaluated by ForenEvolve and OmniVL, and 6,995 by FakeVLM. $*$ marks excluded unusable predictions; -- denotes unavailable results.}\label{tab:pergen-realchain}\\
\toprule
\multirow{2}{*}{\shortstack[l]{\textbf{Generator /}\\\textbf{source subset}}}
& \multicolumn{9}{>{\columncolor{AppLTwo!15}}c|}{\textbf{Dedicated image detectors}}
& \multicolumn{3}{>{\columncolor{black!7}}c|}{\shortstack{\textbf{Vision-language}\\\textbf{detectors}}}
& \multicolumn{3}{>{\columncolor{AppAccent!15}}c@{}}{\textbf{ForenEvolve}} \\
\cmidrule(lr){2-10}\cmidrule(lr){11-13}\cmidrule(l){14-16}
& NPR & \shortstack{Univ\\FD} & \shortstack{Fat\\Former} & \shortstack{AIDE\\SD14} & DRCT & DDA & GAPL & \shortstack{DGS\\Net} & \shortstack{BC\\Net} & \shortstack{OmniVL\\Guard\\2B} & \shortstack{UniGen\\Det} & \shortstack{Fake\\VLM} & $n_{\mathrm r}$ & $n_{\mathrm f}$ & bACC \\
\midrule
\endfirsthead
\caption[]{\textbf{RealChain (continued).} Per-generator/source-subset bACC (\%).}\\
\toprule
\multirow{2}{*}{\shortstack[l]{\textbf{Generator /}\\\textbf{source subset}}}
& \multicolumn{9}{>{\columncolor{AppLTwo!15}}c|}{\textbf{Dedicated image detectors}}
& \multicolumn{3}{>{\columncolor{black!7}}c|}{\shortstack{\textbf{Vision-language}\\\textbf{detectors}}}
& \multicolumn{3}{>{\columncolor{AppAccent!15}}c@{}}{\textbf{ForenEvolve}} \\
\cmidrule(lr){2-10}\cmidrule(lr){11-13}\cmidrule(l){14-16}
& NPR & \shortstack{Univ\\FD} & \shortstack{Fat\\Former} & \shortstack{AIDE\\SD14} & DRCT & DDA & GAPL & \shortstack{DGS\\Net} & \shortstack{BC\\Net} & \shortstack{OmniVL\\Guard\\2B} & \shortstack{UniGen\\Det} & \shortstack{Fake\\VLM} & $n_{\mathrm r}$ & $n_{\mathrm f}$ & bACC \\
\midrule
\endhead
\midrule
\multicolumn{16}{r}{\textit{Continued on the next page.}} \\
\endfoot
\bottomrule
\endlastfoot
Flux1 & 46.49 & 39.61 & 48.64 & 55.15\textsuperscript{$*$} & 58.75 & 58.62 & 75.35 & 50.00 & 67.05 & 80.60\textsuperscript{$*$} & 71.86 & 78.70\textsuperscript{$*$} & 6,999 & 1,000 & \cellcolor{AppAccent!10}97.81 \\
\rowcolor{AppStripe}Hunyuan3 & 45.19 & 40.41 & 48.64 & 57.65\textsuperscript{$*$} & 59.15 & 57.97 & 68.90 & 50.00 & 67.00 & 77.15\textsuperscript{$*$} & 70.46 & 77.20\textsuperscript{$*$} & 6,999 & 1,000 & \cellcolor{AppAccent!10}94.46 \\
NanoBanana & 45.94 & 39.71 & 48.64 & 52.60\textsuperscript{$*$} & 57.35 & 55.72 & 53.90 & 50.00 & 51.40 & 79.45\textsuperscript{$*$} & 71.66 & 78.95\textsuperscript{$*$} & 6,999 & 1,000 & \cellcolor{AppAccent!10}90.21 \\
\rowcolor{AppStripe}QwenImage & 46.09 & 44.21 & 48.84 & 56.35\textsuperscript{$*$} & 57.65 & 75.02 & 66.40 & 50.00 & 72.85 & 79.15\textsuperscript{$*$} & 71.26 & 73.50\textsuperscript{$*$} & 6,999 & 1,000 & \cellcolor{AppAccent!10}90.61 \\
SDv3.5 & 46.59 & 43.61 & 48.69 & 51.40\textsuperscript{$*$} & 57.65 & 71.02 & 61.00 & 50.00 & 58.25 & 75.75\textsuperscript{$*$} & 69.26 & 67.99\textsuperscript{$*$} & 6,999 & 1,000 & \cellcolor{AppAccent!10}84.81 \\
\rowcolor{AppStripe}Seedream4 & 48.44 & 47.06 & 49.04 & 62.55\textsuperscript{$*$} & 60.10 & 73.22 & 59.05 & 50.00 & 51.05 & 49.85\textsuperscript{$*$} & 65.06 & 72.60\textsuperscript{$*$} & 6,999 & 1,000 & \cellcolor{AppAccent!10}71.76 \\
i2i & 48.34 & 52.36 & 49.99 & 56.00\textsuperscript{$*$} & 59.75 & 73.97 & 60.75 & 50.00 & 52.80 & 56.15\textsuperscript{$*$} & 55.31 & 54.37\textsuperscript{$*$} & 6,999 & 1,000 & \cellcolor{AppAccent!10}64.71 \\
\midrule
\rowcolor{AppHeader}\textbf{Mean (7 groups)} & 46.73 & 43.85 & 48.93 & 55.96 & 58.63 & 66.51 & 63.62 & 50.00 & 60.06 & 71.15 & 67.84 & 71.90 & -- & -- & 84.91 \\
\end{longtable}

\begin{longtable}{@{}>{\raggedright\arraybackslash}p{70pt}|*{9}{r}|*{3}{r}|>{\color{AppMuted}}r>{\color{AppMuted}}r|>{\columncolor{AppAccent!10}}r@{}}
\caption{\textbf{DailyBench-Fake (L2).} Per-generator/source-subset bACC (\%). $n_{\mathrm r},n_{\mathrm f}$ count ForenEvolve's evaluated real and fake images. Rows preserve the seven generator groups in the supplied export, including the two small recent-generator subsets. $*$ marks excluded unusable predictions; -- denotes unavailable results.}\label{tab:pergen-dailybench-fake}\\
\toprule
\multirow{2}{*}{\shortstack[l]{\textbf{Generator /}\\\textbf{source subset}}}
& \multicolumn{9}{>{\columncolor{AppLTwo!15}}c|}{\textbf{Dedicated image detectors}}
& \multicolumn{3}{>{\columncolor{black!7}}c|}{\shortstack{\textbf{Vision-language}\\\textbf{detectors}}}
& \multicolumn{3}{>{\columncolor{AppAccent!15}}c@{}}{\textbf{ForenEvolve}} \\
\cmidrule(lr){2-10}\cmidrule(lr){11-13}\cmidrule(l){14-16}
& NPR & \shortstack{Univ\\FD} & \shortstack{Fat\\Former} & \shortstack{AIDE\\SD14} & DRCT & DDA & GAPL & \shortstack{DGS\\Net} & \shortstack{BC\\Net} & \shortstack{OmniVL\\Guard\\2B} & \shortstack{UniGen\\Det} & \shortstack{Fake\\VLM} & $n_{\mathrm r}$ & $n_{\mathrm f}$ & bACC \\
\midrule
\endfirsthead
\caption[]{\textbf{DailyBench-Fake (continued).} Per-generator/source-subset bACC (\%).}\\
\toprule
\multirow{2}{*}{\shortstack[l]{\textbf{Generator /}\\\textbf{source subset}}}
& \multicolumn{9}{>{\columncolor{AppLTwo!15}}c|}{\textbf{Dedicated image detectors}}
& \multicolumn{3}{>{\columncolor{black!7}}c|}{\shortstack{\textbf{Vision-language}\\\textbf{detectors}}}
& \multicolumn{3}{>{\columncolor{AppAccent!15}}c@{}}{\textbf{ForenEvolve}} \\
\cmidrule(lr){2-10}\cmidrule(lr){11-13}\cmidrule(l){14-16}
& NPR & \shortstack{Univ\\FD} & \shortstack{Fat\\Former} & \shortstack{AIDE\\SD14} & DRCT & DDA & GAPL & \shortstack{DGS\\Net} & \shortstack{BC\\Net} & \shortstack{OmniVL\\Guard\\2B} & \shortstack{UniGen\\Det} & \shortstack{Fake\\VLM} & $n_{\mathrm r}$ & $n_{\mathrm f}$ & bACC \\
\midrule
\endhead
\midrule
\multicolumn{16}{r}{\textit{Continued on the next page.}} \\
\endfoot
\bottomrule
\endlastfoot
FLUX & 49.82 & 48.68 & 49.44 & 57.67 & 57.19 & 56.94 & 71.23 & 49.95 & 77.24 & 52.51 & 49.80 & 62.00\textsuperscript{$*$} & 20,328 & 20,328 & \cellcolor{AppAccent!10}89.72 \\
\rowcolor{AppStripe}FLUX2 & 54.11 & 49.09 & 49.60 & 53.16 & 53.86 & 53.24 & 63.84 & 50.02 & 66.41 & 40.84 & 48.37 & 56.78\textsuperscript{$*$} & 12,456 & 12,456 & \cellcolor{AppAccent!10}84.75 \\
GPT-\allowbreak Image2 & 97.99 & 49.82 & 55.66 & 55.11 & 43.80 & 70.07 & 78.47 & 98.36 & 62.77 & 50.18 & 47.99 & 59.85 & 274 & 274 & \cellcolor{AppAccent!10}87.41 \\
\rowcolor{AppStripe}NanoBanana2 & 62.45 & 48.37 & 50.00 & 51.22 & 62.04 & 65.31 & 59.39 & 50.00 & 54.90 & 57.55 & 50.00 & 56.98\textsuperscript{$*$} & 245 & 245 & \cellcolor{AppAccent!10}83.47 \\
Qwen-\allowbreak Image-\allowbreak 2512 & 61.88 & 51.22 & 49.69 & 59.83 & 62.72 & 70.48 & 70.66 & 50.08 & 65.70 & 43.36 & 48.47 & 59.58\textsuperscript{$*$} & 20,272 & 20,272 & \cellcolor{AppAccent!10}84.81 \\
\rowcolor{AppStripe}SD35 & 51.32 & 50.91 & 50.57 & 53.78 & 53.70 & 79.17 & 71.70 & 50.01 & 80.13 & 41.21 & 48.33 & 57.78\textsuperscript{$*$} & 19,398 & 19,398 & \cellcolor{AppAccent!10}87.66 \\
ZImage & 52.89 & 50.84 & 49.97 & 58.24 & 57.41 & 72.61 & 68.79 & 50.06 & 73.24 & 42.23 & 48.33 & 57.60\textsuperscript{$*$} & 19,321 & 19,321 & \cellcolor{AppAccent!10}84.97 \\
\midrule
\rowcolor{AppHeader}\textbf{Mean (7 groups)} & 61.49 & 49.85 & 50.70 & 55.57 & 55.82 & 66.83 & 69.15 & 56.93 & 68.63 & 46.84 & 48.76 & 58.65 & -- & -- & 86.11 \\
\end{longtable}

\AppRestoreRuleColor
\endgroup

\end{document}